\documentclass[final]{clv2025}

\dochead{Long Paper}

\usepackage[utf8]{inputenc}
\usepackage[english]{babel}
\usepackage{amsmath}
\usepackage{booktabs}
\usepackage{array}
\usepackage{longtable}
\usepackage{multirow}
\usepackage{placeins}
\usepackage{xcolor}
\graphicspath{{figures/}}

\usepackage{listings}

\definecolor{codegreen}{rgb}{0,0.6,0}
\definecolor{codegray}{rgb}{0.5,0.5,0.5}
\definecolor{codepurple}{rgb}{0.58,0,0.82}
\definecolor{backcolour}{rgb}{0.95,0.95,0.92}
\definecolor{backcolour_white}{rgb}{1.00,1.00,1.00}

\lstdefinestyle{mystyle}{
    backgroundcolor=\color{backcolour_white},
    commentstyle=\color{codegreen},
    keywordstyle=\color{magenta},
    numberstyle=\tiny\color{codegray},
    stringstyle=\color{codepurple},
    basicstyle=\ttfamily\footnotesize,
    breakatwhitespace=false,
    breaklines=true,
    captionpos=b,
    keepspaces=true,
    numbers=left,
    numbersep=5pt,
    showspaces=false,
    showstringspaces=false,
    showtabs=false,
    tabsize=2
}

\usepackage[english=british]{csquotes}

\usepackage{xurl}
\hypersetup{hidelinks}

\makeatletter
\jname{\@rauthor}
\jinfo{\@rtitle}
\renewcommand{\footmark}{}
\let\articlemaketitle\maketitle
\let\article@maketitle\@maketitle
\makeatother

\makeatletter
\g@addto@macro\appendix{%
  \renewcommand{\thesection}{\Alph{section}}%
  \renewcommand{\theHsection}{app.\Alph{section}}%
  \renewcommand{\theHtable}{\thetable}%
  \renewcommand{\theHfigure}{\thefigure}%
  \renewcommand{\theHequation}{\theequation}}
\renewcommand{\appendixsection}[1]{\refstepcounter{section}%
   \setcounter{table}{0}%
   \setcounter{figure}{0}%
   \setcounter{equation}{0}%
  \section*{Appendix \Alph{section}: #1}}
\makeatother

\makeatletter
\def\tbl#1#2{\tablefont%
  \setbox\tempbox\hbox{\tablefont#2}%
  \tabledim\hsize
  \advance\tabledim-\wd\tempbox
  \ifdim\tabledim>\z@
    \divide\tabledim\tw@
  \else
    \global\tabledim\z@
  \fi
  \global\tableleftskip\tabledim
  \global\tablerightskip\tabledim
  \caption{#1}%
  {\moveright\tabledim\box\tempbox}}
\def\tabnotefont{\leftskip\z@\rightskip\z@}
\makeatother

\newcommand{\ro}[1]{\textit{#1}}
\newcommand{\ph}{\ensuremath{p_{\mathrm{Holm}}}}

\newif\ifanonymous
\anonymousfalse

\newcommand{\papertitle}{More Than Meets the Label: An Outlet-Level Framework for Estimands, Inference and Evaluation in Source-Labeled News}

\runningtitle{More Than Meets the Label}
\ifanonymous
\runningauthor{Anonymous}
\else
\runningauthor{Mocanu, Truică, and Apostol}
\fi

\begin{document}
\addtocontents{toc}{\protect\setcounter{tocdepth}{-1}}

\title{\papertitle}

\ifanonymous
\author{Author details withheld for double-anonymous peer review}
\else
\author{Ana-Maria Luisa Mocanu, Ciprian-Octavian Truică, Elena-Simona Apostol\thanks{Corresponding author}}

\affilblock{
    \affil{National University of Science and Technology POLITEHNICA Bucharest, Bucharest, Romania\\
    \email{ana\_maria.mogoase@upb.ro},
    \email{ciprian.truica@upb.ro},
    \email{elena.apostol@upb.ro}
    }
}
\fi

\maketitle

\begin{abstract}
Misinformation research often compares groups of outlets defined by source labels by pooling their articles, often without stating whether it estimates a group's content or its typical outlet, and testing as if articles or outlets were exchangeable.
We propose an outlet-level methodology: two explicit estimands and the condition under which they diverge, a model-based check of candidate tests under the observed design, and outlet-disjoint evaluation of classifiers.
Across 144 simulated designs, a studentized permutation test of the typical-outlet difference holds its level unless one group is far more dispersed or a few of its outlets lie far from the rest, whereas pooled-difference tests reject a true null in up to 39\% of samples.
In 335\,420 articles from 21 established Romanian newsrooms and 10 outlets from a 2017 list of disinformation sites, listed outlets differ clearly in topics and tone when counted by articles or mentions.
As descriptions of these 31 outlets, with only their within-outlet error, up to 11 of 15 typical-outlet differences are significant; as statements about outlets of this kind, only one survives correction, and not robustly.
A classifier trained on the label largely recognizes outlets (macro-F1 0.86 on random splits vs.\ 0.66 on unseen outlets).
We recommend naming the estimand and the target of inference, checking tests under the observed design and evaluating classifiers on unseen outlets, and we release an open-source Python package for these checks.
\end{abstract}

\section{Introduction}
\label{sec:intro}

Misinformation research has evolved from verifying individual claims to evaluating the sources that publish them~\citep{lazer2018science}.
Instead of checking every article, studies classify news domains as reliable or unreliable and treat the content of those domains accordingly~\citep{grinberg2019,pennycook2019pnas}.
Domain ratings from different providers agree closely~\citep{lin2023pnasnexus}, although the choice of list can still change substantive conclusions~\citep{bozarth2020higher}, and when every article inherits the rating of its outlet, these ratings yield corpora of millions of labeled articles~\citep{gruppi2022nela,norregaard2019nela}.
These corpora serve two purposes: training classifiers that flag unreliable content~\citep{truica2022misrobaerta,truica2023embedding}, a task also studied with claim-level and social-context labels~\citep{truica2024danes,Truica2025Getae}, and describing how the outlets of each group write and what they write about~\citep{horne2017,potthast2018,rashkin2017}.

Both approaches rely on comparisons between groups of outlets, which are usually made article by article.
However, in a corpus labeled by source, the label varies only between outlets, and the articles are nested within them.
A classifier can score well simply by recognizing outlet-specific quirks (e.g., their templates, spelling habits and favorite topics) rather than relying on features genuinely shared across a group's outlets~\citep{bozarth2020,zhou2021hidden}.
Descriptive comparisons face this exact same nesting problem.
Ultimately, three analytical choices determine what such a comparison actually demonstrates, even though studies rarely make these choices explicit.

The first choice is the \emph{estimand}~\citep{lundberg2021}.
A difference between the article shares of two groups describes the content each group publishes, which inherently weights outlets by their volume.
In contrast, a difference between the outlets of each group describes their typical member.
These two estimands diverge whenever large outlets are atypical.

The second choice is the \emph{test}.
Thousands of articles from a dozen outlets carry little more information than the outlets themselves~\citep{hurlbert1984,snijders2012}, and with few outlets of unequal size and dispersion, tests that treat articles as independent, and even some that treat outlets as the unit, reject true null hypotheses far more often than nominal rates suggest.

The third choice is the \emph{evaluation} of classifiers, which rewards outlet recognition unless the outlets of the test data are unseen in training~\citep{zhou2021hidden}.
When the content measures come from a language model, its selection and errors may also differ between outlets.

These choices are particularly relevant in Romania, where a 2017 source label still shapes the evidence base and where the first round of the 2024 presidential election was canceled amid concerns over online manipulation~\citep{ccr2024,ec2024tiktok}.
The largest Romanian fake-news corpus we know of labels its articles by a 2017 list of disinformation sites~\citep{buzea2022,mediafax2017denecrezut}, whereas later Romanian corpora are far smaller and labeled by fact-checkers or annotators~\citep{moisi2024romanian,dima2025romanian}, so these choices determine what studies built on the largest corpus can claim about Romanian outlets.

With this work, we address the following research questions:\\
\noindent\textbf{(RQ1)}~What does a comparison of groups of outlets estimate, and when do the pooled and the typical-outlet differences diverge?\\
\noindent\textbf{(RQ2)}~Which tests of these estimands hold their level when the groups are few and unequal in size and dispersion, and how can a test be checked under a study's own design?\\
\noindent\textbf{(RQ3)}~How much of the variation between outlets does a source label account for?\\
\noindent\textbf{(RQ4)}~Do classifiers trained on source labels learn the label, or the outlets and genres behind it, and how should they be evaluated?\\
\noindent\textbf{(RQ5)}~How can content measures produced by a language model be checked at the level of outlets?\\
\noindent\textbf{(RQ6)}~Do the Romanian outlets on a 2017 list of disinformation sites differ from established newsrooms in style, topics and tone toward the actors they cover?

To answer these questions, we make the three choices explicit and show what they change.
The statistical foundations are already documented.
The two estimands are the cluster-average and individual-average estimands of cluster-randomized trials and of the literature on informative cluster size~\citep{kahan2023,kahan2024demystifying,seaman2014,williamson2003,bugni2025nonignorable}, while the failure of permutation tests when groups differ in size and dispersion is the Behrens-Fisher problem of randomization inference~\citep{chung2013,janssen1997,romano1990}.
However, studies that compare groups of outlets rarely draw on these results, and their setting introduces unique challenges: few groups, a label that varies only between outlets, volumes that span orders of magnitude, and measures produced by a language model.

To address this gap, we apply these results to comparisons of outlet groups across 335\,420 articles published between January and September 2026 by 21 established Romanian newsrooms and by 10 outlets from the 2017 list~\citep{mediafax2017denecrezut}, with every article read by an open-weight language model.
The contributions of this paper are as follows.\\
\noindent\textbf{(C1) Estimands for Groups of Outlets.} The pooled and the typical-outlet differences written for outlets, the condition under which they coincide and a variance partition that measures how much of the variation between outlets a label accounts for.\\
\noindent\textbf{(C2) Model-Based Checks of Outlet-Level Tests.} A check of the candidate tests by simulation from a beta-binomial model under the observed design (i.e., the outlets' sizes, the group sizes and each group's own dispersion), which provides a calibrated $p$-value where no test holds its level provided the outlet model fits (which fails when one or two outlets deviate substantially from their group), and a general simulation over 144 designs, which shows when each test does.\\
\noindent\textbf{(C3) Outlet-Disjoint Evaluation of Classifiers.} An evaluation on unseen outlets with outlet-level metrics and a probe of how much outlet identity a classifier's representation carries.\\
\noindent\textbf{(C4) Outlet-Level Checks of Measurement with a Language Model.} Validation by outlet, a second model of another family and randomly drawn passages as a control for the model's own selection.\\
\noindent\textbf{(C5) An Open-Source Package and a Romanian Application.} \texttt{outletwise}, a tested Python package (Section~\ref{sec:software}) that computes these quantities from outlet-level counts for any two groups of clusters, separate from the replication code of the study, and an application of the methodology to the Romanian outlets, where each choice changes a conclusion.

The rest of the paper is structured as follows.
Section~\ref{sec:related} reviews work on source labels, inference with few clusters, classifiers trained on source labels, and measurement with language models.
Section~\ref{sec:methodology} presents the methodology: the two estimands, the variance partition, the outlet-level tests and their model-based checks under the observed design, the outlet-level checks of measurement and classification, and the \texttt{outletwise} package that implements them.
Section~\ref{sec:data} describes the Romanian application: the list, the outlets, the corpus, the content measures.
Section~\ref{sec:results} reports the results by research question, discusses them and details the limitations.
Section~\ref{sec:conclusions} concludes the paper, revisits the research questions and outlines future work.
Finally, Appendix~\ref{app:a} reports the validation checks.
Sections, tables and figures marked Supplementary are in the supplementary material.

\section{Related Work}
\label{sec:related}
Source-level labels rely on the assumption that reliability is a fairly stable property of an outlet~\citep{baly2018}.
Lists compiled by fact-checkers, journalists and rating services classify domains rather than stories.
Consequently, exposure studies rely on these lists to measure how much of what people see comes from unreliable sources~\citep{grinberg2019}.
For these purposes, the outlet is the natural unit.
However, when the same labels are used to build text corpora in which every article inherits the label of its outlet~\citep{gruppi2022nela,norregaard2019nela}, the unit silently shifts from the outlet to the article.
A source label indicates that an outlet has published misinformation, not that a given article is false.
This aligns with conceptual work on ``fake news'', which carefully distinguishes among the various kinds of content and intent the term covers~\citep{egelhofer2019,tandoc2018}.
Outlets grouped by such labels also differ widely in genre, ideology and professionalism~\citep{heft2020breitbart,holt2019alternative,rae2021,stetka2021nobody}.
Whether the outlets of a group share a style, an agenda, or a tone is an empirical question about outlets, and descriptive studies of how the outlets of each group write and what they write about~\citep{horne2017,potthast2018,rashkin2017} usually answer it from article counts.

Groups of outlets are small populations.
The information that a comparison carries is bounded by the number of outlets, not by the number of articles~\citep{hayes2006,snijders2012}, a constraint familiar from cross-national multilevel models with few countries~\citep{bryan2016multilevel,stegmueller2013}, and tests that count articles or mentions as independent overstate its precision by orders of magnitude~\citep{hurlbert1984}.

Leaving the unit implicit leads to two inferential errors.
The first is the atomistic fallacy of multilevel analysis~\citep{diezroux1998}, which occurs when researchers describe the outlets of a group based purely on article or mention counts (e.g., assuming an entire group of outlets is negative just because two highly prolific outlets within it are).
The second is the ecological fallacy~\citep{robinson1950}, which incorrectly assumes that every individual outlet in a group reflects the traits of its pooled content.
Cluster-randomized trials face the same nesting and distinguish a cluster-average from an individual-average estimand~\citep{kahan2023,seaman2014,williamson2003}, but common analyses for few clusters, such as cluster-level and rank tests and mixed models or cluster-robust variances with small-sample corrections~\citep{leyrat2018small}, rely on assumptions that groups of outlets can violate (Section~\ref{sec:inference}).

The measured performance of detectors of unreliable news depends on the dataset, the evaluation setup and the metric~\citep{bozarth2020}.
Detectors of growing capacity (ranging from document embeddings and transformer ensembles to architectures incorporating social context) have been benchmarked on such corpora.
A prominent example is the FakeNewsCorpus, where labels are derived directly from the publishing domains~\citep{FakeNewsCorpus}.
Models trained on outlet-labeled data can score well by memorizing the mapping from site to label, so their accuracy drops when the training and test data share no site~\citep{zhou2021hidden}.
For this reason, the Romanian satire corpus SaRoCo assigns training and test articles to different sources~\citep{rogoz2021saroco}.
Neural classifiers readily learn such shortcuts~\citep{geirhos2020,gururangan2018}, and style-based attacks on fake-news detectors exploit the resulting weakness~\citep{wu2024sheepdog}.
Earlier work recommended outlet- and date-disjoint splits~\citep{bozarth2020,zhou2021hidden}.
We build on this work with outlet-level metrics of what a classifier recognizes and a linear probe of how much outlet identity its representation carries.

Large language models make content measures cheap at scale and match or exceed crowd workers on several annotation tasks~\citep{gilardi2023,tornberg2023}.
However, their performance varies across tasks~\citep{pangakis2023,chae2026llms}, zero-shot models do not always follow codebook definitions~\citep{halterman2025codebook}, and the choice of model and prompt alone can change the conclusions of a study~\citep{baumann2025hacking}.
Errors that do not differ between groups pull group shares toward each other and artificially attenuate the differences~\citep{teblunthuis2024}.
Validation against human labels~\citep{krippendorff2018} and design-based corrections of model-produced shares~\citep{egami2023dsl} address these risks at the level of documents.
In contrast, comparisons of groups of outlets require them at the level of outlets, since the errors of a model may differ between outlets, and a conclusion may hold for one model's reading of the texts but not for another's.

\section{Methodology}
\label{sec:methodology}
This section presents the proposed methodology for comparing groups of outlets: the two estimands and the condition under which they diverge, a partition of the variation between outlets, the outlet-level tests together with the checks that establish whether they hold their level under a given design, and the outlet-level checks of measurement with a language model and of classifiers trained on source labels.

\subsection{Defining the Estimands}
\label{sec:estimands}

\begin{table}[!ht]
\setlength{\tabcolsep}{4pt}
\tbl{Notation}
{\begin{tabular}{@{}l>{\raggedright\arraybackslash}p{0.78\textwidth}@{}}
\toprule
Symbol & Definition \\
\midrule
$i$ & An outlet (a news site) \\
$g$ & A group of outlets, $g \in \{A, B\}$, with $i \in g$ and $A \cap B = \emptyset$ \\
$A$ & Comparison group (in our application, the established newsrooms) \\
$B$ & Labeled group (in our application, the listed outlets) \\
$m_g$ & Number of outlets of group $g$, $m_g = |g|$ \\
$n_i$ & Volume of outlet $i$: its number of units (articles or mentions) \\
$n'_i$ & Number of units of outlet $i$ with the property, $0 \le n'_i \le n_i$ \\
$\bar{n}_g$ & Mean volume of the outlets of group $g$ \\
$w_i$ & Weight of outlet $i$ ($n_i$ for the pooled share, 1 for the mean outlet share) \\
$p_i$ & True share of outlet $i$: probability that one of its units has the property \\
$\hat{p}_i$ & Observed share of outlet $i$, $n'_i / n_i$ \\
$\bar{p}_g$ & Mean outlet share of group $g$: each outlet weighted equally \\
$\hat{\bar{p}}_g$ & Mean observed share of group $g$ \\
$\bar{p}^{\,\mathrm{pool}}_g$ & Pooled share of group $g$: each outlet weighted by its volume \\
$\bar{p}^{\,w}_g$ & Mean share of group $g$ with weights $w_i$ \\
$\mathrm{Cov}_g(n, p)$ & Covariance between the volumes and the true shares of the outlets of group $g$ \\
$\Delta$ & Typical-outlet difference, $\bar{p}_B - \bar{p}_A$; between population means, $\mu_B - \mu_A$ \\
$\hat{\Delta}$ & Estimate of $\Delta$: difference of the mean observed shares of the two groups \\
$\hat{\Delta}^2$ & Square of $\hat{\Delta}$; on average it exceeds $\Delta^2$ by the sampling variance of $\hat{\Delta}$ \\
$\widehat{\Delta^2}$ & Estimate of $\Delta^2$: $\hat{\Delta}^2$ minus the estimated sampling variance of $\hat{\Delta}$, truncated at zero \\
$\Delta^{\mathrm{pool}}$ & Pooled difference, $\bar{p}^{\,\mathrm{pool}}_B - \bar{p}^{\,\mathrm{pool}}_A$ \\
$\mu_g$ & Mean of the true shares in the population of outlets of group $g$ (also the mean parameter of the beta-binomial model) \\
$\mu^{\mathrm{pool}}_g$ & Pooled share in the population of outlets of group $g$, $E[n_i p_i \mid i \in g] / E[n_i \mid i \in g]$ \\
$\sigma^2_g$ & Between-outlet variance of group $g$: variance of the true shares in a population of comparable outlets \\
$\hat{\sigma}^2_g$ & Method-of-moments estimate of $\sigma^2_g$ \\
$s^2_g$ & Sample variance of the observed shares of group $g$ \\
$\sigma^2$ & Variance of the true share of an outlet drawn from group $B$ with probability $\pi$ and from group $A$ otherwise \\
$\pi$ & Proportion of outlets in group $B$, $m_B / (m_A + m_B)$ \\
$d$ & Standardized difference: $\Delta$ divided by the square root of the mean of $\sigma^2_A$ and $\sigma^2_B$ \\
$H_0$, $H_1$ & Null and alternative hypotheses of the typical-outlet difference in a population of outlets: $\Delta = 0$ and $\Delta \neq 0$ (two-sided) \\
$H^{\mathrm{obs}}_0$, $H^{\mathrm{obs}}_1$ & Null and alternative hypotheses of the typical-outlet difference of the observed outlets: $\bar{p}_B - \bar{p}_A = 0$ and $\bar{p}_B - \bar{p}_A \neq 0$ (two-sided) \\
$H^{\mathrm{pool}}_0$, $H^{\mathrm{pool}}_1$ & Null and alternative hypotheses of the pooled difference in a population of outlets: $\mu^{\mathrm{pool}}_B - \mu^{\mathrm{pool}}_A = 0$ and $\mu^{\mathrm{pool}}_B - \mu^{\mathrm{pool}}_A \neq 0$ (two-sided) \\
$H^{\mathrm{pool,obs}}_0$, $H^{\mathrm{pool,obs}}_1$ & Null and alternative hypotheses of the pooled difference of the observed outlets: $\Delta^{\mathrm{pool}} = 0$ and $\Delta^{\mathrm{pool}} \neq 0$ (two-sided) \\
$\epsilon$ & Equivalence margin (smallest effect size of interest, 5 percentage points); the equivalence test has the null hypothesis $|\Delta| \ge \epsilon$ and the alternative $|\Delta| < \epsilon$ \\
\bottomrule
\end{tabular}}
\begin{tabnote}
\textit{Note.} A subscript $A$ or $B$ in place of $g$ refers to that group (e.g., $m_A$, $\sigma^2_B$). A hat marks an estimate computed from the observed shares. Differences are taken as $B$ minus $A$.
\end{tabnote}
\label{tab:notation}
\end{table}

Let outlet $i$ belong to group $g$, with $i \in g$, $g \in \{A, B\}$, $A \cap B = \emptyset$ and $m_g = |g|$.
Table~\ref{tab:notation} lists the notation.
In our application (Section~\ref{sec:data}), $A$ holds the $m_A = 21$ established newsrooms and $B$ the $m_B = 10$ listed outlets, so every difference in this article is taken as $B$ minus $A$ (listed minus established).

Assume outlet $i$ publishes $n_i$ units (e.g., articles or mentions of actors), $n'_i$ of which ($0 \le n'_i \le n_i$) exhibit a specific property, such as belonging to a certain topic or displaying negative polarity toward an actor.
Its observed share $\hat{p}_i = n'_i / n_i$ estimates its true share $p_i$, i.e., the probability that one of its units exhibits the property.

Two quantities describe a group $g$.
Both are defined on the true shares, and replacing $p_i$ with $\hat{p}_i$ gives their estimates.
The \emph{pooled share} $\bar{p}^{\,\mathrm{pool}}_g$, defined in Equation~\eqref{eq:pooled_share}, weights each outlet by its volume $n_i$ and is the share of the property in all that the group publishes.
The \emph{mean outlet share} $\bar{p}_g$, defined in Equation~\eqref{eq:mean_share}, gives each of the $m_g$ outlets the same weight and describes the typical outlet of the group.
In both equations, the sums run over the outlets of group $g$.

\begin{equation}
\bar{p}^{\,\mathrm{pool}}_g = \frac{\sum_{i \in g} n_i p_i}{\sum_{i \in g} n_i}
\label{eq:pooled_share}
\end{equation}
\begin{equation}
\bar{p}_g = \frac{1}{m_g} \sum_{i \in g} p_i
\label{eq:mean_share}
\end{equation}
The ``typical outlet'' is the average outlet (the cluster average of cluster-randomized trials), not the median outlet; where one or two outlets lie far from the rest, the two can differ (Section~\ref{sec:res_topics}).

The \emph{pooled difference} $\Delta^{\mathrm{pool}}$, defined in Equation~\eqref{eq:pooled_diff}, and the \emph{typical-outlet difference} $\Delta$, defined in Equation~\eqref{eq:typical_diff}, compare the groups through these two quantities and address fundamentally different questions.
\begin{equation}
\Delta^{\mathrm{pool}} = \bar{p}^{\,\mathrm{pool}}_B - \bar{p}^{\,\mathrm{pool}}_A
\label{eq:pooled_diff}
\end{equation}
\begin{equation}
\Delta = \bar{p}_B - \bar{p}_A
\label{eq:typical_diff}
\end{equation}
While the pooled difference describes the overall content a group publishes, the typical-outlet difference asks whether the underlying outlets carrying one label actually differ from those carrying the other.
Although both metrics have value, we argue that the typical-outlet difference addresses the core claim made by source-level labels more directly.

The two differences are related by Equation~\eqref{eq:divergence}, which writes the pooled difference as the typical-outlet difference plus a correction that depends, in each group, on how the volumes and the shares of its outlets covary.
In this correction, $\bar{n}_g$, defined in Equation~\eqref{eq:mean_volume}, is the mean volume of the outlets of group $g$, and $\mathrm{Cov}_g(n, p)$, defined in Equation~\eqref{eq:cov}, is the covariance between their volumes and true shares.

\begin{equation}
\Delta^{\mathrm{pool}} = \Delta + \frac{\mathrm{Cov}_B(n, p)}{\bar{n}_B} - \frac{\mathrm{Cov}_A(n, p)}{\bar{n}_A}
\label{eq:divergence}
\end{equation}
\begin{equation}
\bar{n}_g = \frac{1}{m_g} \sum_{i \in g} n_i
\label{eq:mean_volume}
\end{equation}
\begin{equation}
\mathrm{Cov}_g(n, p) = \frac{1}{m_g} \sum_{i \in g} \left(n_i - \bar{n}_g\right)\left(p_i - \bar{p}_g\right)
\label{eq:cov}
\end{equation}

The two estimands coincide if, in each group, the volume of an outlet is uncorrelated with its share (i.e., $\mathrm{Cov}_g(n, p)$ of Equation~\eqref{eq:cov} is zero), and more generally whenever the two covariance terms of Equation~\eqref{eq:divergence} cancel.
A prolific outlet with an unusual share moves the pooled difference without moving the typical one.
An article-level analysis estimates the pooled difference (and a mention-level analysis a mention-weighted version of it), whether or not it states so.
In terms of cluster-randomized trials, $\Delta^{\mathrm{pool}}$ is the individual-average estimand and $\Delta$ the cluster-average estimand, while Equation~\eqref{eq:divergence} gives the condition under which cluster size is informative~\citep{kahan2023,seaman2014,williamson2003}.

A simple example illustrates how far the two estimands can diverge.
Suppose group $A$ has one outlet with 10\,000 articles, 20\% of them about some topic, and four outlets with 500 articles each, 50\% of them about it, while group $B$ has five outlets with 1\,000 articles each, 35\% of them about it.
The pooled shares are 25\% in $A$ vs.\ 35\% in $B$, a difference of $+10$ points, whereas the typical outlets devote 44\% and 35\% to the topic, a difference of $-9$ points.
Group $B$ covers the topic more, while its typical outlet covers it less.

Both estimands are special cases of a difference of weighted mean shares, $\bar{p}^{\,w}_B - \bar{p}^{\,w}_A$, with $\bar{p}^{\,w}_g$ defined in Equation~\eqref{eq:weighted_share}, and Equation~\eqref{eq:divergence} holds for any weights $w_i$ in place of $n_i$, also in Equations~\eqref{eq:mean_volume} and~\eqref{eq:cov}.

\begin{equation}
\bar{p}^{\,w}_g = \frac{\sum_{i \in g} w_i p_i}{\sum_{i \in g} w_i}
\label{eq:weighted_share}
\end{equation}

The choice of weights follows directly from the research question.
Studies investigating what a group of sources produces require volume weights ($w_i = n_i$, generating the pooled difference).
In contrast, studies of what audiences actually encounter require reach weights~\citep{guess2020exposure,allen2020scale}, for which volume is only a valid proxy if audiences scale proportionally with output.
Finally, studies asking whether the sources classified by a label share an underlying trait (which is exactly what a domain rating asserts) require equal weights (the typical-outlet difference).

Equal weights do not remove the arbitrariness of weighting; rather, they shift it from volume to the sampling frame, since the typical-outlet difference depends on which outlets each group contains (in our application, an established outlet with 31 articles counts as much as one with 45\,444).
Choosing the frame, and any minimum volume, is part of choosing the estimand and should be reported with it.
In a corpus, $n_i$ is the number of units collected, not published, and when outlets were collected over different periods, both estimands mix differences between outlets with differences between months, so check conclusions with each outlet's share adjusted for its months of collection.
Choosing the estimand before reading the results, and phrasing summary statements accordingly, avoids both the atomistic and the ecological fallacies described in Section~\ref{sec:related} (answering \textbf{RQ1}).

\subsection{Variance Partitioning}\label{sec:partition}

A difference between groups, however it is tested, does not show whether the label organizes the outlets.
In this case, the outlets of each group are treated as draws from a population of comparable outlets (target (b) of Section~\ref{sec:inference}).

Let $\mu_g$ and $\sigma^2_g$ be the mean and the variance of the true shares $p_i$ in the population of group $g$ (the latter is its between-outlet variance), $\pi = m_B / (m_A + m_B)$ the proportion of outlets that belong to group $B$ and $\sigma^2$ the variance of the true share of an outlet drawn from group $B$ with probability $\pi$ and from group $A$ otherwise.
By the law of total variance, $\sigma^2$ is the sum of the two terms in Equation~\eqref{eq:partition}.
The first term, $\pi (1 - \pi) \Delta^2$, with $\Delta = \mu_B - \mu_A$, the typical-outlet difference of Equation~\eqref{eq:typical_diff} taken between the population means of the two groups, is the variation between the groups.
The rest of the equation is the variation between outlets of the same group, i.e., the mean of the two between-outlet variances weighted by the proportion of outlets in each group.

\begin{equation}
\sigma^2 = \pi (1 - \pi) \Delta^2 + \left[\pi \sigma^2_B + (1 - \pi) \sigma^2_A\right]
\label{eq:partition}
\end{equation}

Divided by $\sigma^2$, the first term gives the proportion of between-outlet variation accounted for by the label, interpreted purely descriptively (as in an analysis of variance) without implying causality.
It is the analogue of the share of between-study variance that a moderator explains in a meta-regression~\citep{borenstein2009}, with outlets in place of studies.

We estimate $\sigma^2_g$ by an unweighted version of the method of moments of \citet{dersimonian1986}, as the sample variance $s^2_g$ of the observed shares of group $g$, defined in Equation~\eqref{eq:sample_var} with $\hat{\bar{p}}_g$ their mean, minus the mean of their binomial variances, each estimated without bias; Equation~\eqref{eq:sigma_hat} gives this estimate $\hat{\sigma}^2_g$ (none of ours is truncated at zero).
The estimated typical-outlet difference $\hat{\Delta}$ is the difference between the mean observed shares of the two groups, and its square $\hat{\Delta}^2$ is biased upward by the sampling variance of $\hat{\Delta}$, which $s^2_B / m_B + s^2_A / m_A$ estimates.
Equation~\eqref{eq:sq_diff} gives the estimate $\widehat{\Delta^2}$ of $\Delta^2$ by subtracting this estimate from $\hat{\Delta}^2$ and truncating the result at zero, so that the label is credited with no share where the groups differ less than sampling alone would make them differ.

\begin{equation}
s^2_g = \frac{1}{m_g - 1} \sum_{i \in g} \left(\hat{p}_i - \hat{\bar{p}}_g\right)^2
\label{eq:sample_var}
\end{equation}

\begin{equation}
\hat{\sigma}^2_g = \max\left(0,\; s^2_g - \frac{1}{m_g} \sum_{i \in g} \frac{\hat{p}_i (1 - \hat{p}_i)}{n_i - 1}\right)
\label{eq:sigma_hat}
\end{equation}

\begin{equation}
\widehat{\Delta^2} = \max\left(0,\; \hat{\Delta}^2 - \frac{s^2_B}{m_B} - \frac{s^2_A}{m_A}\right)
\label{eq:sq_diff}
\end{equation}

Because the share depends on $\pi$, which reflects how many outlets of each kind were sampled, we also report it for balanced groups ($\pi = 1/2$), together with the standardized difference $d$ of Equation~\eqref{eq:std_diff}, i.e., the typical-outlet difference divided by the square root of the mean of the two between-outlet variances.
\begin{equation}
d = \frac{\Delta}{\sqrt{(\sigma^2_A + \sigma^2_B)/2}}
\label{eq:std_diff}
\end{equation}
We estimate $d$ by replacing $\sigma^2_A$ and $\sigma^2_B$ with $\hat{\sigma}^2_A$ and $\hat{\sigma}^2_B$, and $\Delta$ with the square root of $\widehat{\Delta^2}$, taken with the sign of $\hat{\Delta}$.

With few outlets, the interval of the share is wide, so a share estimated at zero does not indicate that the label is irrelevant.
Finally, the binomial within-outlet variance assumes that the units of an outlet are independent, which mentions in the same article are not, so for mention shares, $\hat{\sigma}^2_g$ is somewhat overstated (answering \textbf{RQ3}).

\subsection{Testing Strategies for Unequal Clusters}
\label{sec:inference}

\paragraph{What the tests refer to} A comparison of groups of outlets can target 
(a) the observed outlets in the observed period, uncertain only because each outlet's share is estimated from a finite number of units; 
(b) the typical outlet of a population of comparable outlets, of which the observed ones are treated as draws, which is what an outlet-level test addresses; or 
(c) the volume-weighted content of the observed outlets (the pooled share).
When a group is close to a census, as our listed outlets are, the population in (b) is hypothetical (e.g., the sites that a list compiled in the same way at another time would include), and the null hypothesis of a permutation test is that outlets are exchangeable, not that the label was assigned at random, which it was not.
We take (b) as the primary target because a source label is a claim about a kind of site rather than about the sites that one list happened to name, whereas (a), which carries only the within-outlet error, describes the observed outlets.

\paragraph{Hypotheses} Each comparison tests one pair of hypotheses about one property (e.g., the share of articles about the economy topic).
Which pair applies depends on the estimand and on the target.
For the typical-outlet difference, with $\mu_g$ the mean of the true shares in the population of group $g$ (Section~\ref{sec:partition}), the null hypothesis $H_0$ is that the typical outlets of the two groups do not differ, and the alternative hypothesis $H_1$ is that they differ, in either direction, as stated in Equation~\eqref{eq:hyp_typical}.

\begin{equation}
H_0\colon \Delta = \mu_B - \mu_A = 0 \qquad \text{vs.} \qquad H_1\colon \Delta \neq 0
\label{eq:hyp_typical}
\end{equation}

Under target (a), $H^{\mathrm{obs}}_0$ and $H^{\mathrm{obs}}_1$ state the same of the mean true shares of the observed outlets, $\bar{p}_A$ and $\bar{p}_B$ of Equation~\eqref{eq:mean_share}, as stated in Equation~\eqref{eq:hyp_obs}.

\begin{equation}
H^{\mathrm{obs}}_0\colon \bar{p}_B - \bar{p}_A = 0 \qquad \text{vs.} \qquad H^{\mathrm{obs}}_1\colon \bar{p}_B - \bar{p}_A \neq 0
\label{eq:hyp_obs}
\end{equation}

For the pooled difference, $H^{\mathrm{pool}}_0$ and $H^{\mathrm{pool}}_1$ state the same of the pooled shares of the two populations, i.e., that the content of the two groups does not differ in the property, and that it does, as stated in Equation~\eqref{eq:hyp_pool}.
In it, $\mu^{\mathrm{pool}}_g$, defined in Equation~\eqref{eq:pooled_pop}, is the pooled share of the population of group $g$, and $E[\,\cdot \mid i \in g]$ is the expectation over the outlets of that population.

\begin{equation}
H^{\mathrm{pool}}_0\colon \mu^{\mathrm{pool}}_B - \mu^{\mathrm{pool}}_A = 0 \qquad \text{vs.} \qquad H^{\mathrm{pool}}_1\colon \mu^{\mathrm{pool}}_B - \mu^{\mathrm{pool}}_A \neq 0
\label{eq:hyp_pool}
\end{equation}

\begin{equation}
\mu^{\mathrm{pool}}_g = \frac{E[n_i p_i \mid i \in g]}{E[n_i \mid i \in g]}
\label{eq:pooled_pop}
\end{equation}

Under target (c), $H^{\mathrm{pool,obs}}_0$ and $H^{\mathrm{pool,obs}}_1$ state the same of the pooled shares of the observed outlets, i.e., of $\Delta^{\mathrm{pool}}$ of Equation~\eqref{eq:pooled_diff}, as stated in Equation~\eqref{eq:hyp_pool_obs}.

\begin{equation}
H^{\mathrm{pool,obs}}_0\colon \Delta^{\mathrm{pool}} = 0 \qquad \text{vs.} \qquad H^{\mathrm{pool,obs}}_1\colon \Delta^{\mathrm{pool}} \neq 0
\label{eq:hyp_pool_obs}
\end{equation}

The outlet-level tests of this section address $H_0$ and $H^{\mathrm{pool}}_0$, whereas $H^{\mathrm{obs}}_0$ and $H^{\mathrm{pool,obs}}_0$, which carry only the within-outlet error, are addressed by the $z$ test of Supplementary Section~\ref{sec:supplementary-specifications} and by article-level tests.
The alternatives are two-sided because \textbf{RQ6} asks whether the groups differ, not in which direction, and because a direction chosen after an initial analysis of the same data (Section~\ref{sec:setup}) would not be a prediction.
Rejecting $H_0$ thus supports a difference between the typical outlets, with its sign read from $\hat{\Delta}$, whereas not rejecting it does not show that they are alike, which the minimum detectable effects and the equivalence tests of this section address.

\paragraph{Permutation of group labels} Reassigning the labels across outlets keeps the outlet as the unit~\citep{ernst2004}, and the test is exact under the null hypothesis that the outlets of both groups are exchangeable, i.e., that they come from one distribution, in both their shares and their volumes.
However, the hypothesis of interest is the weaker $H_0$ of Equation~\eqref{eq:hyp_typical}, equal means whatever the spread, and its alternative $H_1$ is that the means differ, not that the distributions do.
When the groups differ in size and dispersion, the permutation test of an unstandardized difference is not valid for this weaker hypothesis, which is the Behrens-Fisher problem of randomization inference~\citep{chung2013,janssen1997,romano1990}, rejecting too often when the smaller group is more dispersed (a characteristic typical of listed outlets).

\emph{Studentizing} the statistic restores asymptotic validity where the groups differ in size.
Permuting the Welch $t$ statistic~\citep{welch1947} of the typical-outlet difference, or the cluster-robust $t$ statistic of the pooled difference, gives a test that is exact under exchangeability and asymptotically valid for equal means with unequal variances~\citep{chung2013,janssen1997}.
Where the groups have the same number of outlets, the Welch statistic is an increasing function of the absolute difference of the means, so the studentized and the plain permutation tests of the typical-outlet difference are the same test, and both exceed their level when one group is far more dispersed (Section~\ref{sec:calibration}).
A confidence interval for $\Delta$ follows by inverting the studentized test under an additive shift.
Because an additive shift can push a share near zero below zero, these intervals are those of a location model; a shift on the logit scale is an alternative.

\paragraph{Cluster-robust and bootstrap tests} Regressing outlet shares on a group indicator, with weights $w_i = n_i$ for the pooled difference and equal weights for the typical one, gives the same estimates.
With few clusters, the cluster-robust variance requires the bias-reduced CR2 correction and Satterthwaite degrees of freedom~\citep{bell2002,pustejovsky2018}.
Reducing each cluster to one estimate and applying a $t$-test is an established route to inference with few, heterogeneous clusters~\citep{ibragimov2010tstat,canay2017randomization}.

The wild cluster bootstrap~\citep{cameron2008} is unreliable when one group has few clusters of very different sizes~\citep{mackinnon2017,mackinnon2018,mackinnon2023guide}.
Similarly, other cluster-robust methods fail when few clusters are treated~\citep{conley2011}.
Finally, rank tests on outlet shares, such as the Mann-Whitney test, ask whether an outlet of one group tends to exceed an outlet of the other, not whether the means differ, and with unequal dispersions, they do not control the error rate for the latter hypothesis~\citep{fagerland2009}.

\paragraph{Model-based tests} A binomial mixed model with an outlet random intercept~\citep{snijders2012} estimates a conditional odds ratio, on a different scale and with a different implicit weighting than either estimand, and assumes one between-outlet variance for both groups~\citep{seaman2014}.
A mixed model with small-sample corrections~\citep{elff2021,mcneish2016} extended with a random-intercept variance for each group, and the Brunner-Munzel test~\citep{neubert2007}, would each remove an assumption but still target another quantity (a conditional effect on the logit scale, or the rank hypothesis), and we did not evaluate them.
In contrast, a beta-binomial model with its own dispersion for each group avoids both assumptions.
Its mean parameter $\mu_g$ is the mean of the true shares of a population of outlets (i.e., the typical-outlet share on the probability scale), and its maximum-likelihood estimate weights an outlet by its precision, so that an outlet with a dozen units counts less than one with thousands (partial pooling).
We test $H_0\colon \mu_A = \mu_B$ (i.e., that the mean parameter of the established outlets, $\mu_A$, equals that of the listed outlets, $\mu_B$) against $H_1\colon \mu_A \neq \mu_B$ by a likelihood-ratio test with the dispersion of each group free.
We evaluate it against a parametric bootstrap of the fitted null model, because its usual reference, the $\chi^2$ distribution with one degree of freedom that the likelihood-ratio statistic follows only asymptotically, is liberal with few outlets.

\paragraph{Checking a test under the observed design} Asymptotic validity says little about 10 outlets.
For every comparison, we simulate null datasets (i.e., datasets in which the null hypothesis holds) that keep the observed volumes $n_i$ and group sizes, draw the true share of each outlet from a beta distribution with the dispersion of its own group (its concentration held fixed when its mean is moved), put both groups at the mean of all outlet shares and draw binomial counts given the true shares.
The share of 2\,000 null datasets in which a test rejects at the significance level $\alpha = 0.05$ (999 permutations or bootstrap draws per test) estimates its Type I error rate (Monte Carlo standard error of about 0.005), and a test holds its level if this rate lies between 0.025 and 0.075, Bradley's liberal criterion~\citep{bradley1978}.
Four alternative null designs check the sensitivity of this simulation to its own assumptions (Supplementary Section~\ref{sec:supplementary-calibration}).

Where a test does not hold its level, its observed $p$-value can be evaluated against its simulated null distribution, which gives a \emph{calibrated} $p$-value: a parametric bootstrap $p$-value~\citep{davison1997bootstrap} from a model fitted to the same data, which need not be uniform under the null~\citep{robins2000pvalues}.
It is only as valid as the beta-binomial description of the outlets and fails where one or two outlets lie far above the rest of their group (Section~\ref{sec:calibration}).
The general simulation checks this double use of the data by refitting the model to every simulated dataset.

\paragraph{A general simulation} 
Following recommendations for simulation studies~\citep{morris2019simulation}, we ran a factorial simulation to check whether our recommendations hold beyond the observed design.
We varied four factors: (i) the numbers of outlets in the established and the listed group ($5$ and $5$, $10$ and $10$, $21$ and $10$, and $42$ and $20$); (ii) the ratio of the between-outlet variance of the listed group to that of the established group ($1$, $4$ and $16$); (iii) the distribution of the true shares (a beta, a logit-normal or a skewed mixture distribution, with the mixture placing about 10\% of the outlets well above the group mean); and (iv) the volumes of the outlets (500 units for every outlet, or log-normal volumes spanning about three orders of magnitude).
With unequal volumes, we also varied the correlation between the log volume of an outlet and its true share ($-0.5$, $0$ and $0.5$, on the normal-scores scale of a Gaussian copula).
Where volume and share are correlated, and the groups differ in dispersion, the two estimands diverge, so every test was checked under the null hypothesis of the estimand it targets ($H_0$ or $H^{\mathrm{pool}}_0$) as well as under the other one (the slow mixed model only under the typical-outlet null).

In each of the 144 designs (36 with equal and 108 with unequal volumes), 1\,000 null datasets estimate the Type I error rate, 400 datasets under $H_1$, with a typical-outlet difference of one root-mean between-outlet standard deviation, estimate the power and 200 of these estimate the coverage of 95\% intervals.
In 12 designs, the calibrated $p$-value was itself checked by evaluating each null dataset against its own parametric bootstrap.
The grid stops at a sixteen-fold variance ratio, and for comparisons beyond it, the check under the observed design serves as the guide (answering \textbf{RQ2}).

\paragraph{What nonsignificant results rule out} With few outlets, a nonsignificant test may only mean that a difference could not be detected~\citep{button2013,gelman2014}.
To quantify what such results rule out, we use the same simulation to find the minimum detectable effect (MDE) of the primary test for each comparison.
We define the MDE as the smallest shift of the mean of the listed group, in steps of 1 percentage point, that the test detects in at least 80\% of 200 datasets at $\alpha = 0.05$.
We find this shift in both directions and take the larger of the upward and the downward values.
The Monte Carlo standard error of the estimated power is about 2.8 percentage points, so the resulting MDEs are only approximate, to within about one step.
Additionally, we test equivalence~\citep{lakens2018tutorial,schuirmann1987} against a smallest effect size of interest.
An equivalence test reverses the roles of the hypotheses: its null hypothesis is that the typical outlets differ by at least the margin $\epsilon$ ($|\Delta| \ge \epsilon$), and its alternative is that they differ by less ($|\Delta| < \epsilon$).
A difference is equivalent to zero (i.e., this null hypothesis is rejected) if its 95\% interval lies within the margin, which is stricter than the standard two one-sided tests at $\alpha = 0.05$, for which the 90\% interval suffices.

\subsection{Validating LLM Measurements}
\label{sec:measurement}
To address the outlet-level risks of measurement with a language model (Section~\ref{sec:related}), we implement three checks.
The first check is validation against human labels by outlet.
We sample the same number of the model's labels from every outlet, spread over the values of the label, and have a share of them annotated twice, so that the agreement between annotators~\citep[Krippendorff's $\alpha$;][]{krippendorff2018}, the accuracy of the model by outlet and group, and corrected outlet shares~\citep[design-based supervised learning;][]{egami2023dsl} can be estimated.
While such a sample only confirms whether the model's positive findings are correct, it does not capture false negatives.
To estimate what the model misses, annotators also identify the targets of randomly drawn passages without seeing the model's output.

The second check is a model of another family that re-reads a per-outlet sample of the same passages, with the outlet-level comparisons repeated on the articles that both models read.
This check covers the reading of the passages, not their selection.

The third check applies if the model selects what it reads (here, passages that evaluate an actor).
In this case, for a random sample of articles, the model also reads one passage drawn at random without knowing it.
We compute the group difference in these passages and compare it with the difference in the model's own selections from the same articles.
This comparison estimates what the selection adds (answering \textbf{RQ5}).

\subsection{Outlet-Disjoint Classifier Evaluation}
\label{sec:evaluation}
Because a classifier trained on outlet-labeled data can memorize the mapping from site to label~\citep{zhou2021hidden}, a form of leakage through grouped data~\citep{kapoor2023leakage}, we compare random folds with folds that hold out whole outlets, i.e., group-wise cross-validation~\citep{roberts2017crossvalidation}.
We repeat the outlet-disjoint evaluation over 20 partitions of the outlets and by leaving out each outlet in turn, and we report both ranking metrics (i.e., the area under the ROC and precision-recall curves) and outlet-level ones, namely the recall of the articles of each held-out outlet, averaged over outlets, and the share of held-out outlets that the majority of their articles assigns to the correct group.

A linear outlet probe~\citep{belinkov2022probing} measures how much outlet identity the representation of a classifier carries, i.e., the accuracy with which a linear classifier on the representation identifies the outlet of an article in five-fold cross-validation, before and after fine-tuning.
Finally, paired tests over held-out outlets compare classifiers on the same outlets (answering \textbf{RQ4}).

\subsection{Software}
\label{sec:software}
We implemented the methods in \href{https://github.com/DS4AI-UPB/outletwise}{\texttt{outletwise}}, an open-source Python package that depends only on NumPy, pandas, SciPy and scikit-learn.
Its input is one row per outlet: the outlet, its group, its number of units $n_i$ and the number of them with the property.
From this table, it computes both estimands, the studentized permutation tests and the intervals that invert them, the comparison tests of Section~\ref{sec:inference}, the variance partition of Equation~\eqref{eq:partition}, and the check under the observed design: each test's rejection rate in simulated null datasets, the calibrated $p$-value and the minimum detectable effect.
The primary test and its check take five lines, as demonstrated in Code Sample~\ref{lst:code}:

\begin{lstlisting}[language=Python, caption={The primary test, its interval and its check under the observed design with \texttt{outletwise}}, label=lst:code]
c = ow.OutletCounts.from_frame(df, group_b="listed")
res = ow.studentized_permutation_test(c, statistic="mean", exact=True)
lo, hi = ow.shift_interval(c, studentized=True)
check = ow.rejection_rates(c, ow.candidate_tests(999, 999), sims=2000,
                           observed={"studentized_mean": res["p"]})
\end{lstlisting}

Because the package is universal and requires only outlet-level counts, researchers can verify tests without sharing full texts: the outlets can be any clusters of units in two groups, such as social media accounts and their posts.
It compares two groups on binary properties, without covariates, and handles continuous measures only through the studentized test of outlet means.

The replication code of this study is released separately.
It installs a pinned version of the package and contains the full pipeline of the application, with every setting that changes a result in one configuration file, and a synthetic demonstration that runs every step without the data.

 \section{Romanian Outlets on a List of Disinformation Sites}
\label{sec:data}
We apply the methodology to Romanian news outlets collected in 2026, grouped according to a 2017 list of disinformation sites.

\subsection{The Disinformation List Context}
\label{sec:list}
The outlets that we compare with established newsrooms come from \ro{De necrezut} (`Unbelievable'), a list of 70 Romanian sites (69 distinct, as one entry is a subdomain of another) published in February 2017~\citep{mediafax2017denecrezut} and used to label the unreliable articles of the largest Romanian fake-news corpus we know of~\citep{buzea2022}.
The list was compiled for a browser extension released in December 2016, whose core list came from the site \href{https://verificasursa.ro/}{\ro{Verificasursa.ro}}.
At the time, a technology outlet noted that the authors of the list had not revealed their identities and that the list had no clear criteria~\citep{cristea2016playtech}, while a critic argued that the one trait the listed sites shared was their criticism of abuses in the judiciary and the intelligence service~\citep{andrei2017bugetul}.
The list is thus a contested classification made nine years before our data, not a measurement of reliability.

No rating service covers the Romanian market systematically.
NewsGuard rates sites in nine countries, none of them Romania~\citep{newsguard2026faq}, and Media Bias/Fact Check rates a handful of Romanian outlets, none of them among the ten listed outlets of our analytic sample~\citep{mbfc2026}.
However, four of the listed outlets in our corpus, three of them in the analytic sample, are named by investigations published since 2023, namely a mapping of the Romanian pro-Kremlin and conspiracy web~\citep{stanoiu2023retea}, a study of a Telegram channel that launders content of sanctioned Russian media~\citep{olari2026dfrlab} and a review of the disinformation narratives of 2025~\citep{manu2026veridica}.
Consequently, we use neutral labels (\emph{listed outlets} for the sites on the 2017 list and \emph{established newsrooms} for the comparison group), reserving the terms ``reliable'' and ``unreliable'' strictly for describing previous literature.

\subsection{Outlets and the Analytic Sample}
Articles were collected from the websites of 34 outlets, and their URLs are released with the data.
Of the 70 listed sites, 13 contributed articles, and most of the others no longer publish news.
Six mass-audience listed outlets, which publish at the scale of national newsrooms (e.g., national television news sites; Supplementary Table~\ref{tab:supplementary-sites}), were not collected for the main corpus.
The analytic sample, and every estimand of the main analysis, refers to the small and mid-sized listed outlets.
Five of the six were collected afterwards as a separate stratum and are compared with both groups in Section~\ref{sec:res_partition}, while five small news sites missed in the initial collection were collected afterwards and serve as a check rather than being added to a sample defined before the results.
Of the 13 listed outlets that contributed articles, three publish no news and were excluded from the analytic sample, while the results that include them are reported as a robustness check.
The analytic sample thus contains 10 listed outlets.

The 21 established newsrooms are national outlets that do not appear on the list.
These include the three news agencies used as sources of true news by \citet{buzea2022}, alongside 18 outlets chosen by editorial judgment.
This latter group encompasses the news sites of the main television channels and dailies, the public broadcaster, the Romanian service of Radio Free Europe, as well as specialized investigative, economic and education outlets.
Four of them (\ro{Agerpres}, \ro{Digi24}, \ro{HotNews} and \ro{News.ro}) are rated ``high'' for factual reporting by Media Bias/Fact Check~\citep{mbfc2026}, which defines one of the alternative comparison groups.

Neither group was sampled at random.
The 10 listed outlets in the analytic sample are 10 of the 15 small and mid-sized sites of the 2017 list that still published news in 2026 (the other five, missed in the initial collection, serve as a check), so the population our tests refer to is the hypothetical one described in Section~\ref{sec:inference}.
The outlets are not independent either.
The news agencies supply copy to many established outlets, \ro{comisarul.ro} republishes articles of \ro{adevarul.ro}, and some outlets share owners.
While we removed texts that occur under both labels, ties above the outlet level are not modeled, and tests that treat outlets as exchangeable ignore them.

\subsection{Corpus}
Cleaning removed boilerplate paragraphs, detected separately for each outlet, and dropped articles shorter than 50 words, duplicates, articles in other languages and texts that occur under both labels (8\,022, most of them articles of \ro{adevarul.ro} republished by \ro{comisarul.ro}).
The corpus contains 335\,478 of 371\,439 collected pages, of which the analytic sample, detailed in Table~\ref{tab:corpus}, holds 335\,420 articles published between 1 January and 30 September 2026, dated from the metadata or byline of each page.

Four established outlets were collected over one to four months only, so their volumes reflect collection rather than publication (e.g., 412 articles from \ro{agerpres.ro}, collected in one month), and the pooled shares and effective outlet counts of the established group are approximate.
Two robustness checks address the unequal periods (Section~\ref{sec:estimands}): one restricted to July to September, when nearly all outlets were collected, and one that adjusts each outlet's share for its months of collection.

The groups differ in size by an order of magnitude and, more importantly, in concentration.
One listed outlet, \ro{comisarul.ro}, supplies 27.9\% of the articles of the listed group, and by the inverse Herfindahl index~\citep{laakso1979effective}, the listed group has the weight of 5.7 equally contributing outlets vs.\ 10.0 for the established group.
Counted by mentions, the listed group has the weight of only 2.6 to 5.1 outlets, depending on the policy area.
As a result, any article- or mention-level statistic attributed to the listed group is largely driven by just a few outlets.

\begin{table}[tbp]
\setlength{\tabcolsep}{4.5pt}
\tbl{The Analytic Sample}
{\begin{tabular}{@{}lrrrrrr@{}}
\toprule
Group & Outlets & Articles & Words (M) & Median words & Largest outlet & Effective outlets \\
\midrule
\multicolumn{7}{@{}l}{All articles} \\
\midrule
Established & 21 & 305\,737 & 151.37 & 370 & 14.9\% & 10.0 \\
Listed & 10 & 29\,683 & 21.61 & 449 & 27.9\% & 5.7 \\
\midrule
\multicolumn{7}{@{}l}{Articles with at least one selected passage} \\
\midrule
Established & 21 & 298\,534 & 147.52 & 367 & 14.8\% & 10.0 \\
Listed & 10 & 28\,531 & 20.73 & 445 & 28.3\% & 5.6 \\
\bottomrule
\end{tabular}}
\begin{tabnote}
\textit{Note.} Effective outlets: $1/\sum_{i \in g} s_i^2$ (the inverse Herfindahl index), with $s_i$ the share of outlet $i$ in its group's articles.
Largest outlet: \ro{ziare.com} (established) and \ro{comisarul.ro} (listed).
Per-outlet counts are in Table~\ref{tab:outlets}.
\end{tabnote}
\label{tab:corpus}
\end{table}

The listed outlets do not form a genre.
Their most over-represented words~\citep{monroe2008} point to regional news, court reporting, religious and geopolitical commentary, alternative science and serialized first-person stories, whereas the largest listed outlet, \ro{comisarul.ro}, writes like the mainstream newsrooms whose content it republishes: its nearest outlets by the Jensen-Shannon distance of word distributions~\citep{lin1991} are \ro{adevarul.ro}, \ro{ziare.com} and \ro{hotnews.ro}.

\subsection{Content Measures}
\label{sec:measures}
To extract the content measures, an open-weight language model, Gemma~4~31B \citep{gemma4}, chosen because proprietary models can change or be withdrawn, which prevents replication~\citep{ollion2024dangers,spirling2023open}, read every article from 34 outlets (173.1 million words).
The model was served with vLLM~\citep{kwon2023vllm} on H100 GPUs (about 200 GPU-hours) with greedy decoding, with the output constrained to a JSON schema of the closed label lists and the reasoning mode switched off.
For every window of up to 1\,200 words of an article, the model selected up to five passages of 40 to 300 words, preferring passages that evaluate an actor, and, for each passage, proposed the \emph{targets} it discusses (i.e., persons, institutions, parties, states, policies, laws or events), each with a category of public life and a polarity toward the target.

Polarity follows the conduct of the target rather than the valence of events.
A target to whom something bad happens is neutral, whereas a target whose own action is presented as good or bad is positive or negative, a distinction close to that of \citet{balahur2010} between good or bad news and the sentiment expressed toward a target.
The measure is thus target-specific, closer to stance than to the overall sentiment of a text~\citep{bestvater2023sentiment}.

The model saw the passage and the title of the article, with the name of the outlet removed, but not the name or label of the outlet.
Overall, the model selected 897\,703 passages (915\,527 with the 17\,824 random control passages described below) and proposed 4\,012\,080 target mentions.
Every target had to occur in its passage, which the code checked, a deterministic audit found that all but 88 of the 915\,527 passages (about 0.01\%) reproduce the sentences of their articles, and answers that were not valid JSON were equally rare in both groups (0.3\%).

The label scheme has 20 categories, one of them a residual ``other'' category that held 10.5\% of the mentions.
Because a residual of this size would have hidden a tenth of what the outlets discuss, we split it post hoc into six new categories with the names that the model had proposed for such mentions (81.4\% of the residual mentions).
Following the logic of the Comparative Agendas Project, which classifies issues by policy area~\citep{baumgartner2019}, we group the 25 categories into eight macro-categories.
In the passages, categories of the same macro-category co-occur more often than categories of different ones ($p < 0.001$), although a clustering of their co-occurrences recovers the grouping only in part (adjusted Rand index of 0.42; \citealp{hubert1985}) and joins the political categories with the economy and the budget.
The six new categories form only the eighth macro-category (i.e., culture, sport and leisure), which the tonal comparisons leave out, and a specification that assigns articles among the seven substantive macro-categories alone leads to the same conclusions.
Finally, each article is assigned the macro-category to which most of its mentions belong.

\paragraph{Measurement Validation} Following Section~\ref{sec:measurement}, a second model of another family, Qwen3.6 27B~\citep{qwen36}, served in the same way, re-read the passages that Gemma had selected in up to 600 articles per outlet (15\,288 articles, with no failed answers), and every outlet-level comparison of topics and tone is repeated with its labels on these articles.
Two annotators, blind to the outlet and to the model's labels, labeled 929 of the model's target mentions (30 per outlet, 29 for \ro{euronews.ro}, 10 of each polarity that the model gave), 281 of them both, with Krippendorff's $\alpha$ of 0.84 for the category and 0.82 for the polarity \citep[computed with \texttt{agreemint};][]{mocanu2026agreemint}, and their disagreements were adjudicated.
To estimate what the model misses, we also marked targets for 280 randomly drawn passages (10 per outlet in 30 of the 31 outlets, fewer for small outlets) without the model's output: 1\,174 targets, or 4.2 per passage, versus the 1\,082 the model proposed for the same passages.
Additionally, for a random 10\% of the articles, the model also read one passage drawn at random from the text it had not selected, without knowing that it was random.
Only articles whose unselected text was long enough for a passage received one, so 17\,815 articles of the analytic sample (5.3\%) have such control passages (the other 9 of the 17\,824 are in the non-news domains).

\section{Results}
\label{sec:results} 
This section reports the results of the application, organized around the research questions: the behavior of the tests under the observed design (\textbf{RQ2}), what the classifiers learn (\textbf{RQ4}), the differences in style, topics and tone under both estimands (\textbf{RQ1}, \textbf{RQ6}), the variance explained by the label (\textbf{RQ3}) and the validation of the measures (\textbf{RQ5}).
Finally, it discusses the results and details the limitations.

\subsection{Experimental Setup}
\label{sec:setup}
\paragraph{Classification} As a probe~\citep{zhou2021hidden}, we employ a lexical classifier, i.e., logistic regression on word unigrams and bigrams weighted by TF-IDF, trained on a sample of 17\,298 articles (at most 1\,000 per outlet, with the established articles then drawn at random to balance the groups, 8\,649 each).
The metrics describe this balanced, capped sample, not the performance on the full corpus or on a stream of news in which listed outlets are rare.
In every evaluation, the TF-IDF vocabulary and weights were fitted on the training folds only.
Duplicates were removed only where texts were identical, so near-identical agency copy published by several established outlets may remain on both sides of an outlet-disjoint split, which would raise the recall of unseen established outlets.
The variants masked outlet names, removed diacritics as well, masked all capitalized words that are not sentence-initial, kept only content or only function words, or read only the title and first 300 words.

The same folds were used for logistic regression on multilingual sentence embeddings~\citep[BGE-M3;][]{chen2024bgem3} and for pretrained transformers fine-tuned on texts with outlet names masked.
These models are Romanian  BERT~\citep{dumitrescu2020romanianbert}, RoBERT-base~\citep{masala2020robert}, and the multilingual XLM-R base~\citep{conneau2020xlmr}.
All three used AdamW~\citep{loshchilov2019adamw}, a learning rate of $2\times10^{-5}$, batches of 16, and the first 512 tokens.
We applied early stopping~\citep{prechelt1998} on whole outlets of the training fold held out from fitting, so that the test outlets never informed it.
Finally, a linear support vector machine identified the outlet of an article among the 31 outlets.

\paragraph{Style, topics and tone} Fifteen style features were computed for 44\,764 articles (at most 2\,000 per outlet).
For topics, the measure is an outlet's share of articles in each macro-category (outlets with at least 10 articles), while for tone, it is an outlet's share of negative mentions within a macro-category (outlets with at least 10 mentions in it).
The threshold of 10 excludes shares estimated from a handful of units; a threshold of 100 is reported as a check (Table~\ref{tab:robustness}).
To check that the conclusions do not depend on the deductive grouping, the 30 topics of a BERTopic-style topic model of the article embeddings~\citep{grootendorst2022bertopic} were tested in the same way.

\paragraph{Estimands and tests used} Since we had no reach data for all outlets, we report the pooled and the typical-outlet differences (Section~\ref{sec:estimands}).
The primary estimand of every comparison is the typical-outlet difference, tested against the two-sided alternative of Equation~\eqref{eq:hyp_typical} with the studentized permutation test, whose $p$-value we compute exactly by enumerating every assignment of the group labels to the outlets (44\,352\,165 assignments for 21 established and 10 listed outlets), with Holm's correction~\citep{holm1979} ($\ph$) within each family of hypotheses (e.g., the eight topical categories) and across families for the 70 primary tests together.
The intervals that invert the test use 2\,000 random assignments.
The pooled difference is reported beside it, with its studentized test, while the plain permutation test, the CR2 tests, the wild cluster bootstrap, the Mann-Whitney test, the binomial mixed model, and the beta-binomial model serve as comparisons.
Where the check under the observed design flags the primary test (i.e., more than 7.5\% of null datasets rejected), we also report the beta-binomial test evaluated against its parametric bootstrap, the only test that held its level in such designs, and we consider a difference supported only if both tests reject.
Because the beta-binomial model weights outlets by their precision, it addresses a closely related question rather than the same one.

For the equivalence tests, the smallest effect size of interest is 5 percentage points.
The between-outlet standard deviation of negativity among the established newsrooms is 8 to 16 points in the seven policy areas, so 5 points represent a third to two-thirds of the spread among outlets that no one would call different in kind.
The margin is a round value set before the equivalence analysis but after the main tests.

\paragraph{Decisions made after seeing the data} The study was not preregistered, and an initial analysis of the same data preceded several choices, which exposes the analysis to the garden of forking paths~\citep{gelman2014statistical}; we list each such choice.
First, the primary test changed.
The initial analysis tested tone with the plain permutation test of the pooled difference.
After the check reported in Section~\ref{sec:calibration} showed this test to be liberal under our design in most comparisons, we replaced it with the studentized test of the typical outlet, a change that lowered the number of significant tonal differences from six to none.
This change replaced both the estimand and the test, and not all six earlier rejections were Type~I errors of a liberal test.
For politics and governance, for instance, the plain permutation test of the pooled difference rejects only 4.1\% of true nulls under our design, so its earlier rejection concerned the pooled estimand, which the studentized test of the same pooled difference does not confirm ($\ph = 0.21$).

Second, in the analyses without labels, the Welch-type $W^*_d$ test replaced PERMANOVA, which is liberal when the smaller group is more dispersed, a change that also went toward fewer rejections.
Third, the six categories split from the residual ``other'' were defined after the annotation, from names proposed by the model.
Fourth, the equivalence margin was set after the main tests.
Fifth, three listed domains were excluded after their content showed that they publish no news, with the results that include them reported.
Sixth, the exact computation of the primary $p$-values, which replaced 10\,000 random permutations, and the rule for reporting the beta-binomial test beside a flagged primary test were adopted after the main results; the exact $p$-values left every primary result on the same side of the threshold.
Finally, the checks with other minimum volumes, periods and targets were added after the main results; these checks do not change the primary analysis.

\subsection{Test Reliability and Error Rates} \label{sec:calibration}

\begin{figure}[!htbp]
\centering
\includegraphics[width=\textwidth]{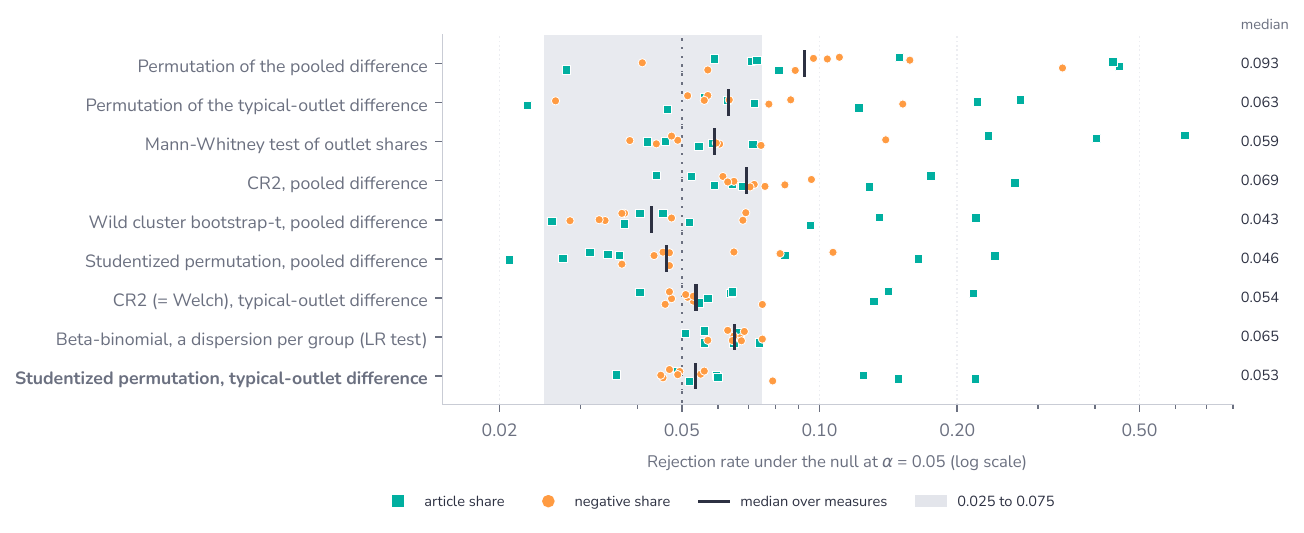}
\caption{Type I Error Rates of Outlet-Level Tests Under the Observed Design.
\textit{Note.} Share of 2\,000 simulated null datasets in which each test rejects at $\alpha = 0.05$.
Each point is one of 16 comparisons: the article share (squares) and the negative share of mentions (circles) of the eight macro-categories.
Datasets keep the observed outlets' volumes and the group sizes (21 established, 10 listed outlets) and draw each outlet's true share from a beta distribution with its group's own concentration; both groups have the mean of all outlet shares.
Bars: medians.
Shaded: 0.025 to 0.075.
Bold: the primary test.
Monte Carlo standard error is about 0.005.}
\label{fig:calibration}
\end{figure}

Figure~\ref{fig:calibration} shows how often each test rejects a true null hypothesis at $\alpha = 0.05$ under the observed design.
The check covers 16 comparisons: the article shares of the eight macro-categories and their negative shares, including that of culture, sport and leisure, whose tone is not among the primary tests.
The listed outlets are more dispersed than the established newsrooms in 14 of the 16 comparisons, often much more (e.g., in the share of articles about information, media and science, the beta concentration is 2.2 for the listed group vs.\ 47.6 for the established group).

The permutation test of the pooled difference rejects a true null in a median of 9.3\% of the datasets and in up to 45.2\%.
The permutation test of the typical-outlet difference has a median of 6.3\% but exceeds 10\% in four comparisons, while the Mann-Whitney test holds its level in most comparisons but not in all (up to 62.8\%).
However, studentizing restores most of the control.
The studentized permutation test of the typical-outlet difference has a median rejection rate of 5.35\% and stays between 2.5\% and 7.5\% in 12 of the 16 comparisons.
The CR2 test of the same difference (which in this context equals the Welch test) behaves similarly.
Meanwhile, the studentized test of the pooled difference maintains a median of 4.6\% but exhibits a wider spread.
The beta-binomial model with a dispersion for each group rejects 5.1\% to 7.5\% of true nulls in every comparison, although this check favors it, since the simulation draws from that very model.

Three of the four alternative null designs change these conclusions little, with the primary test between 2.5\% and 7.5\% in 12 or 13 of the 16 comparisons.
When the between-outlet variance of the listed group is doubled, however, the primary test holds its level in only 9 of the 16 comparisons and rejects up to 37.0\% of true nulls in the skewed comparisons discussed in Supplementary Table~\ref{tab:supplementary-designs}, whereas for the share of economy articles, the only comparison significant after correction, it still rejects 4.4\%.

Three comparisons defeat every test except the beta-binomial one: the shares of articles about justice and public order, identity, sovereignty and values, and information, media and science, where one or two listed outlets devote far more of their articles to the topic than the rest (e.g., 69\% of the articles of \ro{luju.ro} concern the justice topic).
For these comparisons, the primary test rejects a true null in 14.9\%, 12.5\% and 21.9\% of the datasets.
None of the three is significant, and Table~\ref{tab:shares} marks them.
Their calibrated $p$-values are 0.34, 0.17 and 0.87, but these offer little reassurance: their outlet shares follow the skewed pattern under which the calibration still leaves the error rate at 8.0\%, and two of them lie beyond the grid of the general simulation.
For comparisons of this kind, none of the remedies evaluated here is reliable, and their results should be read descriptively.
For the comparisons that are significant before correction, the calibrated $p$-values agree with the primary test.
Therefore, every conclusion rests on the studentized $p$-values, with the calibrated ones serving as a check.

As represented in Table~\ref{tab:simstudy}, the general simulation shows how far these results carry beyond our design.
The studentized permutation test of the typical-outlet difference rejects a true null in 2.7\% to 7.3\% of the datasets in all 96 designs in which the between-outlet variance of the listed group is at most four times that of the established group, whatever the group sizes, volumes, relation between volume and share, or distribution.
With a sixteen-fold ratio, it rejects up to 10.2\%, while the Welch test behaves similarly (at most 9.3\%).
Two of our comparisons lie beyond the grid (ratios of 25 for justice and public order and 18 for information, media and science) and a third lies at its edge (16 for identity, sovereignty and values); they are the three comparisons marked in Table~\ref{tab:shares}.
That the third rejects 12.5\% of true nulls, more than any design of the grid with ten or more listed outlets (at most 9.5\%), shows that the skew of the outlet shares matters as well as their dispersion.

The plain permutation test of the typical-outlet difference holds its level when the groups are equally dispersed, whereas when the smaller group is more dispersed, it rejects up to 18.8\%, reflecting the Behrens-Fisher problem described in Section~\ref{sec:inference}.
The tests of the pooled difference exceed their level in most designs once volumes are unequal, and when the groups also differ in dispersion, they reject up to 39\% of true nulls (Table~\ref{tab:simstudy}), because a few large outlets then carry the pooled difference. 
Where volume and share are also related, the sample pooled difference is in addition a biased estimate of the population one (by up to 6.6 points; Supplementary Section~\ref{sec:supplementary-simstudy}), so the rate there reflects the estimate as well as the tests; without such a relation, the largest rate is 25\%.

\begin{table}[!htbp]
\setlength{\tabcolsep}{3.5pt}
\tbl{Largest Type I Error Rates of Outlet-Level Tests Across Simulated Designs}
{\begin{tabular}{@{}lrrrrrr@{}}
\toprule
& \multicolumn{3}{c}{Equal volumes} & \multicolumn{3}{c}{Unequal volumes} \\
\cmidrule(lr){2-4}\cmidrule(l){5-7}
Test & 1 & 4 & 16 & 1 & 4 & 16 \\
\midrule
\multicolumn{7}{@{}l}{Tests of the pooled difference} \\ 
\midrule
Plain permutation & 0.059 & 0.108 & 0.188 & 0.065 & 0.236 & 0.389 \\
Studentized permutation & 0.059 & 0.066 & 0.094 & 0.063 & 0.176 & 0.305 \\
CR2 & 0.059 & 0.066 & 0.084 & 0.098 & 0.187 & 0.291 \\
Wild cluster bootstrap-$t$ & 0.060 & 0.070 & 0.102 & 0.106 & 0.210 & 0.352 \\
\midrule
\multicolumn{7}{@{}l}{Tests of the typical-outlet difference} \\
\midrule
Plain permutation & 0.059 & 0.108 & 0.188 & 0.056 & 0.117 & 0.188 \\
Studentized permutation (primary) & 0.059 & 0.066 & 0.094 & 0.060 & 0.073 & 0.102 \\
CR2 (Welch) & 0.059 & 0.066 & 0.084 & 0.059 & 0.071 & 0.093 \\
Beta-binomial model, a dispersion for each group & 0.084 & 0.102 & 0.130 & 0.122 & 0.124 & 0.132 \\
\midrule
\multicolumn{7}{@{}l}{Tests of other estimands, rejecting the typical-outlet null} \\
\midrule
Binomial mixed model, one random-intercept variance & 0.080 & 0.140 & 0.285 & 0.105 & 0.150 & 0.295 \\
Mann-Whitney test of outlet shares & 0.056 & 0.101 & 0.260 & 0.064 & 0.121 & 0.261 \\
\bottomrule
\end{tabular}}
\begin{tabnote}
\textit{Note.} Largest share of 1\,000 simulated null datasets in which the test rejects at $\alpha = 0.05$, over the four group sizes ($5$ and $5$, $10$ and $10$, $21$ and $10$, and $42$ and $20$ established and listed outlets), the correlations between log volume and share ($-0.5$, $0$ and $0.5$; with unequal volumes only), and the three distributions of the true shares (beta, logit-normal, skewed mixture), under the null of the test's own estimand.
Columns: ratio of the listed to the established group's between-outlet variance.
Equal volumes: 500 units per outlet; unequal volumes: log-normal volumes (standard deviation 1.5 on the log scale).
With equal volumes, the two estimands coincide, and so do their permutation, studentized and CR2 tests.
Mixed model: 200 datasets, only the designs with 10 and 10 and with 21 and 10 outlets, typical-outlet null.
Each entry is the largest of several Monte Carlo estimates (standard error about 0.007 at a rate of 0.05 with 1\,000 datasets, 0.015 with 200), so it somewhat overstates the worst-case rate.
\end{tabnote}
\label{tab:simstudy}
\end{table}

Where volume and share are related, and the groups differ in dispersion, the estimands diverge: with a correlation of $\pm0.5$ between log volume and share and a sixteen-fold variance ratio, the pooled difference is $-9$ to $+12$ points when the typical outlets do not differ at all, so that tests of the pooled difference reject the typical-outlet null in up to half of the datasets, which is correct for their own estimand.
The binomial mixed model and the Mann-Whitney test answer other questions.
The former asks whether the odds of the property differ between the groups for an outlet of average propensity (a conditional odds ratio; Section~\ref{sec:inference}).
The latter asks whether an outlet of one group tends to exceed an outlet of the other.
The null hypotheses of both tests can be false when the typical outlets do not differ, so they reject up to 30\% and 26\% of true typical-outlet nulls, the latter increasingly so as outlets grow in number.
The likelihood-ratio test of the beta-binomial model is liberal with few outlets, but a parametric bootstrap reference brings it to 2.0\% to 7.0\% (median 4.8\%, against a level of 0.04 with the 99 bootstrap datasets used) in the 12 designs with ten listed outlets in which we checked it (Supplementary Section~\ref{sec:supplementary-simstudy}).

Three further results matter for the application.
First, intervals that invert the studentized test and Welch's intervals cover the true typical-outlet difference in 94\% to 95\% of the datasets on average and in no design below 88\%, whereas percentile intervals from resampling outlets cover as little as 62\% for the pooled difference.
Second, the calibrated $p$-value corrects the primary test where its model fits but leaves it at 8.0\% under the skewed mixture.
Third, Holm's correction decides at smaller levels, where the studentized test is less exact: with 21 and 10 outlets and a sixteen-fold variance ratio, it rejects up to 3.0\% of true nulls at $\alpha = 0.005$, but under our own design at most 0.65\% in 11 of the 16 comparisons and 0.25\% for the share of economy articles, whose calibrated $p$-value (0.003) is also below the first Holm threshold of 0.00625.
In the three comparisons that defeat every test but the beta-binomial one, it rejects up to 13.4\% at this level (the share of articles about information, media and science), and for air travel 1.55\% (Supplementary Section~\ref{sec:supplementary-calibration}).

Power remains a constraint: given only 10 listed outlets, the primary test achieves 80\% power only when typical-outlet differences reach 6 to 25 points in article shares and 11 to 19 points in negative shares.
Furthermore, our general simulation shows that a difference of one between-outlet standard deviation is detected in only 55\% of the datasets configured with 21 established and 10 listed outlets, compared to an 87\% detection rate when the sample size is doubled.

\subsection{Outlet Memorization}
\label{sec:res_classifiers}

Holding out whole outlets lowers both the macro-F1 of the lexical classifier ($0.864 \rightarrow 0.660$) and its area under the ROC curve ($0.937 \rightarrow 0.731$), as represented in Table~\ref{tab:baseline}.
Repeated over 20 partitions of the outlets, the outlet-disjoint macro-F1 (mean over the five-folds) is 0.673 (95\% range of 0.648 to 0.695).
The same features identify the outlet of an article among 31 with an accuracy of 0.692, i.e., 12 times the rate of the most frequent outlet (0.058).
With outlet names masked, the accuracy is still 0.611 on this split (0.610 in the five-fold cross-validation of the outlet probe, Supplementary Section~\ref{sec:supplementary-classification}), and with function words alone, 0.355.
Masking outlet names, removing diacritics, masking all capitalized words, or keeping only content or function words changes the held-out score by at most 0.039, far less than the choice between the two evaluations.

\begin{table}[tbp]
\setlength{\tabcolsep}{4pt}
\tbl{Classifying Listed Versus Established Outlets}
{\begin{tabular}{@{}>{\raggedright\arraybackslash}p{4.6cm}ccccc@{}}
\toprule
& \multicolumn{2}{c}{A. Random folds} & \multicolumn{3}{c}{B. Outlets held out} \\
\cmidrule(lr){2-3}\cmidrule(l){4-6}
& Macro-F1 & AUROC & Macro-F1 & AUROC & Listed recall \\
\midrule
\multicolumn{6}{@{}l}{Logistic regression on TF-IDF word unigrams and bigrams} \\
\midrule
As is & 0.864 (0.005) & 0.937 & 0.660 (0.140) & 0.731 & 0.550 \\
Outlet names masked & 0.849 (0.004) & 0.923 & 0.652 (0.143) & 0.718 & 0.538 \\
\midrule
\multicolumn{6}{@{}l}{Stronger classifiers, outlet names masked} \\
\midrule
Sentence embeddings (BGE-M3) and logistic regression & 0.801 (0.007) & 0.881 & 0.652 (0.136) & 0.712 & 0.553 \\
Romanian BERT, fine-tuned & 0.918 (0.010) & 0.971 & 0.521 (0.182) & 0.576 & 0.355 \\
RoBERT-base, fine-tuned & 0.901 (0.017) & 0.964 & 0.530 (0.181) & 0.560 & 0.412 \\
XLM-R base, fine-tuned & 0.912 (0.018) & 0.969 & 0.549 (0.144) & 0.611 & 0.472 \\
\midrule
Leave-one-outlet-out (pooled,~31~models) & -- & -- & 0.661 & 0.705 & 0.547 \\
Outlet identification among 31~outlets~(accuracy) & \multicolumn{5}{c}{0.692 (most frequent outlet: 0.058)} \\
\bottomrule
\end{tabular}}
\begin{tabnote}
\textit{Note.} 17\,298 articles, at most 1\,000 per outlet, groups balanced.
Macro-F1: means (standard deviations) over five-folds.
AUROC: area under the ROC curve.
Listed recall: mean over the held-out listed outlets of the share of their articles assigned to the listed group.
Leave-one-outlet-out: lexical classifier, over all predictions.
Outlet identification: linear support vector machine on the lexical features, one stratified 80/20 split.
Five further lexical variants (diacritics removed, capitalized words masked, content or function words only, title and first 300 words) change the held-out macro-F1 by at most 0.039.
\end{tabnote}
\label{tab:baseline}
\end{table}

On random folds, the fine-tuned transformers separate the groups best (macro-F1 of 0.901 to 0.918).
On unseen outlets, they reach only 0.521 to 0.549 (area under the ROC curve of 0.560 to 0.611, close to chance), below every variant of the lexical classifier, and recognize 35.5\% to 47.2\% of the articles of the typical unseen listed outlet vs.\ 53.8\% for the lexical classifier with outlet names masked.
Because each transformer was fine-tuned with one configuration and one seed, and fine-tuning results vary widely across seeds~\citep{dodge2020finetuning}, we do not claim that stronger models widen the gap.

A linear probe identifies the outlet of an article among the 31 with an accuracy of 0.538 to 0.564 from the pretrained representations and 0.607 to 0.640 from the fine-tuned ones, against 0.610 for the lexical features with outlet names masked (Supplementary Section~\ref{sec:supplementary-classification}).
This shows that fine-tuning adds outlet identity to the representations (two of the three fine-tuned models then exceed the lexical features), not that the group label put it there~\citep{belinkov2022probing,hewitt2019control}.

What the classifiers learn becomes visible outlet by outlet, as shown in Table~\ref{tab:heldout}.
The held-out macro-F1 of the lexical classifier ranges from 0.496 to 0.808 across the five-folds, depending on which outlets are unseen.
When unseen, the largest listed outlet, \ro{comisarul.ro}, is recognized in 18.2\% of its articles, and the regional outlets \ro{criterii.ro} and \ro{flux24.ro} in 23.0\% and 23.9\%, whereas \ro{secretele.com} (86.6\%) and \ro{luju.ro} (86.6\%), whose genres are distinctive, are recognized in about nine out of ten.
Therefore, a detector built on this label recognizes listed outlets that write unlike mainstream newsrooms and misses those that write like them.

The listed outlets that no classifier has seen confirm this pattern.
Trained on the main sample, the lexical classifier assigns only 14.3\% to 28.2\% of the articles of the five mass-audience listed outlets to the listed group, about as many as for the typical established outlet when it is unseen (21.0\%).
In contrast, it assigns 98.4\% of 1\,000 articles of \ro{impactpress.ro} and 62.7\% to 93.8\% of the few articles (10 to 83 each) of three other small listed sites collected later, but only 24.6\% of the articles of \ro{recentnews.ro}.

\begin{table}[tbp]
\setlength{\tabcolsep}{4pt}
\tbl{Articles of Each Outlet Classified Correctly When the Outlet Is Unseen in Training (\%)}
{\begin{tabular}{@{}lrrr@{\hspace{2em}}lrrr@{}}
\toprule
\multicolumn{4}{@{}c}{Established outlets} & \multicolumn{4}{c@{}}{Listed outlets} \\
\cmidrule(r){1-4}\cmidrule(l){5-8}
Outlet & $n$ & Five-fold & LOO & Outlet & $n$ & Five-fold & LOO \\
\midrule
\ro{biziday.ro} & 520 & 91.7 & 88.7 & \ro{secretele.com} & 1\,000 & 86.6 & 86.8 \\
\ro{agerpres.ro} & 233 & 89.3 & 87.6 & \ro{luju.ro} & 1\,000 & 86.6 & 79.6 \\
\ro{g4media.ro} & 540 & 88.3 & 82.4 & \ro{gandeste.org} & 671 & 86.0 & 90.9 \\
\ro{adevarul.ro} & 499 & 87.8 & 77.6 & \ro{activenews.ro} & 1\,000 & 68.6 & 69.5 \\
\ro{spotmedia.ro} & 531 & 87.8 & 86.8 & \ro{lovendal.ro} & 511 & 62.6 & 60.3 \\
\ro{news.ro} & 518 & 87.5 & 83.8 & \ro{napocanews.ro} & 1\,000 & 57.9 & 59.7 \\
\ro{context.ro} & 47 & 87.2 & 85.1 & \ro{curentul.info} & 467 & 36.4 & 39.8 \\
\ro{digi24.ro} & 525 & 84.6 & 87.2 & \ro{flux24.ro} & 1\,000 & 23.9 & 18.8 \\
\ro{hotnews.ro} & 507 & 84.0 & 83.4 & \ro{criterii.ro} & 1\,000 & 23.0 & 27.5 \\
\ro{stirileprotv.ro} & 505 & 83.4 & 77.0 & \ro{comisarul.ro} & 1\,000 & 18.2 & 14.2 \\
\ro{mediafax.ro} & 526 & 83.3 & 81.0 & & & & \\
\ro{libertatea.ro} & 554 & 82.1 & 66.4 & & & & \\
\ro{edupedu.ro} & 517 & 81.6 & 74.5 & & & & \\
\ro{ziare.com} & 520 & 79.2 & 77.9 & & & & \\
\ro{romania.europalibera.org} & 431 & 78.9 & 85.6 & & & & \\
\ro{zf.ro} & 508 & 76.8 & 75.2 & & & & \\
\ro{tvrinfo.ro} & 527 & 75.0 & 76.5 & & & & \\
\ro{rador.ro} & 516 & 65.9 & 70.5 & & & & \\
\ro{euronews.ro} & 75 & 65.3 & 58.7 & & & & \\
\ro{pressone.ro} & 18 & 61.1 & 61.1 & & & & \\
\ro{recorder.ro} & 32 & 37.5 & 28.1 & & & & \\
\midrule
Mean over outlets & & 79.0 & 76.0 & Mean over outlets & & 55.0 & 54.7 \\
\bottomrule
\end{tabular}}
\begin{tabnote}
\textit{Note.} Lexical classifier, outlet names not masked.
Five-fold: five-fold evaluation with whole outlets held out; LOO: leave-one-outlet-out, trained on the other 30 outlets.
Each value is the share of the outlet's articles assigned to its own group; below 50, most of its articles were assigned to the other group.
$n$ = articles of the outlet in the evaluation sample (at most 1\,000).
Outlets are ordered by the five-fold value within each group.
\end{tabnote}
\label{tab:heldout}
\end{table}

\subsection{Style}
\label{sec:res_style}

Table~\ref{tab:style} reports the 15 style features under both views.
Cliff's $\delta$~\citep{cliff1993}, computed over articles, describes how much the article distributions of the groups overlap, and all differences are small or negligible by the thresholds of \citet{vargha2000}, with $|\delta|$ staying below 0.28, the upper bound of a small difference.
With the outlet as the unit, one feature separates the groups after correction.
The typical listed outlet uses 1.53 more exclamation marks per 1\,000 words (1.98 vs.\ 0.45; $\ph = 0.004$), a difference that remains significant across all 70 primary tests ($\ph = 0.016$), when any single outlet is left out (largest $\ph = 0.034$), without \ro{secretele.com} ($\ph = 0.017$) and with the three non-news domains included ($\ph = 0.046$).
Because these rates are continuous, the check under the observed design simulates outlet means rather than counts, and its verdict depends on how the dispersion of each group is simulated (Supplementary Section~\ref{sec:supplementary-calibration}).
With each group's coefficient of variation held fixed (0.70 in both groups), the primary test rejects 5.0\% of true nulls, and the calibrated $p$-value (0.002) survives correction among the 15 features but not across all 70 primary tests; with each group's variance held fixed (a ratio of 19), it rejects 14.5\% to 16.4\% of true nulls, and the calibrated $p$-values are 0.064 to 0.071.
The difference is therefore supported only if the listed outlets' larger spread reflects their larger mean.

The marks occur in the running text and in short lines such as slogans, not in quoted speech, where the groups do not differ.
Lexical diversity, question marks, and first- and second-person pronouns differ only before correction or only by rank (e.g., the Mann-Whitney test finds more second-person pronouns, with $\ph = 0.013$, but the typical-outlet difference is not significant, with $\ph = 0.77$).
For most features, more than 85\% of the article-level variance lies within outlets.

\begin{table}[tbp]
\setlength{\tabcolsep}{2.75pt}
\tbl{Style Features of Listed and Established Outlets}
{\begin{tabular}{@{}>{\raggedright\arraybackslash}p{5.45cm}rrrrrr@{}}
\toprule
& \multicolumn{2}{c}{Outlet mean} & & \multicolumn{3}{c}{Typical-outlet difference} \\
\cmidrule(lr){2-3}\cmidrule(l){5-7}
Feature & Listed & Established & Cliff's $\delta$ & Difference & $p$ & $p_{\mathrm{Holm}}$ \\
\midrule
Words per article & 732.6 & 655.0 & 0.075 & 77.6 & 0.65 & 1.00 \\
Words per sentence & 23.7 & 25.5 & $-0.225$ & $-1.8$ & 0.30 & 1.00 \\
Type-token ratio (first 200 tokens) & 0.682 & 0.661 & 0.214 & 0.022 & 0.005 & 0.070 \\
All-caps words per 1\,000 words & 9.2 & 10.5 & $-0.155$ & $-1.3$ & 0.42 & 1.00 \\
Exclamation marks per 1\,000 words & 1.98 & 0.45 & 0.226 & 1.53 & $<0.001$ & 0.004 \\
Question marks per 1\,000 words & 2.43 & 1.10 & 0.218 & 1.32 & 0.12 & 1.00 \\
Quotation marks per 1\,000 words & 17.0 & 16.5 & $-0.032$ & 0.5 & 0.82 & 1.00 \\
Numbers per 1\,000 words & 23.4 & 27.8 & $-0.175$ & $-4.5$ & 0.28 & 1.00 \\
First-person pronouns per 1\,000 words & 3.76 & 2.09 & 0.171 & 1.66 & 0.094 & 1.00 \\
Second-person pronouns per~1\,000~words & 0.75 & 0.32 & 0.153 & 0.44 & 0.064 & 0.77 \\
Diacritics per 100 letters & 6.6 & 6.3 & 0.213 & 0.3 & 0.18 & 1.00 \\
Share of legacy cedilla letters (\ro{ş, ţ}) & 0.062 & 0.202 & $-0.254$ & $-0.140$ & 0.048 & 0.63 \\
Words per title & 24.4 & 19.6 & $-0.079$ & 4.9 & 0.60 & 1.00 \\
All-caps share of title words & 0.043 & 0.023 & 0.033 & 0.020 & 0.23 & 1.00 \\
Title ends with ! or ? & 0.059 & 0.028 & 0.025 & 0.031 & 0.51 & 1.00 \\
\bottomrule
\end{tabular}}
\begin{tabnote}
\textit{Note.} Sample of 44\,764 articles (at most 2\,000 per outlet; 10 listed and 21 established outlets).
Outlet mean: mean over outlets of the per-outlet mean.
Cliff's $\delta$ is computed over articles; $\delta > 0$: higher in listed outlets.
Because articles are nested in outlets, $\delta$ describes overlap only, and its significance is not assessed.
Difference: typical-outlet difference (listed minus established); $p$: studentized permutation test; $p_{\mathrm{Holm}}$: Holm-adjusted over the 15 features.
The cedilla share reflects an outlet's content-management system.
\end{tabnote}
\label{tab:style}
\end{table}

\subsection{Topics and Tone}
\label{sec:res_topics}
When the articles are treated as independent observations, a contrast that we report only to show what such a test claims, their agendas differ clearly, with $\chi^2(7, N = 326\,703) = 9\,443.0$, $p < 0.001$ and Cramér's $V = 0.17$ (Table~\ref{tab:shares}, Panel A).
Articles from listed outlets more often concern identity, sovereignty and values (7.1\% vs.\ 0.7\%), justice and public order, and society, whereas articles from established outlets more often concern the economy topic (16.4\% vs.\ 10.7\%) and geopolitics.

\begin{table}[!ht]
\setlength{\tabcolsep}{2.25pt}
\tbl{Topics and Tone by Group, With the Article or Mention and With the Outlet as the Unit}
{\begin{tabular}{@{}>{\raggedright\arraybackslash}p{3.95cm}rrrrrrrrr@{}}
\toprule
& \multicolumn{2}{c}{\shortstack{Pooled\\share (\%)}} & \multicolumn{2}{c}{\shortstack{Outlet\\mean (\%)}} & \multicolumn{2}{c}{\shortstack{Typical-outlet\\difference}} & \multicolumn{2}{c}{\shortstack{Pooled\\difference}} & \\
\cmidrule(lr){2-3}\cmidrule(lr){4-5}\cmidrule(lr){6-7}\cmidrule(lr){8-9}
Macro-category & Est. & List. & Est. & List. & Difference [95\% CI] & $p_{\mathrm{Holm}}$ & Diff. & $p_{\mathrm{Holm}}$ & MDE \\
\midrule
\multicolumn{10}{@{}l}{A. Share of articles (article as the unit)} \\
\midrule
Politics and governance & 20.1 & 22.3 & 21.0 & 22.0 & 1.0 [$-10.1$, 10.5] & 1.00 & 2.2 & 1.00 & 16 \\
Justice and public order & 11.5 & 12.7 & 9.3 & 16.3 & 6.9 [$-5.2$, 19.8] & 1.00$^{\S}$ & 1.2 & 1.00 & 25 \\
Economy, public finance, infrastructure & 16.4 & 10.7 & 18.4 & 9.7 & $-8.7$ [$-15.8$, $-2.2$] & 0.041$^{b}$ & $-5.7$ & 0.22 & 13 \\
Geopolitics and security & 23.5 & 19.0 & 20.2 & 15.4 & $-4.8$ [$-16.7$, 6.8] & 1.00 & $-4.5$ & 1.00 & 22 \\
Society and public services & 8.9 & 12.0 & 12.7 & 13.0 & 0.3 [$-11.1$, 11.8] & 1.00 & 3.1 & 1.00 & 21 \\
Identity, sovereignty, values & 0.7 & 7.1 & 1.2 & 5.0 & 3.8 [$-0.5$, 7.8] & 0.79$^{\S}$ & 6.4 & 0.023 & 6 \\
Information, media, science & 4.2 & 3.5 & 5.4 & 6.6 & 1.2 [$-6.6$, 10.4] & 1.00$^{\S}$ & $-0.6$ & 1.00 & 20 \\
Culture, sport, leisure$^{a}$ & 14.7 & 12.7 & 11.9 & 12.2 & 0.3 [$-8.4$, 8.8] & 1.00 & $-2.0$ & 1.00 & 14 \\
\midrule
\multicolumn{10}{@{}l}{B. Negative share of target mentions (mention as the unit)} \\
\midrule
Politics and governance & 30.9 & 42.5 & 35.6 & 43.3 & 7.6 [$-3.1$, 17.9] & 0.97 & 11.5 & 0.21 & 15 \\
Justice and public order & 40.3 & 46.4 & 42.8 & 47.8 & 5.0 [$-4.7$, 14.6] & 0.98 & 6.1 & 0.40 & 14 \\
Economy, public finance, infrastructure & 39.2 & 46.3 & 41.3 & 47.4 & 6.1 [$-4.8$, 16.4] & 0.98 & 7.1 & 0.34 & 16 \\
Geopolitics and security & 31.5 & 38.4 & 30.6 & 35.6 & 5.0 [$-2.6$, 12.4] & 0.97 & 6.9 & 0.21 & 11 \\
Society and public services & 36.7 & 45.7 & 38.0 & 43.0 & 5.0 [$-6.1$, 15.4] & 0.98 & 9.0 & 0.34 & 17 \\
Identity, sovereignty, values & 31.3 & 30.3 & 34.4 & 35.5 & 1.1 [$-11.7$, 13.7] & 0.98 & $-1.0$ & 0.73 & 19 \\
Information, media, science & 28.7 & 38.7 & 28.3 & 40.1 & 11.9 [2.6, 21.0] & 0.11 & 10.0 & 0.40 & 15 \\
\bottomrule
\end{tabular}}
\begin{tabnote}
\textit{Note.} Est.: established; List.: listed outlets.
Pooled share: in Panel A, the share of the 326\,703 articles whose dominant macro-category it is (238 articles without target mentions take the category of their passage selection, and 362 articles whose passages have neither mentions nor a suggested category in the eight macro-categories are left out); in Panel B, the negative share of all mentions of the group.
Outlet mean: mean share over outlets with at least 10 articles (Panel A: 21 established, 10 listed) or at least 10 mentions in the macro-category (Panel B: 20 or 21 established, 10 listed).
Typical-outlet difference: difference of the outlet means in percentage points (listed minus established), with the 95\% interval of the inverted studentized permutation test and the test's Holm-adjusted $p$-value over the eight macro-categories (Panel A) or the seven substantive ones (Panel B).
Pooled difference: difference of the pooled shares, studentized permutation test, Holm-adjusted; no interval is given, because intervals from resampling ten outlets undercover.
MDE: minimum detectable typical-outlet difference (80\% power, $\alpha = 0.05$), simulated under the observed design.
$^{\S}$The primary test rejected more than 7.5\% of simulated null datasets.
$^{a}$The six categories split from the residual ``other''.
$^{b}$Welch test: $p = 0.022$, \ph{} = 0.18.
\end{tabnote}
\label{tab:shares}
\end{table}

With the outlet as the unit, only one difference survives correction.
The typical listed outlet devotes 8.7 percentage points less of its articles to the economy, public finance and infrastructure ($[-15.8, -2.2]$; $p = 0.005$, $\ph = 0.041$, calibrated $p = 0.003$; Welch test $p = 0.022$, $\ph = 0.18$), with both measuring models (Section~\ref{sec:res_measurement}).
However, the difference is fragile in the way the design predicts.
It survives only some of the checks reported in Section~\ref{sec:res_partition}, and the measured errors of the model could account for it (Section~\ref{sec:res_measurement}).
Given this fragility, we read it as suggestive rather than supported.

The other large article-level differences belong to single outlets, and the estimands diverge over them, as predicted by Equation~\eqref{eq:divergence}.
For identity, sovereignty and values, the pooled difference is 6.4 points and significant ($\ph = 0.023$), whereas the typical-outlet difference is 3.8 points and not significant after correction ($\ph = 0.79$).
Two outlets, the second and third largest of their group, carry this difference (\ro{activenews.ro}, with 17\% of its articles, and \ro{napocanews.ro}, with 16\%), whereas six of the other eight listed outlets devote less than 3\% to the topic.
For justice and public order, the mean of the listed outlets (16.3\%) exceeds that of the established outlets (9.3\%), but the median listed outlet (8.5\%) devotes less to it than the median established outlet (10.2\%), because \ro{luju.ro} devotes 69\% of its articles to justice, rule of law, and corruption.

Of the 30 topics of the BERTopic-style model (one family of the primary tests), three differ in their typical-outlet share after correction, all of them less covered by listed outlets and all small (i.e., air travel, heat waves and artificial intelligence).
For air travel, however, the check under the observed design flags the primary test (7.7\% of true nulls rejected), and the beta-binomial test, which our rule then also requires, does not reject after correction ($p = 0.043$), so the difference is not supported.
Which topics differ depends on the topic model, but in 45 refits with other embeddings, fitting samples and seeds, every topic that differs after correction is less covered by listed outlets (Supplementary Section~\ref{sec:supplementary-themes}).
In contrast, a religious topic is larger in the pooled content of the listed group (17.2 points, $p = 0.003$, $\ph = 0.10$) than in its typical outlet (10.0 points, $p = 0.13$), and neither difference survives correction.

Counted by mentions, listed outlets are more negative toward the actors they cover in six of the seven substantive macro-categories (e.g., politics and governance, with 42.5\% vs.\ 30.9\%; Table~\ref{tab:shares}, Panel B).
Intervals that treat the 912\,479 political mentions as independent would be a few tenths of a point wide, whereas the intraclass correlations of the outlets, of 0.01 to 0.03 in the seven policy areas, imply design effects of 164 to 1\,515 by the formula for unequal cluster sizes~\citep{eldridge2006,kish1965}, and the political mentions carry about as much information as 602 independent ones.
With the outlet as the unit, the direction holds, but the certainty does not.
The typical listed outlet is more negative than the typical established one in every substantive macro-category, by 1.1 to 11.9 points, and the pooled difference is positive in six of seven, yet no difference survives correction under either estimand.
The largest typical-outlet difference, for information, media and science (11.9 points, $p = 0.016$), has a calibrated $p$-value of 0.020 and a Holm-adjusted one of 0.11.

The difference for politics and governance (7.6 points, $p = 0.16$) shows how much a typical-outlet comparison can hinge on small outlets.
For instance, \ro{euronews.ro}, whose 133 articles in the period yield 12 political mentions, 11 of them negative, raises the mean of the established outlets by 2.8 points.
Without it, the difference is 10.5 points ($p = 0.029$), while a beta-binomial model, which gives less weight to an outlet with few mentions, puts it at 10.0 points ($\ph = 0.14$ with the $\chi^2$ reference and 0.23 with the bootstrap reference).

The plain permutation test of the pooled difference, which treats outlets as exchangeable, would have declared six differences significant ($\ph \le 0.010$).
Under this design, it rejects a true null in 4.1\% to 15.8\% of the datasets for these six.
A binomial mixed model with an outlet random intercept finds no tonal difference after correction either ($\ph = 0.14$ for the politics category and $0.075$ for the information category).

\subsection{Variance Explained by the Label}
\label{sec:res_partition}

Across ten representations of the outlets (vocabulary, style, embeddings, topics, categories and tone), the label accounts for 6.0\% to 10.3\% of the variation between outlets~\citep[PERMANOVA;][]{anderson2001permanova}, against $1/30 = 3.3\%$ expected by chance alone with 31 outlets in two groups.
However, the listed outlets are more dispersed in every representation, which can produce such a result by itself~\citep{anderson2013walsh}.
A Welch-type test that does not pool the dispersions of the groups~\citep[$W^*_d$;][]{hamidi2019}, the primary test of this family, tests the null hypothesis that the two groups share a centroid in the representation against the alternative that their centroids differ, whatever their dispersions.
It finds a difference before correction in 4 of the 10 representations vs.\ 8 for PERMANOVA, and none after correction (smallest Holm-adjusted $p$-value = 0.17).
Additionally, clusterings of the outlets into two groups recover the labels weakly at best.
Average linkage splits off a single outlet in every representation (adjusted Rand index of 0.07 or less), and spectral clustering reaches at most 0.27.

Table~\ref{tab:partition} shows how much of the variation between outlets the label accounts for.
The point estimates are small: zero in 7 of the 16 comparisons and at most 21\% (negativity about information, media and science) and 13\% (the share of articles about identity, sovereignty and values).
However, the intervals that invert the primary test, which are too narrow because they ignore the uncertainty of the between-outlet variances, reach 50\% and 48\% and exclude zero only where that test does before correction (i.e., the economy topic and negativity about information; Table~\ref{tab:partition}).
Percentile intervals from resampling outlets within groups, which carry that uncertainty, are wider still and all start at zero (e.g., up to 55\% for the economy topic and 60\% for negativity about information).
The largest standardized difference, which does not depend on how many outlets of each kind were sampled, is about one between-outlet standard deviation (1.02 for negativity about information, media and science), a large difference by conventional standards.
With ten listed outlets, the data cannot distinguish a label that accounts for almost nothing from one that accounts for a moderate share of how outlets differ, while by the point estimates, outlets of the same group differ more from one another than the groups do in every comparison.

What the comparisons refer to matters as much.
Interpreted as statements about these 31 outlets in this period, with only their within-outlet error, 11 of the 15 typical-outlet differences would be significant after correction (5 topics and 6 tonal comparisons).
Because this error treats the articles and mentions of an outlet as independent, the count is an upper bound and serves as a description rather than a test of the same standing as the primary one.
In contrast, interpreted as statements about a population of such outlets, only one difference is significant after correction.

\begin{table}[tbp]
\setlength{\tabcolsep}{3.5pt}
\tbl{Share of the Variation Between Outlets That the Label Accounts For}
{\begin{tabular}{@{}lrrrr@{}}
\toprule
& \multicolumn{2}{c}{Share of articles} & \multicolumn{2}{c}{Negative share of mentions} \\
\cmidrule(lr){2-3}\cmidrule(l){4-5}
Macro-category & Share [95\% CI] & Std.\ diff. & Share [95\% CI] & Std.\ diff. \\
\midrule
Politics and governance & 0.00 [0.00, 0.14] & 0.00 & 0.03 [0.00, 0.25] & 0.41 \\
Justice and public order & 0.01 [0.00, 0.37] & 0.16 & 0.01 [0.00, 0.32] & 0.21 \\
Economy, public finance, infrastructure & 0.09 [0.01, 0.29] & $-0.75$ & 0.02 [0.00, 0.28] & 0.27 \\
Geopolitics and security & 0.00 [0.00, 0.26] & 0.00 & 0.04 [0.00, 0.32] & 0.40 \\
Society and public services & 0.00 [0.00, 0.12] & 0.00 & 0.00 [0.00, 0.25] & 0.00 \\
Identity, sovereignty, values & 0.13 [0.00, 0.48] & 0.69 & 0.00 [0.00, 0.17] & 0.00 \\
Information, media, science & 0.00 [0.00, 0.25] & 0.00 & 0.21 [0.01, 0.50] & 1.02 \\
Culture, sport, leisure & 0.00 [0.00, 0.15] & 0.00 & 0.09 [0.00, 0.44] & 0.55 \\
\bottomrule
\end{tabular}}
\begin{tabnote}
\textit{Note.} Share: estimated share of the between-group term in the variance of the outlets' true shares (Equation~\eqref{eq:partition}), with the squared difference corrected for its sampling variance; 95\% interval from the interval of the typical-outlet difference that inverts the primary test, with the between-outlet variances at their estimates; because it ignores the uncertainty of these variances, the interval is too narrow. 
The interval maps the interval of the true difference and so needs no correction for sampling variance, which is why it need not be centered on the corrected point estimate.
Std.\ diff.: typical-outlet difference, with the same correction (zero where the corrected squared difference is zero), divided by the root mean of the two groups' between-outlet variances.
The shares for balanced groups ($\pi = 1/2$) differ by at most 0.03.
\end{tabnote}
\label{tab:partition}
\end{table}

Table~\ref{tab:robustness} repeats the topical and tonal comparisons under alternative tests, measurements, periods and definitions of the groups.
Only the plain permutation test of the pooled difference, which ignores the unequal dispersion of the groups, finds several differences (2 topics and 6 tonal comparisons); the other tests of either estimand find at most two.
The economy topic difference survives the second measuring model, the adjustment for the months of collection and a minimum of 100 articles per outlet, but not the Welch test ($\ph = 0.18$), the beta-binomial test with its bootstrap reference ($\ph = 0.070$; with the $\chi^2$ reference, which is liberal with ten listed outlets, $\ph = 0.0495$), the window of July to September, the inclusion of the non-news domains, the addition of the five listed sites collected later ($\ph = 0.0504$) or 13 of the 31 runs that leave out one outlet, although before correction it stays below $p = 0.05$ whichever two listed outlets are left out (all 45 pairs).
The identity topic difference, significant in the pooled content and in the binomial mixed model, is significant for the typical outlet only in the beta-binomial model, the window of July to September and with a minimum of 100 articles per outlet.

\begin{table}[!ht]
\setlength{\tabcolsep}{4pt}
\tbl{Significant Outlet-Level Differences Under Alternative Tests, Measurements, Periods and Groups}
{\begin{tabular}{@{}>{\raggedright\arraybackslash\hangindent=1em}p{6.35cm}cc>{\raggedright\arraybackslash\hangindent=1em}p{4.73cm}@{}}
\toprule
Check & Topics & Tone & Note \\
\midrule
\multicolumn{4}{@{}l}{Estimand and test (21 established, 10 listed outlets)} \\ \midrule
Typical outlet, studentized permutation (primary) & 1 & 0 & Economy lower, $\ph = 0.041$ \\
Typical outlet, CR2 (Welch) & 0 & 0 & Economy $p = 0.022$ \\
Pooled difference, studentized permutation & 1 & 0 & Identity higher \\
Pooled difference, plain permutation & 2 & 6 & Liberal under this design \\
Mann-Whitney test of outlet shares & 0 & 0 & Information tone, rank-biserial $r = 0.59$, $\ph = 0.065$ \\
Binomial mixed model, outlet random intercept & 1 & 0 & Identity higher \\
Beta-binomial model, a dispersion for each group, $\chi^2$ reference & 2 & 0 & Economy lower, identity higher \\
Beta-binomial model, a dispersion for each group, bootstrap reference & 1 & 0 & Identity higher; economy $\ph = 0.070$ \\
Observed outlets as the target, within-outlet error only & 5 & 6 & Descriptive: these 31 outlets \\
Wild cluster bootstrap-$t$, pooled difference & 0 & 0 & Politics tone $p = 0.014$ \\ \midrule
\multicolumn{4}{@{}l}{Single outlets and the measuring model} \\ \midrule
Leaving out each outlet in turn (31 runs) & 0--1 & 0--1 & Economy in 18 of 31 runs \\
Second measuring model, common articles & 1 & 0 & Economy, with both models \\ \midrule
\multicolumn{4}{@{}l}{Period and definition of the groups (outlets established / listed)} \\ \midrule
July to September 2026 only (20~/~10) & 1 & 0 & Identity higher \\
Shares adjusted for the months of collection (21~/~10) & 1 & 0 & Economy $-8.5$ points, $\ph = 0.042$ \\
At least 100 articles or mentions per outlet (15--20~/~9--10) & 2 & 0 & Economy lower, identity higher; politics tone $\ph = 0.052$ \\
Non-news domains included (21~/~10--13), or \ro{secretele.com} left out (21~/~9) & 0 & 0 & \\
Established: rated ``high'' by Media Bias/Fact Check (4~/~10) & 0 & 1 & Politics tone 16.0 points, $\ph = 0.042$ \\
Established: the three news agencies (3~/~10) & 0 & 0 & Politics tone 20.1 points, $\ph = 0.073$ \\
Listed: with the five sites collected later (21~/~12--15) & 0 & 0 & Economy $-8.3$ points, $\ph = 0.0504$ \\
Listed: externally corroborated news outlets (21~/~3) & 0 & 0 & \\
\bottomrule
\end{tabular}}
\begin{tabnote}
\textit{Note.} Number of the eight macro-categories (topics) and of the seven substantive ones (tone) with a difference significant after Holm correction within the check (the same families for the mixed model and the wild bootstrap).
With three or four outlets in one group, the studentized test was not checked by simulation and its results are exploratory.
Details: Supplementary Sections~\ref{sec:supplementary-specifications}, \ref{sec:supplementary-robustness}, and~\ref{sec:supplementary-strata}.
\end{tabnote}
\label{tab:robustness}
\end{table}

The listed outlets outside the analytic sample leave this picture unchanged.
With the five small listed sites collected later (up to 15 listed outlets), no typical-outlet difference survives correction, and the tonal differences shrink.
The five mass-audience listed outlets differ from the established newsrooms in no topic or tone after correction.
In tone, they resemble the established newsrooms more than the other listed outlets: their typical outlet is less negative than the typical established one in seven of the eight macro-categories, and less negative than the typical small or mid-sized listed outlet in all eight.
Of these differences, only the one about politics and governance survives correction (15.0 points less negative than the small and mid-sized listed outlets, $\ph = 0.049$).

For the comparisons that are not significant, the intervals in Table~\ref{tab:shares} show what the data leave open.
No typical-outlet difference in topics or tone is equivalent to zero within $\pm5$ percentage points, and the upper bounds of the tonal intervals lie between 12 and 21 points.
With ten listed outlets, the nonsignificant comparisons are uninformative about differences of the size an article-level analysis suggests, ruling out only larger ones.

\subsection{Measurement Validation}
\label{sec:res_measurement}

The conclusions hold when a model of another family reads the same passages.
Re-read by Qwen3.6 27B, the 15\,288 articles of the second-model sample give the same direction in 13 of 14 comparisons (the exception, negativity about the identity category, is not significant with either model), and the typical-outlet differences of the two models correlate at $r = 0.95$ ($r = 0.85$ for the tonal differences alone).
The economy topic difference is significant after correction with both models (on these articles, Gemma: $-9.5$ points, $\ph = 0.021$; Qwen: $-10.0$, $\ph = 0.040$; Table~\ref{tab:checks}, Panel A; $-8.7$ with Gemma's labels on all articles).
The two models disagree about equally often in both groups: of the targets that both found, they give the same category to 77.3\% in established vs.\ 74.6\% in listed outlets, and the same polarity to 81.8\% vs.\ 81.1\%.

In the random passages, the model proposed 61\% of the 1\,170 distinct targets that the annotators marked (57.1\% in listed vs.\ 62.8\% in established outlets, a difference of $-5.7$ points, $[-11.7, 0.3]$), and the annotators had marked 68\% of the 1\,056 distinct targets that it proposed (1\,082 mentions); by outlet, its recall ranges from 26\% (\ro{secretele.com}) to 81\% (Supplementary Table~\ref{tab:supplementary-hv-outlets}).
Against the human labels, the model is less accurate on the category in listed outlets (57.7\% vs.\ 64.9\% of the labeled mentions) but not on the polarity (70.0\% vs.\ 73.0\%, or 72.6\% vs.\ 74.0\% with the sample weighted to the mentions it represents).
At the level of the macro-categories, on which the comparisons rest, it agrees with the annotators on 65.7\% vs.\ 75.8\% of the mentions ($-10.2$ points, $[-16.5, -3.8]$), a gap that lies mostly in culture, sport and leisure (46\% vs.\ 64\% of the targets that the annotators placed there, against 74\% vs.\ 77\% in the seven substantive macro-categories).

In the random passages, the model found economy targets less often in listed outlets (54\% vs.\ 69\%) and labeled those it found as economy less often there too (57\% vs.\ 70\%), so that it recovers economy targets as such 37\% less often there (relative sensitivity 0.63 [0.34, 1.05], from 56 economy targets in 18 passages of seven listed outlets).
The difference in article shares would no longer be significant at a relative sensitivity of 0.84, i.e., if the model detected the economy topic 16\% less often in listed outlets (Supplementary Table~\ref{tab:supplementary-tipping}). 
The measured ratio of 0.63 describes mentions and this threshold describes articles, but an error large enough to make the economy topic difference nonsignificant cannot be ruled out.

Pooled over the macro-categories, the correction lowers the negative share of the listed outlets from 40.1\% to 38.0\% ($[30.9, 45.1]$) and raises that of the established outlets from 32.3\% to 36.3\% ($[31.5, 41.2]$).
The model would thus understate the negativity of the established outlets by 11.0\% and overstate that of the listed outlets by 5.5\%, although both intervals include its own shares.
Corrected for its measured errors, the typical-outlet difference in overall negativity is 3.8 points instead of 6.4 ($p = 0.61$; Supplementary Section~\ref{sec:supplementary-content}).

Passage selection does not create the tonal difference.
The model preferred evaluative passages (93.5\% of those it selected from listed outlets vs.\ 87.0\% of those from established outlets), and in the randomly drawn control passages, mentions are less negative in both groups (29.3\% and 22.1\% vs.\ 45.6\% and 35.7\% in the selected passages of the same articles).
Listed outlets, however, remain more negative, by 7.2 points pooled over all macro-categories ([3.2, 12.3]) vs.\ 9.9 in the selected passages (Table~\ref{tab:checks}, Panel B).
Whether the selection also widens the difference is not established: pooled, it adds 2.7 points, significantly by the plain permutation test ($p = 0.006$; politics and governance, 5.5 points, $\ph = 0.003$), but tests of this kind treat outlets as exchangeable and reject up to 39\% of true nulls when the groups differ in dispersion (Section~\ref{sec:calibration}).
With the outlet as the unit, the selection effect of the typical listed outlet exceeds that of the typical established outlet by only 2.1 points ($p = 0.20$, studentized permutation test), and in no macro-category significantly (politics and governance: 4.5 points, $p = 0.21$).
Because the control passages are drawn from text the model did not select, they are less evaluative than the article as a whole, and the difference between the two measurements bounds what the selection adds only if the selected text makes up a similar share of the articles in both groups.
It is also worth noting that the articles receiving a control passage (5.3\% of the analytic sample) were longer than average.
Topics depend less on the selection: in the 15\,679 articles whose control passage has mentions, its macro-category agrees with that of the article for 74\%, the outlet shares by the two measurements correlate at 0.93 to 0.99 and the economy topic difference is the same in both ($-11.8$ and $-11.3$ points).

\subsection{Discussion}
\label{sec:discussion}

Comparisons of groups of news outlets are comparisons of small populations, and their conclusions depend on three choices: what is estimated, how it is tested, and on what a classifier is evaluated.
In our application, each choice changed a conclusion.
Counted by articles or mentions, the listed outlets differ clearly from established newsrooms; with the outlet as the unit, the answer depends on the target of inference (Section~\ref{sec:res_partition}), and across all 70 primary tests only exclamation marks and artificial intelligence survive correction, both only with the studentized $p$-value, whereas heat waves survives only with its calibrated $p$-value (0.0003); air travel survives with both (calibrated $p = 0.00015$), but the check flags its primary test, and the beta-binomial test that our rule then requires does not confirm it ($p = 0.043$) (Section~\ref{sec:res_style} and Supplementary Section~\ref{sec:supplementary-calibration}).
These differences plausibly mark the type of outlet (i.e., niche sites vs.\ generalist newsrooms that run routine service news from agency feeds, with which the label is confounded by construction) rather than anything about reliability, although we did not test this reading.
The typical listed outlet is more negative in every policy area, but with only differences of 11 to 19 points detectable, this is not evidence that the groups are alike in tone (answering \textbf{RQ6}).

Earlier work showed that classifiers trained on source labels can take a shortcut~\citep{geirhos2020}, recognizing the outlet rather than what its label asserts, and recommended outlet- and date-disjoint splits~\citep{bozarth2020,zhou2021hidden}.
We extend this line of work to descriptive comparisons, where the shortcut has a statistical counterpart: treating articles as replicates of their group, or outlets as exchangeable, overstates what a corpus can say about groups of outlets.
While the statistical tools come from other literatures, we contribute their application to comparisons of groups of sources, a check of the tests over the designs that such comparisons produce, and evidence from one application of how much they change the conclusions.
These tools apply to any comparison of groups of sources (e.g., news outlets, social media accounts or websites) with few sources of unequal size and dispersion, and because the package takes only source-level counts (Section~\ref{sec:software}), applying them to an existing study requires no access to its texts.

\paragraph{The estimand} The tonal result shows why a comparison of outlets must state what it estimates.
In our initial analysis, the pooled negative share of the listed outlets was higher in six policy areas, and a permutation test that keeps the outlet as the unit rejected equality in each.
Both statements are true, yet neither describes the typical listed outlet, because the pooled difference gives most weight to a few prolific and strongly negative outlets (e.g., \ro{activenews.ro} alone supplies 32\% of the political mentions of its group).
It is the relevant quantity for exposure to the content of the group in proportion to its volume, but not for the question that a source label raises, namely whether the outlets that carry it are alike.
The typical-outlet estimand, in turn, gives a small outlet the weight of a large one (e.g., \ro{euronews.ro} in the political comparison), and the precision-weighted mean of the beta-binomial model is its natural competitor; we kept equal weights as primary because they define the estimand without a model of how outlet shares are distributed.
Both estimands are legitimate, but the choice should be made, and stated, before the results are read (as should any minimum volume), and summary statements should name it, as ``the content of the listed outlets is more negative'' and ``the listed outlets are more negative'' are different claims.

\paragraph{The test} We argue that checking the tests is the most transferable part of our implementation.
Groups of outlets are few and unequal by construction, as lists of unreliable sources contain many small, idiosyncratic sites, while comparison groups of established newsrooms are larger and more alike.
Under exactly these conditions, the permutation test of an unstandardized difference, the remedy that outlet-level analyses (including our own initial analysis) reach for, loses control of its error rate.
A pooled difference is better reported as a description of the content, beside a studentized test of the typical outlet.
Where a design leaves doubt, the check under the observed design takes minutes, requires only outlet-level counts and turns an assumption about a test into an observation; it also covers the small levels at which a correction for multiple tests decides, as a test that holds 0.05 can exceed 0.005 several times over.

\paragraph{Classification and measurement} For detection, our results add to the evidence that random-split scores measure outlet recognition~\citep{bozarth2020,zhou2021hidden}.
A detector trained on outlet labels recognizes listed outlets whose genre is distinctive and misses those that write like mainstream newsrooms, such as the mass-audience outlets of the same list, which is the weakness that style-based attacks on fake-news detectors exploit~\citep{wu2024sheepdog}.
Outlet-disjoint evaluation, the recall of each unseen outlet, and an outlet probe are inexpensive additions to any evaluation on source-labeled data.
For measurement with language models, the second model and the control passages make it unlikely that the results reflect one model's reading of the passages or its selection of them, while the hand validation shows that the model agrees with human annotators less than they agree with each other ($\alpha$ of 0.60 and 0.58 vs.\ 0.84 and 0.82), most often because it assigns a polarity to targets that the annotators read as neutral (120 of the 260 polarity disagreements), and that its lower accuracy on the categories of listed outlets leaves the economy topic difference open to measurement error.

\subsection{Limitations}
\label{sec:limitations}

First, the list of disinformation sites is a contested classification from 2017, made without stated criteria, and the established newsrooms were chosen by editorial judgment, so the groups differ in scale, regional scope and genre as well as in the label.
Therefore, a difference between them describes the outlets that carry the label, not the effect of being listed or of publishing misinformation.\\
Second, neither group was sampled at random, the population our tests refer to is hypothetical and our conclusions do not extend to the mass-audience outlets on the same list.\\
Third, the outlets are not independent (e.g., agencies syndicate copy), while tests that treat outlets as exchangeable ignore such ties.\\
Fourth, the power is limited, as with ten listed outlets, only large differences are detectable.\\ 
Fifth, the check under the observed design assumes beta-binomial outlets whose true shares are unrelated to their volume (and, for the continuous style features, a model of how the dispersion of each group changes with its mean, to which the check of exclamation marks is sensitive), and the general simulation, although it relaxes both assumptions, does not cover every design a study may encounter; where one or two outlets of a group lie far from the rest, neither the tests nor the calibrated $p$-value hold their level.\\
Sixth, the content measures are a model's reading of passages that it selected, checked with a second model, random passages and human labels of 929 mentions and 280 passages, which, at 30 mentions per outlet, are too few to correct each outlet's share in each macro-category.
Errors that both models share, or that differ between outlets, would bias the outlet-level comparisons, while errors that do not differ would attenuate them.
In addition, six categories were defined after the annotation, and the macro-categories are only partly recovered from the data (adjusted Rand index of 0.42).\\
Finally, the outlets were collected over different parts of 2026, and the topical differences that appear or disappear in the common window of July to September show that the period matters.

\section{Conclusions}
\label{sec:conclusions}

In this paper, we proposed an outlet-level methodology for comparing news outlets grouped by source labels.
This framework consists of two explicit estimands, a partition of the variation between outlets, model-based checks of the candidate tests under the observed design, and outlet-level checks for both classifiers and LLM-produced content measures.
Because groups of outlets constitute small populations, inferences about them must be explicitly estimated and reported at the outlet level.
Revisiting the research questions from Section~\ref{sec:intro}:

\noindent\textbf{(RQ1)} A comparison of groups of outlets estimates either the pooled difference, which describes the content a group publishes, or the typical-outlet difference, which describes its typical member.
An article-level analysis estimates the former, and the two diverge unless the covariance terms of Equation~\eqref{eq:divergence} cancel, as they do when the volume of an outlet is uncorrelated with its share within each group.\\
\noindent\textbf{(RQ2)} For the typical outlet, a studentized permutation test or Welch's test holds its level unless one group is far more dispersed or a few of its outlets lie far from the rest, whereas tests of the pooled difference do not once outlets differ in volume and dispersion.
A simulation under the observed design checks any test from outlet-level counts alone.\\
\noindent\textbf{(RQ3)} With ten listed outlets, the data cannot distinguish a label that accounts for almost none of the variation between outlets from one that accounts for a moderate share.\\
\noindent\textbf{(RQ4)} Classifiers trained on the label learn mostly to recognize outlets and genres, and recognize unseen listed outlets mainly when their genre is distinctive.
Since the label is not a measure of reliability (Section~\ref{sec:list}), what remains on unseen outlets is a signal of the label, not of reliability.
Classifiers should be evaluated on unseen outlets, per outlet, and probed for outlet identity.\\
\noindent\textbf{(RQ5)} Validation by outlet, a second model of another family and randomly drawn control passages check the measurement at the level at which the groups are compared.
In the application, neither the model's reading of the passages, checked with the second model, nor its selection of them created the tonal differences, but against human labels the model may understate the negativity of established outlets (by an estimated 11.0\%) and overstate that of listed outlets (by 5.5\%), with intervals that include no error, and its measured errors could account for the economy topic difference.\\
\noindent\textbf{(RQ6)} Counted by articles or mentions, the listed outlets differ from the established newsrooms in style, topics and tone.
Interpreted as statements about outlets of the kind the label covers, almost none of these differences survives correction.
The typical listed outlet is more negative in every policy area, but the data rule out only tonal differences larger than 12 to 21 points, leaving moderate differences open.

\textbf{Future work.} Three extensions follow from the limits of this study.
First, reach-weighted estimands require audience data for every outlet, which exist for the largest Romanian brands~\citep{radu2026dnr} but not for most listed sites, and combining the two sources would show what audiences encounter rather than what outlets publish.
Second, the package compares two groups on one binary property without covariates, whereas outlet-level regression with studentized permutation inference would allow comparisons adjusted for genre, scale, or region, which a source label confounds by construction.
Third, validation against human labels should be repeated across measuring models and prompts at the level of outlets, since errors that differ between outlets are the ones that bias comparisons of groups.

\begingroup
\appendix

\appendixsection{Outlets and Measurement Validation}
\label{app:a}

Table~\ref{tab:outlets} lists the outlets of the analytic sample, and Table~\ref{tab:checks} reports two of the validation checks described in Section~\ref{sec:measurement}: the labels of a second measuring model, and the group difference in negativity in randomly drawn passages compared with the passages that the model selected. 
The validation against human labels is reported in Supplementary Section~\ref{sec:supplementary-content}.

\begin{table}[tbp]
\setlength{\tabcolsep}{4pt}
\tbl{Outlets of the Analytic Sample}
{\begin{tabular}{@{}lrr@{\hspace{2.5em}}lrr@{}}
\toprule
\multicolumn{3}{@{}c}{Established outlets} & \multicolumn{3}{c@{}}{Listed outlets} \\
\cmidrule(r){1-3}\cmidrule(l){4-6}
Outlet & Articles & Months & Outlet & Articles & Months \\
\midrule
\ro{ziare.com} & 45\,444 & 9 & \ro{comisarul.ro} & 8\,268 & 9 \\
\ro{news.ro} & 39\,487 & 9 & \ro{activenews.ro} & 7\,062 & 9 \\
\ro{mediafax.ro} & 37\,386 & 9 & \ro{napocanews.ro} & 3\,580 & 9 \\
\ro{g4media.ro} & 33\,106 & 9 & \ro{flux24.ro} & 3\,487 & 9 \\
\ro{adevarul.ro} & 29\,673 & 9 & \ro{secretele.com} & 2\,398 & 9 \\
\ro{digi24.ro} & 27\,184 & 8 & \ro{criterii.ro} & 2\,033 & 9 \\
\ro{stirileprotv.ro} & 25\,411 & 8 & \ro{luju.ro} & 1\,206 & 9 \\
\ro{hotnews.ro} & 22\,647 & 9 & \ro{gandeste.org} & 671 & 9 \\
\ro{spotmedia.ro} & 15\,172 & 9 & \ro{lovendal.ro} & 511 & 9 \\
\ro{rador.ro} & 9\,935 & 9 & \ro{curentul.info} & 467 & 9 \\
\ro{tvrinfo.ro} & 8\,202 & 7 & & & \\
\ro{edupedu.ro} & 5\,035 & 9 & & & \\
\ro{biziday.ro} & 3\,146 & 9 & & & \\
\ro{zf.ro} & 1\,294 & 4 & & & \\
\ro{libertatea.ro} & 1\,042 & 2 & & & \\
\ro{romania.europalibera.org} & 835 & 3 & & & \\
\ro{agerpres.ro} & 412 & 1 & & & \\
\ro{euronews.ro} & 133 & 8 & & & \\
\ro{context.ro} & 99 & 9 & & & \\
\ro{recorder.ro} & 63 & 9 & & & \\
\ro{pressone.ro} & 31 & 7 & & & \\
\bottomrule
\end{tabular}}
\begin{tabnote}
\textit{Note.} Articles of the analytic sample, January to September 2026.
Months: calendar months in which the outlet has articles.
\end{tabnote}
\label{tab:outlets}
\end{table}

\begin{table}[!htbp]
\setlength{\tabcolsep}{2.25pt}
\tbl{Measurement Validation: A Second Model and Randomly Drawn Passages}
{\begin{tabular}{@{}>{\raggedright\arraybackslash}p{3.95cm}rrrrr@{}}
\toprule
\multicolumn{6}{@{}l}{A. Typical-outlet differences with the labels of two measuring models} \\
\midrule
& \multicolumn{2}{c}{Share of articles} & \multicolumn{3}{c}{Negative share of mentions} \\
\cmidrule(lr){2-3}\cmidrule(l){4-6}
Macro-category & \multicolumn{1}{c}{Gemma 4 31B} & \multicolumn{1}{c}{Qwen3.6 27B} & Gemma 4 31B & \multicolumn{2}{r}{Qwen3.6 27B} \\
\midrule
Politics and governance & 1.0 & 1.7 & 8.8 & \multicolumn{2}{r}{4.4} \\
Justice and public order & 6.7 & 7.0 & 4.9 & \multicolumn{2}{r}{4.3} \\
Economy, public finance, infrastructure & $-9.5$$^{*}$ & $-10.0$$^{*}$ & 5.0 & \multicolumn{2}{r}{3.6} \\
Geopolitics and security & $-5.6$ & $-6.6$ & 4.5 & \multicolumn{2}{r}{5.8} \\
Society and public services & 1.7 & 1.3 & 6.4 & \multicolumn{2}{r}{9.8} \\
Identity, sovereignty, values & 4.6 & 4.2 & 0.5 & \multicolumn{2}{r}{$-2.5$} \\
Information, media, science & 1.1 & 2.4 & 12.4 & \multicolumn{2}{r}{13.0} \\
\midrule
\multicolumn{6}{@{}l}{B. Negativity in randomly drawn and in selected passages} \\
\midrule
& Random passages & Selected passages & \multicolumn{3}{c}{Selection effect} \\
\cmidrule(lr){2-2}\cmidrule(lr){3-3}\cmidrule(l){4-6}
Macro-category & Diff. [95\% CI] & Diff. [95\% CI] & Pooled & Typical & $p$ \\
\midrule
All macro-categories & 7.2 [3.2, 12.3] & 9.9 [5.2, 16.2] & 2.7 & 2.1 & 0.20 \\
Politics and governance & 9.9 [0.7, 20.9] & 15.3 [6.6, 25.6] & 5.5 & 4.5 & 0.21 \\
Justice and public order & 2.3 [$-7.4$, 18.4] & 4.7 [$-1.5$, 16.5] & 2.4 & 2.0 & 0.51 \\
Economy, public finance, infrastructure & 7.6 [1.9, 18.3] & 11.2 [5.4, 23.0] & 3.6 & 2.9 & 0.61 \\
Geopolitics and security & 10.7 [6.9, 20.3] & 9.0 [4.4, 17.5] & $-1.8$ & $-2.8$ & 0.074 \\
Society and public services & 10.8 [1.3, 17.2] & 10.5 [1.8, 16.6] & $-0.3$ & $-2.3$ & 0.58 \\
Identity, sovereignty, values & $-4.2$ [$-10.9$, 5.7] & $-0.3$ [$-10.3$, 6.7] & 3.9 & 1.5 & 0.72 \\
Information, media, science & 6.5 [$-2.5$, 15.6] & 12.7 [$-1.9$, 26.3] & 6.2 & 2.5 & 0.50 \\
\bottomrule
\end{tabular}}
\begin{tabnote}
\textit{Note.} Panel A: the 15\,288 articles both models read.
Typical-outlet difference in percentage points (listed minus established); $^{*}$significant after Holm correction over the seven substantive macro-categories (studentized permutation test; over all eight, as in Table~\ref{tab:shares}, \ph{} = 0.025 with Gemma and 0.046 with Qwen).
Panel B: Pooled difference in the negative share of the mentions, listed minus established, in percentage points, in the articles with a random control passage, over the outlets with at least 10 mentions in the macro-category in both the random and the selected passages, so that the two differences and the selection effect refer to the same outlets; intervals from resampling outlets within groups, which undercover with ten outlets (Section~\ref{sec:calibration}) and are descriptive.
Selection effect: pooled, the difference of the two differences; typical, the difference between the groups' mean outlet selection effects (each outlet's negative share in its selected minus its random passages), with the $p$-value of the studentized permutation test, computed exactly.
None is significant after Holm correction over the seven macro-categories (smallest \ph{} = 0.52). 
The plain permutation test of the pooled selection effect gives $p = 0.006$ over all macro-categories and \ph{} = 0.003 for politics and governance, but tests of this kind are liberal when the groups differ in dispersion (Section~\ref{sec:calibration}).
\end{tabnote}
\label{tab:checks}
\end{table}

\ifanonymous\else
\begin{acknowledgments}
The research presented in this article was supported in part by 
a grant from the Ministry of Research, Innovation and Digitization, CCCDI-UEFISCDI, project number PN-IV-P8-8.3-PM-RO-FR-2025-0101, within PNCDI IV, through the ``DEFENCE: Data-driven harmful content detection system'' project (UEFISCDI ROFR2025 grant no. 18BMFR/06.07.2026).
\end{acknowledgments}

\section*{Author contributions}
\textbf{Ana-Maria Luisa Mocanu:} Writing – review \& editing, Writing – original draft, Visualization, Validation, Software, Resources, Methodology, Investigation, Formal analysis, Data curation, Conceptualization.\\
\textbf{Ciprian-Octavian Truică}: Writing – review \& editing, Writing – original draft, Visualization, Validation, Supervision, Software, Resources, Project administration, Methodology, Investigation, Funding acquisition, Formal analysis, Data curation, Conceptualization.\\
\textbf{Elena-Simona Apostol}: Writing – review \& editing, Writing – original draft, Visualization, Validation, Supervision, Software, Resources, Project administration, Methodology, Investigation, Funding acquisition, Formal analysis, Data curation, Conceptualization.

\section*{Disclosure statement}
The authors report there are no competing interests to declare.

\section*{ORCID}
Ana-Maria Luisa Mocanu \href{https://orcid.org/0009-0005-2646-4086}{https://orcid.org/0009-0005-2646-4086}\\
Ciprian-Octavian Truică \href{https://orcid.org/0000-0001-7292-4462}{https://orcid.org/0000-0001-7292-4462}\\
Elena-Simona Apostol \href{https://orcid.org/0000-0001-6397-4951}{https://orcid.org/0000-0001-6397-4951}
\fi

\section*{Ethical considerations}
The articles were collected from publicly accessible pages for text and data mining for the purposes of scientific research, which Romanian copyright law permits for research organizations since Law No.~69/2022 transposed Directive (EU) 2019/790 (Article~3).
Unlike the general exception of Article~4, this exception cannot be overridden by machine-readable reservations such as robots.txt, which were not treated as a bar to collection.
Requests were rate-limited (one at a time per site, with random delays of one to five seconds) and presented themselves as an ordinary browser, because several sites served anti-bot pages to other requests; of the sites that still blocked access, \ro{libertatea.ro} was collected only in part (two months) and \ro{bzi.ro} not at all.
The article texts and the passages are not redistributed; the released data contain the URLs of the articles, the outlet-level counts and the labels that the models and the annotators gave to each target, with the target's name but without the text around it.
We name the outlets because the 2017 list that defines the groups is public, and we use neutral group labels, so that no result characterizes an individual outlet as unreliable.
Persons named in the articles are analyzed only in aggregate, as targets of mentions at the level of outlets.

\section*{Data availability statement}
The package \texttt{outletwise} (\url{https://github.com/DS4AI-UPB/outletwise}) and the replication code (\url{https://github.com/DS4AI-UPB/more-than-meets-the-label}) are openly available.
The URLs of the articles, the labels of the models and of the annotators and the derived outlet-level data are openly available at Zenodo (\url{https://doi.org/10.5281/zenodo.25520874}).
The article texts are protected by copyright and are not distributed.

\section*{Use of artificial intelligence}
The content measures were produced by language models, as described in the section on content measures.
During the preparation of this work, the authors used Claude (Anthropic) to improve the readability and language of the manuscript.
After using this tool, the authors reviewed and edited the content as needed and take full responsibility for the content of the published article.

\section*{Supplementary material}
Supplementary material for this article is available online.

\bibliographystyle{compling}
\bibliography{references}
\clearpage
\endgroup

\makeatletter
\let\maketitle\articlemaketitle
\let\@maketitle\article@maketitle
\let\cleardoublepage\clearpage
\global\aucount\z@
\global\totalaffiliations\z@
\stepcounter{chapter}
\renewcommand{\theHsection}{supp.\arabic{section}}
\renewcommand{\theHtable}{supp.\arabic{table}}
\renewcommand{\theHfigure}{supp.\arabic{figure}}
\renewcommand{\theHequation}{supp.\arabic{equation}}
\newwrite\suppaux
\immediate\openout\suppaux=supp.aux
\def\@extra@b@citeb{@supp}
\immediate\write\@auxout{\string\gdef\string\@extra@binfo{@supp}}
\let\article@sort@cites\NAT@sort@cites
\def\NAT@sort@cites#1{\let\article@auxout\@auxout\let\@auxout\suppaux\article@sort@cites{#1}\let\@auxout\article@auxout}
\renewcommand{\bibliographystyle}[1]{\immediate\write\suppaux{\string\bibstyle{#1}}}
\renewcommand{\bibliography}[1]{\immediate\write\suppaux{\string\bibdata{#1}}\begin{thebibliography}{36}
\expandafter\ifx\csname natexlab\endcsname\relax\def\natexlab#1{#1}\fi

\bibitem[{Anderson(2001)}]{anderson2001permanova}
Anderson, Marti~J. 2001.
\newblock A new method for non-parametric multivariate analysis of variance.
\newblock \emph{Austral Ecology}, 26(1):32--46.
\newblock \url{https://doi.org/10.1111/j.1442-9993.2001.01070.pp.x}.

\bibitem[{Anderson(2006)}]{anderson2006permdisp}
Anderson, Marti~J. 2006.
\newblock Distance-based tests for homogeneity of multivariate dispersions.
\newblock \emph{Biometrics}, 62(1):245--253.
\newblock \url{https://doi.org/10.1111/j.1541-0420.2005.00440.x}.

\bibitem[{Anderson and Walsh(2013)}]{anderson2013walsh}
Anderson, Marti~Jane and Daniel C.~I. Walsh. 2013.
\newblock Permanova, {ANOSIM}, and the {Mantel} test in the face of
  heterogeneous dispersions: What null hypothesis are you testing?
\newblock \emph{Ecological Monographs}, 83(4):557--574.
\newblock \url{https://doi.org/10.1890/12-2010.1}.

\bibitem[{Baumgartner, Breunig, and Grossman(2019)}]{baumgartner2019}
Baumgartner, Frank~R., Christian Breunig, and Emiliano Grossman, editors. 2019.
\newblock \emph{Comparative Policy Agendas: Theory, Tools, Data}.
\newblock Oxford University Press.
\newblock \url{https://doi.org/10.1093/oso/9780198835332.001.0001}.

\bibitem[{Bell and McCaffrey(2002)}]{bell2002}
Bell, Robert~M. and Daniel~F. McCaffrey. 2002.
\newblock Bias reduction in standard errors for linear regression with
  multi-stage samples.
\newblock \emph{Survey Methodology}, 28(2):169--181.

\bibitem[{Benjamini and Hochberg(1995)}]{benjamini1995}
Benjamini, Yoav and Yosef Hochberg. 1995.
\newblock Controlling the false discovery rate: {A} practical and powerful
  approach to multiple testing.
\newblock \emph{Journal of the Royal Statistical Society: Series B
  (Methodological)}, 57(1):289--300.
\newblock \url{https://doi.org/10.1111/j.2517-6161.1995.tb02031.x}.

\bibitem[{Blei, Ng, and Jordan(2003)}]{blei2003lda}
Blei, David~M., Andrew~Y. Ng, and Michael~I. Jordan. 2003.
\newblock Latent {Dirichlet} allocation.
\newblock \emph{Journal of Machine Learning Research}, 3:993--1022.

\bibitem[{Bouma(2009)}]{bouma2009}
Bouma, Gerlof. 2009.
\newblock Normalized (pointwise) mutual information in collocation extraction.
\newblock In \emph{Proceedings of the Biennial {GSCL} Conference}, pages
  31--40.

\bibitem[{Burrows(2002)}]{burrows2002}
Burrows, John. 2002.
\newblock `{Delta}': {A} measure of stylistic difference and a guide to likely
  authorship.
\newblock \emph{Literary and Linguistic Computing}, 17(3):267--287.
\newblock \url{https://doi.org/10.1093/llc/17.3.267}.

\bibitem[{Cameron, Gelbach, and Miller(2008)}]{cameron2008}
Cameron, A.~Colin, Jonah~B. Gelbach, and Douglas~L. Miller. 2008.
\newblock Bootstrap-based improvements for inference with clustered errors.
\newblock \emph{The Review of Economics and Statistics}, 90(3):414--427.
\newblock \url{https://doi.org/10.1162/rest.90.3.414}.

\bibitem[{Campello, Moulavi, and Sander(2013)}]{campello2013hdbscan}
Campello, Ricardo J. G.~B., Davoud Moulavi, and J{\"o}rg Sander. 2013.
\newblock Density-based clustering based on hierarchical density estimates.
\newblock In \emph{Advances in Knowledge Discovery and Data Mining ({PAKDD}
  2013)}, volume 7819 of \emph{Lecture Notes in Computer Science}, pages
  160--172, Springer.
\newblock \url{https://doi.org/10.1007/978-3-642-37456-2_14}.

\bibitem[{Chen et~al.(2024)Chen, Xiao, Zhang, Luo, Lian, and
  Liu}]{chen2024bgem3}
Chen, Jianlyu, Shitao Xiao, Peitian Zhang, Kun Luo, Defu Lian, and Zheng Liu.
  2024.
\newblock {M}3-embedding: Multi-linguality, multi-functionality,
  multi-granularity text embeddings through self-knowledge distillation.
\newblock In \emph{Findings of the {A}ssociation for {C}omputational
  {L}inguistics: {ACL} 2024}, pages 2318--2335, Association for Computational
  Linguistics, Bangkok, Thailand.
\newblock \url{https://doi.org/10.18653/v1/2024.findings-acl.137}.

\bibitem[{Clarke(1993)}]{clarke1993}
Clarke, K.~Robert. 1993.
\newblock Non-parametric multivariate analyses of changes in community
  structure.
\newblock \emph{Australian Journal of Ecology}, 18(1):117--143.
\newblock \url{https://doi.org/10.1111/j.1442-9993.1993.tb00438.x}.

\bibitem[{Egami et~al.(2023)Egami, Hinck, Stewart, and Wei}]{egami2023dsl}
Egami, Naoki, Musashi Hinck, Brandon~M. Stewart, and Hanying Wei. 2023.
\newblock Using imperfect surrogates for downstream inference: Design-based
  supervised learning for social science applications of large language models.
\newblock In \emph{Advances in Neural Information Processing Systems 36: Annual
  Conference on Neural Information Processing Systems 2023, NeurIPS 2023, New
  Orleans, LA, USA, December 10 - 16, 2023}.
\newblock
  \url{http://papers.nips.cc/paper_files/paper/2023/hash/d862f7f5445255090de13b825b880d59-Abstract-Conference.html}.

\bibitem[{{Gemma Team}(2026)}]{gemma4}
{Gemma Team}. 2026.
\newblock Gemma 4 technical report.
\newblock {arXiv}:2607.02770. \url{https://doi.org/10.48550/arXiv.2607.02770}.

\bibitem[{Grootendorst(2022)}]{grootendorst2022bertopic}
Grootendorst, Maarten. 2022.
\newblock {BERTopic}: Neural topic modeling with a class-based {TF-IDF}
  procedure.
\newblock {arXiv}:2203.05794. \url{https://doi.org/10.48550/arXiv.2203.05794}.

\bibitem[{Hamidi et~al.(2019)Hamidi, Wallace, Vasu, and
  Alekseyenko}]{hamidi2019}
Hamidi, Bashir, Kristin Wallace, Chenthamarakshan Vasu, and Alexander~V.
  Alekseyenko. 2019.
\newblock {$W_d^*$}-test: Robust distance-based multivariate analysis of
  variance.
\newblock \emph{Microbiome}, 7(1):51.
\newblock \url{https://doi.org/10.1186/s40168-019-0659-9}.

\bibitem[{Hubert and Arabie(1985)}]{hubert1985}
Hubert, Lawrence and Phipps Arabie. 1985.
\newblock Comparing partitions.
\newblock \emph{Journal of Classification}, 2(1):193--218.
\newblock \url{https://doi.org/10.1007/BF01908075}.

\bibitem[{Kwon et~al.(2023)Kwon, Li, Zhuang, Sheng, Zheng, Yu, Gonzalez, Zhang,
  and Stoica}]{kwon2023vllm}
Kwon, Woosuk, Zhuohan Li, Siyuan Zhuang, Ying Sheng, Lianmin Zheng, Cody~Hao
  Yu, Joseph Gonzalez, Hao Zhang, and Ion Stoica. 2023.
\newblock Efficient memory management for large language model serving with
  {PagedAttention}.
\newblock In \emph{Proceedings of the 29th Symposium on Operating Systems
  Principles ({SOSP} '23)}, pages 611--626, Association for Computing
  Machinery, New York, NY, USA.
\newblock \url{https://doi.org/10.1145/3600006.3613165}.

\bibitem[{Lee and Seung(1999)}]{lee1999nmf}
Lee, Daniel~D. and H.~Sebastian Seung. 1999.
\newblock Learning the parts of objects by non-negative matrix factorization.
\newblock \emph{Nature}, 401(6755):788--791.
\newblock \url{https://doi.org/10.1038/44565}.

\bibitem[{Lin(1991)}]{lin1991}
Lin, Jianhua. 1991.
\newblock Divergence measures based on the {Shannon} entropy.
\newblock \emph{IEEE Transactions on Information Theory}, 37(1):145--151.
\newblock \url{https://doi.org/10.1109/18.61115}.

\bibitem[{MacKinnon and Webb(2017)}]{mackinnon2017}
MacKinnon, James~G. and Matthew~D. Webb. 2017.
\newblock Wild bootstrap inference for wildly different cluster sizes.
\newblock \emph{Journal of Applied Econometrics}, 32(2):233--254.
\newblock \url{https://doi.org/10.1002/jae.2508}.

\bibitem[{Mantel(1967)}]{mantel1967}
Mantel, Nathan. 1967.
\newblock The detection of disease clustering and a generalized regression
  approach.
\newblock \emph{Cancer Research}, 27(2):209--220.

\bibitem[{McInnes, Healy, and Melville(2018)}]{mcinnes2018umap}
McInnes, Leland, John Healy, and James Melville. 2018.
\newblock {UMAP}: {Uniform} manifold approximation and projection for dimension
  reduction.
\newblock {arXiv}:1802.03426. \url{https://doi.org/10.48550/arXiv.1802.03426}.

\bibitem[{{Mediafax}(2017)}]{mediafax2017denecrezut}
{Mediafax}. 2017.
\newblock Aplicația „{De} necrezut” vânează fake news-urile din
  {România}. {Care} sunt cele 70 de site-uri vizate [{The} ``{De} necrezut''
  app hunts fake news in {Romania}: {The} 70 targeted sites].
\newblock Mediafax.ro.
\newblock
  \url{https://www.mediafax.ro/cultura-media/aplicatia-de-necrezut-vaneaza-fake-news-urile-din-romania-care-sunt-cele-70-de-site-uri-vizate-16156645}.

\bibitem[{Mocanu, Truic{\u{a}}, and Apostol(2026)}]{mocanu2026agreemint}
Mocanu, Ana-Maria~Luisa, Ciprian-Octavian Truic{\u{a}}, and Elena-Simona
  Apostol. 2026.
\newblock agreemint: Inter-annotator agreement for structured annotation in
  {Python}.
\newblock Python package version 0.1.0.
  \url{https://github.com/DS4AI-UPB/agreemint}.

\bibitem[{Monroe, Colaresi, and Quinn(2008)}]{monroe2008}
Monroe, Burt~L., Michael~P. Colaresi, and Kevin~M. Quinn. 2008.
\newblock Fightin’ words: Lexical feature selection and evaluation for
  identifying the content of political conflict.
\newblock \emph{Political Analysis}, 16(4):372–403.
\newblock \url{https://doi.org/10.1093/pan/mpn018}.

\bibitem[{Pustejovsky and Tipton(2018)}]{pustejovsky2018}
Pustejovsky, James~E. and Elizabeth Tipton. 2018.
\newblock Small-sample methods for cluster-robust variance estimation and
  hypothesis testing in fixed effects models.
\newblock \emph{Journal of Business \& Economic Statistics}, 36(4):672--683.
\newblock \url{https://doi.org/10.1080/07350015.2016.1247004}.

\bibitem[{{Qwen Team}(2026)}]{qwen36}
{Qwen Team}. 2026.
\newblock {Qwen3.6-27B}: Flagship-level coding in a {27B} dense model.
\newblock Qwen blog.
\newblock \url{https://qwen.ai/blog?id=qwen3.6-27b}.

\bibitem[{Reimers and Gurevych(2020)}]{reimers2020multilingual}
Reimers, Nils and Iryna Gurevych. 2020.
\newblock Making monolingual sentence embeddings multilingual using knowledge
  distillation.
\newblock In \emph{Proceedings of the 2020 Conference on Empirical Methods in
  Natural Language Processing (EMNLP)}, pages 4512--4525, Association for
  Computational Linguistics, Online.
\newblock \url{https://doi.org/10.18653/v1/2020.emnlp-main.365}.

\bibitem[{R{\"o}der, Both, and Hinneburg(2015)}]{roder2015coherence}
R{\"o}der, Michael, Andreas Both, and Alexander Hinneburg. 2015.
\newblock Exploring the space of topic coherence measures.
\newblock In \emph{Proceedings of the Eighth {ACM} International Conference on
  Web Search and Data Mining}, pages 399--408.
\newblock \url{https://doi.org/10.1145/2684822.2685324}.

\bibitem[{Snijders and Bosker(2012)}]{snijders2012}
Snijders, Tom A.~B. and Roel~J. Bosker. 2012.
\newblock \emph{Multilevel Analysis: An Introduction to Basic and Advanced
  Multilevel Modeling}, 2 edition.
\newblock Sage, London.

\bibitem[{Wang et~al.(2024)Wang, Yang, Huang, Yang, Majumder, and
  Wei}]{wang2024me5}
Wang, Liang, Nan Yang, Xiaolong Huang, Linjun Yang, Rangan Majumder, and Furu
  Wei. 2024.
\newblock Multilingual {E5} text embeddings: A technical report.
\newblock {arXiv}:2402.05672. \url{https://doi.org/10.48550/arXiv.2402.05672}.

\bibitem[{Ward(1963)}]{ward1963}
Ward, Joe~H., Jr. 1963.
\newblock Hierarchical grouping to optimize an objective function.
\newblock \emph{Journal of the American Statistical Association},
  58(301):236--244.
\newblock \url{https://doi.org/10.1080/01621459.1963.10500845}.

\bibitem[{Webb(2023)}]{webb2023}
Webb, Matthew~D. 2023.
\newblock Reworking wild bootstrap-based inference for clustered errors.
\newblock \emph{Canadian Journal of Economics}, 56(3):839--858.
\newblock \url{https://doi.org/10.1111/caje.12661}.

\bibitem[{Zhang et~al.(2025)Zhang, Li, Long, Zhang, Lin, Yang, Xie, Yang
  et~al.}]{zhang2025qwen3embedding}
Zhang, Yanzhao, Mingxin Li, Dingkun Long, Xin Zhang, Huan Lin, Baosong Yang,
  Pengjun Xie, An~Yang, et~al. 2025.
\newblock {Qwen3 Embedding}: Advancing text embedding and reranking through
  foundation models.
\newblock {arXiv}:2506.05176. \url{https://doi.org/10.48550/arXiv.2506.05176}.

\end{thebibliography}
}\immediate\write\@auxout{\string\gdef\string\@extra@binfo{}}}
\setcounter{secnumdepth}{3}
\setlength{\LTcapwidth}{\textwidth}
\newcommand{\tableofcontents}{\section*{Contents}\@starttoc{toc}}
\renewcommand*{\l@section}{\@dottedtocline{1}{0em}{2.3em}}

\def\LT@makecaption#1#2#3{\LT@mcol\LT@cols{@{}l}{\hbox to\z@{\parbox[t]{\LTcapwidth}{%
  \@maketablecaption{#2}{#3}\vskip\belowcaptionskip}\hss}}}
\makeatother

\renewcommand{\floatpagefraction}{0.9}
\renewcommand{\topfraction}{0.9}
\renewcommand{\bottomfraction}{0.8}
\renewcommand{\textfraction}{0.07}
\renewcommand{\tablename}{Supplementary Table}
\renewcommand{\figurename}{Supplementary Figure}
\newcommand{\cat}[1]{{\ttfamily #1}}

\dochead{Supplementary Material}

\runningtitle{Supplementary Material: More Than Meets the Label}
\runningauthor{Mocanu, Truică, and Apostol}

\title{Supplementary Material for ``More Than Meets the Label: An Outlet-Level Framework for Estimands, Inference and Evaluation in Source-Labeled News''}

\author{Ana-Maria Luisa Mocanu, Ciprian-Octavian Truică, Elena-Simona Apostol}

\affilblock{
    \affil{National University of Science and Technology POLITEHNICA Bucharest, Bucharest, Romania\\
    \email{ana\_maria.mogoase@upb.ro},
    \email{ciprian.truica@upb.ro},
    \email{elena.apostol@upb.ro}
    }
}

\maketitle

\noindent Conventions. \emph{Listed} outlets are those on the 2017 list of disinformation sites, \emph{established} outlets the comparison group (in tables, L and E).
In formulas, as in the article, $A$ is the established and $B$ the listed group.
Differences are listed minus established, in percentage points unless stated otherwise.
\emph{Typical outlet}: the difference of the means of the outlet-level shares; \emph{pooled}: the difference of the shares of all articles or mentions of each group.
Unless stated otherwise, both are tested with the studentized permutation test of the null hypothesis that the difference is zero against the two-sided alternative that it is not (Equation~\eqref{eq:hyp_typical} of the article), its $p$-value computed exactly from every assignment of the group labels to the outlets (or from 10\,000 random assignments where these exceed 100 million, as with 15 listed outlets), and \ph{} is Holm-adjusted within the family named in each note or, where none is named, within the eight macro-categories for article shares and the seven substantive ones for negative shares (so that the negative share of culture, sport and leisure has no adjusted value).
The analytic sample holds 21 established and 10 listed outlets. 
Supplementary Sections, Tables and Figures are those of this supplement; those of the article are named as such (e.g., Table~\ref{tab:shares} of the article).

\addtocontents{toc}{\protect\setcounter{tocdepth}{2}}
\tableofcontents

\section{Outlets and the Listed Sites}
\label{sec:supplementary-outlets}

Supplementary Table~\ref{tab:supplementary-outlets} gives, for the 31 outlets of the analytic sample, the median length of their articles and their \emph{signature words}, the six words most over-represented in the outlet relative to all other outlets, in the style sample \citep[log-odds ratio with an informative Dirichlet prior;][]{monroe2008}; their volumes and months of collection are in Table~\ref{tab:outlets} of the article. 
The dates of two outlets (\ro{luju.ro} and \ro{euronews.ro}) were corrected after collection, and their articles from outside the period were dropped.
Three listed domains were excluded from the analytic sample after their content showed that they publish no news: \ro{infopuls.ro} (46 articles, game guides), \ro{obiectiv.info} (9, product descriptions) and \ro{cunoastelumea.ro} (3, casino promotion).

\begin{table}[!htbp]
\setlength{\tabcolsep}{3pt}
\tbl{Median Length and Signature Words of the Outlets of the Analytic Sample}
{\footnotesize\begin{tabular}{@{}>{\raggedright\arraybackslash}p{1.60cm}lr>{\raggedright\arraybackslash}p{7.45cm}@{}}
\toprule
&  & Median & \\
Group & Outlet & words & Signature words \\
\midrule
\multirow{21}{=}{\raggedright Established} & \ro{ziare.com} & 412 & \ro{psd, ziare, lucescu, usd, bolojan, com} \\
& \ro{news.ro} & 328 & \ro{afp, anunță, declarat, relatează, twitter, anunțat} \\
& \ro{mediafax.ro} & 300 & \ro{potrivit, figaro, euronews, declarat, mediafax, aproximativ} \\
& \ro{g4media.ro} & 348 & \ro{transmite, mediafax, premiu, marele, ferrari, racing} \\
& \ro{adevarul.ro} & 481 & \ro{ar, tudoran, potrivit, update, însă, au} \\
& \ro{digi24.ro} & 400 & \ro{actualizare, declarat, digi, rusia, trump, afirmat} \\
& \ro{stirileprotv.ro} & 363 & \ro{grade, corespondent, horoscop, protv, știrile, temperaturile} \\
& \ro{hotnews.ro} & 422 & \ro{hotnews, reuters, medlife, declarat, trump, psd} \\
& \ro{spotmedia.ro} & 454 & \ro{fcsb, cfr, becali, roș, drone, ucraina} \\
& \ro{rador.ro} & 161 & \ro{radio, născut, ora, murit, rador, actualități} \\
& \ro{tvrinfo.ro} & 332 & \ro{tvr, actualizare, au, trump, iranului, președintele} \\
& \ro{edupedu.ro} & 707 & \ro{educației, învățământ, școlar, elevii, elevi, educație} \\
& \ro{biziday.ro} & 329 & \ro{hormuz, sua, update, trump, the, că} \\
& \ro{zf.ro} & 334 & \ro{mil, euro, lei, business, capital, piața} \\
& \ro{libertatea.ro} & 479 & \ro{cuprins, septembrie, libertatea, mureșan, antena, vedeta} \\
& \ro{romania.europalibera.org} & 797 & \ro{liberă, ianuarie, europa, spune, februarie, ucraina} \\
& \ro{agerpres.ro} & 420 & \ro{agerpres, www, marketing, ro, informațiile, editor} \\
& \ro{euronews.ro} & 214 & \ro{it, bosnia, ep, antreprenor, chef, herțegovina} \\
& \ro{context.ro} & 1\,514 & \ro{context, ro, sanador, tiktok, dgaspc, adaptare} \\
& \ro{recorder.ro} & 197 & \ro{recorder, franco, ciocan, teleorman, nicușor, dgaspc} \\
& \ro{pressone.ro} & 2\,002 & \ro{pressone, anca, herculane, arieș, pride, săcel} \\
\midrule
\multirow{10}{=}{\raggedright Listed} & \ro{comisarul.ro} & 534 & \ro{epstein, psd, subliniat, minutul, subliniază, deși} \\
& \ro{activenews.ro} & 460 & \ro{dumnezeu, si, hristos, sfântul, părintele, in} \\
& \ro{napocanews.ro} & 380 & \ro{cluj, napoca, și, culturale, editura, dumnezeu} \\
& \ro{flux24.ro} & 200 & \ro{mehedinți, citând, relatat, declarat, relatează, severin} \\
& \ro{secretele.com} & 1\,931 & \ro{am, mi, spus, era, mă, asta} \\
& \ro{criterii.ro} & 185 & \ro{argeș, vâlcea, pitești, polițiștii, municipiului, râmnicu} \\
& \ro{luju.ro} & 581 & \ro{art, alin, nr, justiție, justiției, penală} \\
& \ro{gandeste.org} & 674 & \ro{nu, democrația, china, așa, sua, se} \\
& \ro{lovendal.ro} & 374 & \ro{ozn, știință, pământului, antice, pământ, hr} \\
& \ro{curentul.info} & 391 & \ro{vol, verbal, anticorupție, direcția, anchete, inculpatul} \\
\bottomrule
\end{tabular}}
\label{tab:supplementary-outlets}
\end{table}

Supplementary Table~\ref{tab:supplementary-sites} groups the 70 entries of the 2017 list \citep{mediafax2017denecrezut} by their status in this study.
Of the 69 distinct sites, 15 small and mid-sized ones still published news in 2026: the 10 listed outlets of the analytic sample and five missed in the initial collection (\ro{recentnews.ro}, \ro{impactpress.ro}, \ro{ziaruldegarda.ro}, \ro{explozivnews24.ro} and \ro{grupul.ro}).
The five were collected afterwards, with the mass-audience stratum, and serve as a check (Supplementary Section~\ref{sec:supplementary-strata}).

\begin{table}[!htbp]
\setlength{\tabcolsep}{3pt}
\tbl{The 70 Sites of the 2017 List, Grouped by Their Status in This Study}
{\begin{tabular}{@{}>{\raggedright\arraybackslash}p{2.00cm}>{\raggedright\arraybackslash}p{4.92cm}>{\raggedright\arraybackslash}p{5.6cm}r@{}}
\toprule
Status & Reason & Sites & $n$ \\
\midrule
\multirow{17}{=}{\raggedright Collected for this study} & News sites of the analytic sample & \ro{activenews.ro}, \ro{lovendal.ro}, \ro{secretele.com}, \ro{napocanews.ro}, \ro{gandeste.org}, \ro{criterii.ro}, \ro{flux24.ro}, \ro{comisarul.ro}, \ro{luju.ro}, \ro{curentul.info} & 10 \\
\addlinespace[3pt]
& Non-news sites, excluded from the analytic sample (casino promotion, product descriptions, game guides) & \ro{cunoastelumea.ro}, \ro{obiectiv.info}, \ro{infopuls.ro} & 3 \\
\addlinespace[3pt]
& Mass-audience stratum: sites that publish at the scale of mainstream newsrooms, collected separately & \ro{rol.ro}, \ro{stiripesurse.ro}, \ro{romaniatv.net}, \ro{antena3.ro}, \ro{dcnews.ro} & 5 \\
\addlinespace[3pt]
& Subdomain of \ro{rol.ro}, counted with it & \ro{stiri.rol.ro} & 1 \\
\addlinespace[3pt]
& Live news sites missed in the initial collection, collected later as a check & \ro{recentnews.ro}, \ro{ziaruldegarda.ro}, \ro{impactpress.ro}, \ro{explozivnews24.ro}, \ro{grupul.ro} & 5 \\
\midrule
Not collected & Mass-audience site that blocked access & \ro{bzi.ro} & 1 \\
\midrule
\multirow{7}{=}{\raggedright Crawled, no articles} & Site loads but has published nothing in 2026 (checked against its sitemap or listings) & \ro{vremuritulburi.com}, \ro{cyd.ro}, \ro{ziaristionline.ro} & 3 \\
\addlinespace[3pt]
& Domain no longer loads or resolves & \ro{fluierul.ro}, \ro{nuv.ro}, \ro{stirinefiltrate.ro}, \ro{justitiarul.ro} & 4 \\
\addlinespace[3pt]
& Domain parked or for sale & \ro{efemeride.ro}, \ro{nasul.ro} & 2 \\
\midrule
\multirow{24}{=}{\raggedright Not crawled} & Domain name does not resolve & \ro{nedreptate.net}, \ro{nationalisti.ro}, \ro{social-media-romania.eu}, \ro{dailynewsro.com}, \ro{incorect.org}, \ro{stiriblana.pw}, \ro{us24.ro}, \ro{comunitatea.stampenet.com}, \ro{stirea.ru} & 9 \\
\addlinespace[3pt]
& Site does not load (suspended hosting, a bare server page, an unreachable origin server) & \ro{infoalert.ro}, \ro{caplimpede.ro}, \ro{stireazilei.com} & 3 \\
\addlinespace[3pt]
& Parked domain & \ro{expunere.com}, \ro{descrieri.ro}, \ro{soim.ro}, \ro{invectiva.ro}, \ro{rdo.ro} & 5 \\
\addlinespace[3pt]
& Blog with no post in 2026 (newest posts from 2016 to 2025; one moved to another domain) & \ro{searchnewsglobal.wordpress.com}, \ro{eufrosin.wordpress.com}, \ro{lupuldacicblogg.wordpress.com}, \ro{oliviasteer.ro} & 4 \\
\addlinespace[3pt]
& Not news: lifestyle, travel, trivia, marketing, advertorial or spam content, some of it inactive since 2022 to 2025 & \ro{yno.ro}, \ro{dzr.org.ro}, \ro{stiri-extreme.ro}, \ro{onlinereport.ro}, \ro{deretinut.net}, \ro{teinformam.ro}, \ro{perfectmedia.tv}, \ro{sokant.ro}, \ro{alternativenews.ro}, \ro{exclusiv24.ro} & 10 \\
\addlinespace[3pt]
& Not news: domain now used for something else (an empty WordPress install, a redirect to an English site, a Ukrainian-language outlet, gambling spam, an online shop) & \ro{aflasitu.ro}, \ro{ro.blastingnews.com}, \ro{reporteronline.net}, \ro{presalibera.net}, \ro{exclusivenews.ro} & 5 \\
\bottomrule
\end{tabular}}
\begin{tabnote}
\textit{Note.} Sites in the order of the published list \citep{mediafax2017denecrezut}, whose 70 entries are 69 distinct sites. Status checked in September and October 2026.
\end{tabnote}
\label{tab:supplementary-sites}
\end{table}

\section{Categories and Macro-Categories}
\label{sec:supplementary-categories}

Targets are labeled with one of 20 categories defined by what is being discussed, not by the type of target: The prime minister can be discussed under \cat{GUVERNARE} (an act of governing), \cat{POLITICA\_ALEGERI} (as a party leader) or \cat{FISCAL\_BUGET} (the content of a tax measure).
Each category has explicit exclusions pointing to its neighbors.
The categories are grouped deductively into macro-categories following the logic of the major topics of the Comparative Agendas Project \citep{baumgartner2019}: An issue is classified by policy area, not by actor (Supplementary Table~\ref{tab:supplementary-cats}).

\begin{table}[!htbp]
\tbl{Categories and What They Cover, by Macro-Category}
{\begin{tabular}{@{}>{\raggedright\arraybackslash}p{4.8cm}>{\raggedright\arraybackslash}p{7.8cm}@{}}
\toprule
Category & Covers \\
\midrule
\multicolumn{2}{@{}l}{Politics and governance} \\
\midrule
\cat{GUVERNARE} & government, ministries, presidency, local administration: decisions, performance \\
\cat{POLITICA\_ALEGERI} & parties, coalitions, campaigns, candidates, polls, elections \\
\cat{PARLAMENT\_LEGISLATIE} & Parliament, draft laws, votes, motions, constitutional review \\
\midrule
\multicolumn{2}{@{}l}{Justice and public order} \\
\midrule
\cat{JUSTITIE\_CORUPTIE} & courts, prosecutors, investigations, corruption \\
\cat{ORDINE\_PUBLICA} & crime, police, emergency services, accidents \\
\midrule
\multicolumn{2}{@{}l}{Economy, public finance, infrastructure} \\
\midrule
\cat{ECONOMIE} & growth, inflation, prices, private wages, companies, trade \\
\cat{FISCAL\_BUGET} & taxes, budget, deficit, public spending, pensions \\
\cat{ENERGIE\_MEDIU} & energy supply and prices, pollution, climate policy (and, after the split, weather) \\
\cat{INFRASTRUCTURA} & roads, railways, airports, public works, housing \\
\midrule
\multicolumn{2}{@{}l}{Geopolitics and security} \\
\midrule
\cat{RELATII\_EXTERNE\_UE} & EU institutions, United States, Republic of Moldova, diplomacy \\
\cat{APARARE\_SECURITATE} & army, NATO, defense, intelligence, airspace incidents \\
\cat{RUSIA\_UCRAINA} & Russia, the war in Ukraine, peace talks, sanctions, refugees \\
\midrule
\multicolumn{2}{@{}l}{Society and public services} \\
\midrule
\cat{SANATATE} & hospitals, doctors, medicines, epidemics, vaccination \\
\cat{EDUCATIE} & schools, universities, teachers, exams, curricula \\
\cat{SOCIETATE} & poverty, minorities, emigration, pensioners, protests \\
\midrule
\multicolumn{2}{@{}l}{Identity, sovereignty, values} \\
\midrule
\cat{SUVERANITATE\_IDENTITATE} & sovereignty claims, patriotism, history, diaspora, ``globalism'' \\
\cat{RELIGIE\_VALORI} & churches, family, gender, abortion, LGBT rights \\
\midrule
\multicolumn{2}{@{}l}{Information, media, science} \\
\midrule
\cat{MEDIA\_INFORMARE} & press, platforms, journalists, censorship claims, disinformation \\
\cat{STIINTA\_TEHNOLOGIE} & research, AI, telecommunications, digital public services \\
\midrule
\multicolumn{2}{@{}l}{Culture, sport, leisure (split from the residual category)} \\
\midrule
\cat{SPORT} & competitions, athletes, clubs, federations, motorsport \\
\cat{CULTURA\_ARTE} & literature, music, film, theater, museums, festivals, TV entertainment, folklore \\
\cat{ISTORIE\_PATRIMONIU} & history, archaeology, monuments, heritage \\
\cat{TURISM\_TIMP\_LIBER} & tourism, gastronomy, hobbies, gambling, outdoor recreation \\
\cat{VIATA\_PRIVATA\_CELEBRITATI} & celebrities, royal families, personal relationships \\
\cat{STIL\_DE\_VIATA\_CONSUM} & lifestyle, fashion, consumer goods \\
\bottomrule
\end{tabular}}
\label{tab:supplementary-cats}
\end{table}

The residual category \cat{ALTELE} (`other') held 10.5\% of the mentions.
When no category fitted, the prompt asked the model to choose the closest one or the residual and to propose a name for a better category.
For the analyses, the residual was split with these proposals: The 3\,328 names proposed at least five times were mapped to six new categories or, where a name clearly fitted one, to an existing category (e.g., weather to \cat{ENERGIE\_MEDIU}); generic names (experts, places, periods) were left to the next rules.
A residual mention took the category of its own proposed name; otherwise the category most often given by this first rule to the other residual mentions of the same target; otherwise the category most often given by the first rule to the residual mentions of the same article.
The four outcomes covered 81.4\%, 12.3\%, 3.8\% and 2.5\% of the residual mentions; the unresolved 10\,618 mentions (0.26\% of all) are left out of the analyses.

The six new categories form the eighth macro-category, culture, sport and leisure; the other seven are the substantive macro-categories, and the tonal comparisons leave out the eighth, whose mentions are mostly of athletes, artists and celebrities. 
The prompts and the model's labels are unchanged; the mapping is part of the released code (\texttt{config/other\_split.json}).

\begin{figure}[!htbp]
\centering
\includegraphics[width=0.75\textwidth]{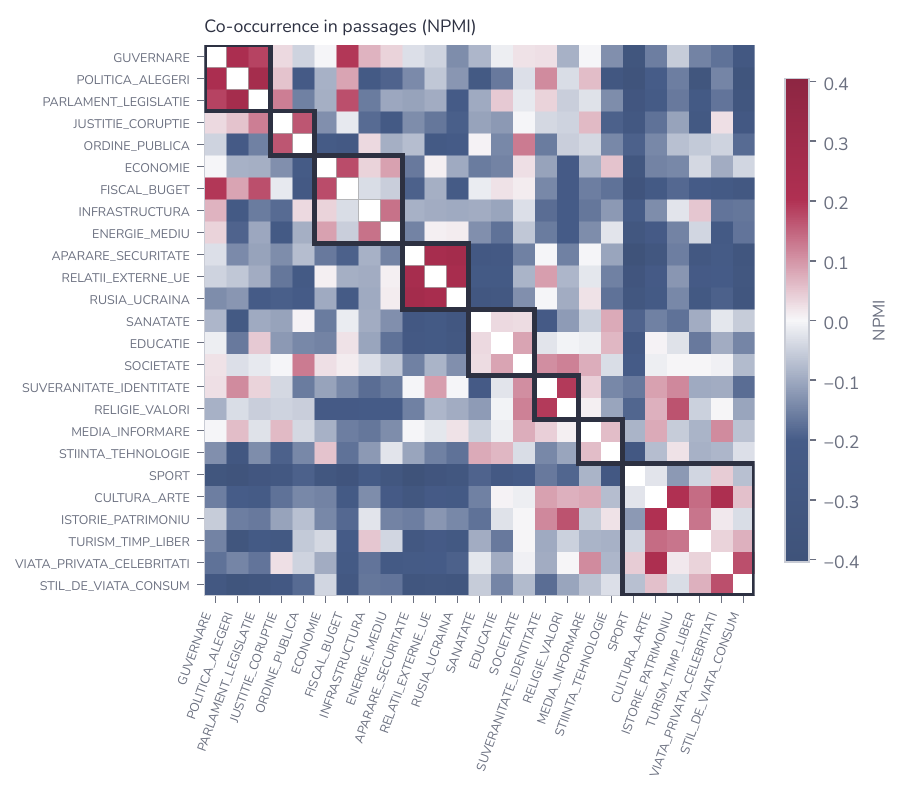}
\caption{Similarity of the 25 categories by co-occurrence in passages (NPMI), ordered and boxed by
macro-category.}\label{fig:supplementary-valid}
\end{figure}

The macro-categories were defined a priori, from the category definitions.
We compared them with the co-occurrence of the 25 categories in passages, measured as normalized pointwise mutual information \citep[NPMI;][]{bouma2009}.
The mean similarity of categories within a macro-category (0.094) exceeds their mean similarity across macro-categories ($-0.113$; permutation of the grouping that keeps the group sizes, $p < 0.001$), a statistic in the spirit of ANOSIM \citep{clarke1993}.
An average-linkage clustering of the co-occurrence matrix into eight groups agrees only in part with the macro-categories (adjusted Rand index 0.42, adjusted mutual information 0.53; Supplementary Figure~\ref{fig:supplementary-valid}).
The data group the three political categories with the economy and the budget, which suggests that economic policy is covered mostly as political news; justice and public order stay together; the three geopolitical categories stay together; infrastructure joins energy; health joins science and technology; and the two identity categories fall into a large cluster with education, society, media and history.
Four of the six categories split from the residual form their own cluster, and sport another.
Results for a macro-category are therefore results for a grouping of content that the data support only in part, which is why we also tested the topics of a data-driven topic model (Supplementary Section~\ref{sec:supplementary-themes}).

\begin{figure}[!htbp]
\centering
\includegraphics[width=\textwidth]{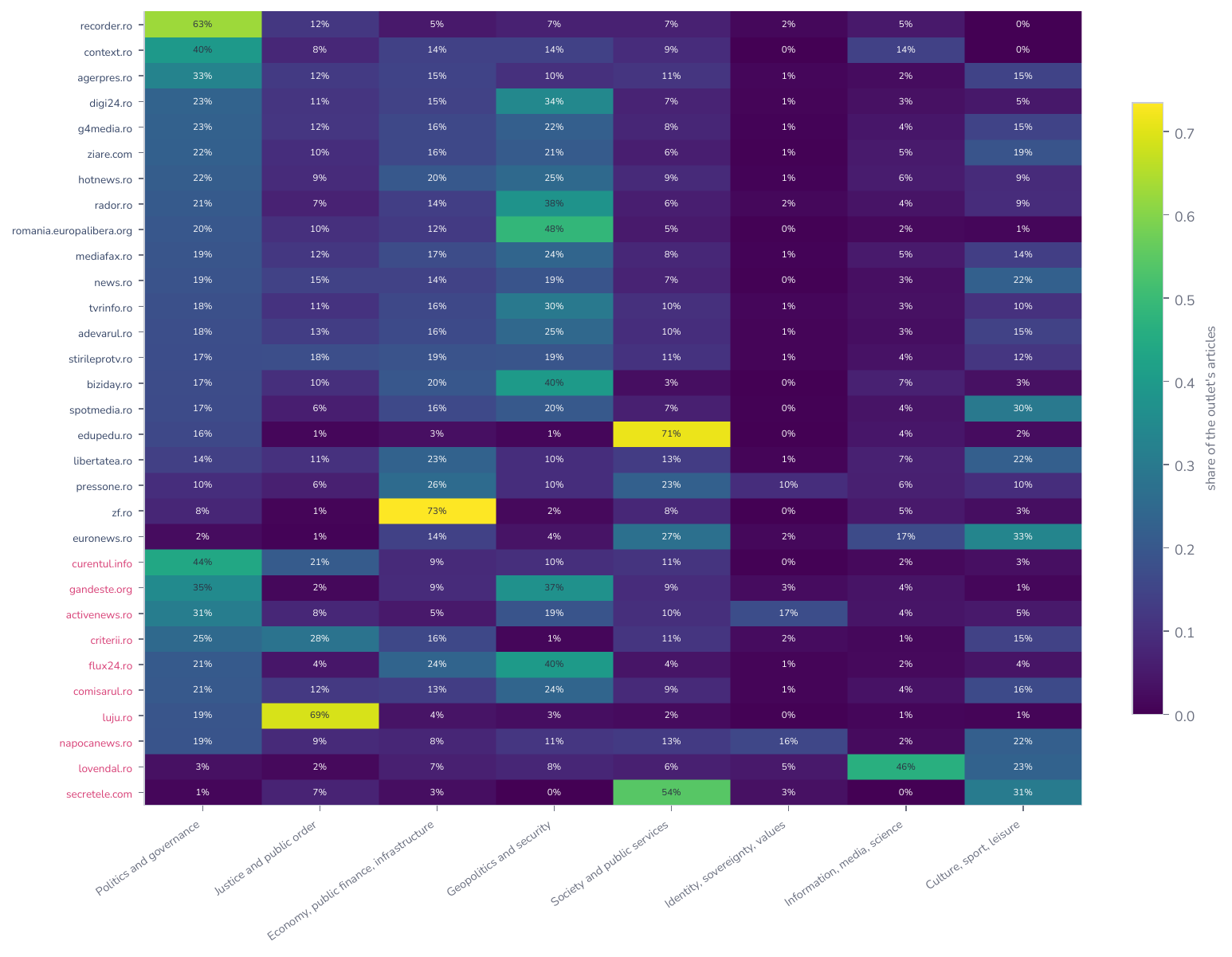}
\caption{Share of each outlet's articles per dominant macro-category (outlets with at least 10 articles).
Names in dark blue are established newsrooms and names in red are listed outlets; within each group, outlets are ordered by their share of politics and governance.}
\label{fig:supplementary-agenda}
\end{figure}

\emph{Outlet agendas.} Supplementary Figure~\ref{fig:supplementary-agenda} shows each outlet's agenda.
The excess of justice and public order among the articles of listed outlets comes from \ro{luju.ro}; the identity excess mostly from \ro{activenews.ro} and \ro{napocanews.ro}; and the high shares of information, media and science in \ro{lovendal.ro} and of society and public services in \ro{secretele.com} reflect their genres.
Established outlets with a specialized beat (\ro{zf.ro}, economy; \ro{edupedu.ro}, education) stand out in the same way.

\section{Content Measures}
\label{sec:supplementary-content}

\emph{Model and serving.} Gemma 4 31B \citep{gemma4} read every article, served with vLLM 0.31.0 \citep{kwon2023vllm} in bfloat16 precision on one NVIDIA H100 (80 GB) per job, with greedy decoding, a fixed seed, output constrained to JSON schemas with closed label lists, the model's reasoning mode switched off and at most 2\,048 output tokens per answer.
One principle governed every step: The model proposes, and the code verifies.

\emph{Passages.} The model received the numbered sentences of an article (long articles in windows of at most 1\,200 words) and returned passages, each with a quote copied from the article, its first and last sentence number, and whether it evaluates a target; the code rebuilt every passage from the original sentences around the quote, trimmed or extended it to 40--300 words, merged overlapping passages, and, when more than five remained for an article, kept five, preferring evaluative passages.
For a random 10\% of the articles, the model also annotated one passage of 40--300 words drawn at random from the text it had not selected (where the article left room for one; 17\,815 articles of the analytic sample), without being told that it was random.
In these articles, 87.0\% of the passages the model selected from established and 93.5\% of those from listed outlets were evaluative.
In the analytic sample, 2.4\% of the established and 3.9\% of the listed articles yielded no passage.

\emph{Targets.} Every target and opinion span had to occur in the passage (matching ignores case, diacritics and punctuation between words), and the stored span is always the passage's own text at its character offsets.
Unverifiable targets were dropped; as a consequence, targets that a passage evaluates without naming them cannot appear in the measures.

The polarity instructions condense the annotation guidelines: A target's own actions and their consequences express sentiment, whereas events that merely happen to a target are neutral; routine institutional work is neutral; in a concessive structure, polarity follows the clause after \ro{dar} or \ro{însă} (`but'); irony receives its intended polarity; hedged allegations keep their polarity; comparisons evaluate both sides; reported opinions count.

The model was given the passage and, as context only, the article's title with the outlet's name removed; it was not given the outlet's name or group, although outlet names can occur in the passage text.
The complete prompts and the audit of all outputs against the source texts are documented in the released code.

\emph{Second measuring model.} Qwen3.6 27B \citep{qwen36}, served in the same way, re-read the passages that Gemma had selected in up to 600 articles per outlet (15\,288 articles), and Table~\ref{tab:checks} of the article (Panel A) repeats the typical-outlet comparisons with the labels of each model on these articles; measured as log odds ratios, the tonal differences of the two models correlate at 0.87.

Supplementary Table~\ref{tab:supplementary-agree} shows how far the two models agree on the targets of the same passages.
Targets were matched within a passage by their normalized text, and all agreement measures were computed with \texttt{agreemint} \citep{mocanu2026agreemint}; the agreement on which targets a passage has is moderate (F1 0.59).
Agreement is nearly the same in the passages of established and of listed outlets, so the models' disagreements are not concentrated in either group.

\begin{table}[!htbp]
\setlength{\tabcolsep}{3.5pt}
\tbl{Agreement of the Two Measuring Models on the Same Passages}
{\begin{tabular}{@{}lrrrrrrr@{}}
\toprule
& & \multicolumn{2}{c}{Targets} & & & \multicolumn{2}{c}{Same} \\
\cmidrule(lr){3-4}\cmidrule(l){7-8}
Passages of & Passages & Gemma & Qwen & Unlabeled F1 & Labeled F1 & Category & Polarity \\
\midrule
All passages & 41\,253 & 173\,582 & 169\,675 & 0.592 & 0.379 & 0.764 & 0.816 \\
Established outlets & 26\,887 & 116\,499 & 113\,105 & 0.589 & 0.381 & 0.773 & 0.818 \\
Listed outlets & 14\,366 & 57\,083 & 56\,570 & 0.597 & 0.374 & 0.746 & 0.811 \\
\bottomrule
\end{tabular}}
\begin{tabnote}
\textit{Note.} The passages of the 15\,288 articles both models read.
Computed with \texttt{agreemint} (TASD scheme).
Targets: distinct targets per passage after collapsing spaces and folding case, punctuation and diacritics.
Unlabeled F1: agreement on which targets a passage has.
Labeled F1: agreement on (target, category, polarity) tuples.
Same category, same polarity: share of the targets found by both models that receive the same category, and the same polarity.
\end{tabnote}
\label{tab:supplementary-agree}
\end{table}

\emph{How much differential error the results can bear.} Errors that differ between the groups can create or erase a difference.
Supplementary Table~\ref{tab:supplementary-tipping} gives, for every comparison, the relative sensitivity $\lambda = \mathrm{sens}_B / \mathrm{sens}_A$ that would produce the whole typical-outlet difference (listed shares divided by $\lambda$ equal to the established mean).
Here $\mathrm{sens}_B$ and $\mathrm{sens}_A$ are the model's sensitivities in listed and in established outlets, so $\lambda$ says how much more (above 1) or less (below 1) often the model detects the outcome in listed than in established outlets.
For the comparisons significant before correction, the table also gives the $\lambda$ closest to 1 at which the primary test of the corrected shares is no longer significant at 0.05.
The exclamation marks of the style analysis are counted, not labeled by a model, and are not exposed to such error.

\begin{table}[!htbp]
\setlength{\tabcolsep}{3.5pt}
\tbl{Relative Sensitivity of the Measuring Model That Would Produce Each Difference}
{\begin{tabular}{@{}lrrrr@{}}
\toprule
&  &  & \multicolumn{2}{c}{Relative sensitivity $\lambda$} \\
\cmidrule(l){4-5}
Macro-category & Difference & $p$ & Whole difference & Not significant \\
\midrule
\multicolumn{5}{@{}l}{A. Share of articles} \\
\midrule
Politics and governance & 1.0 & 0.86 & 1.05 & -- \\
Justice and public order & 6.9 & 0.35 & 1.75 & -- \\
Economy, public finance, infrastructure & $-8.7$ & 0.005 & 0.53 & 0.840 \\
Geopolitics and security & $-4.8$ & 0.38 & 0.76 & -- \\
Society and public services & 0.3 & 0.97 & 1.02 & -- \\
Identity, sovereignty, values & 3.8 & 0.11 & 4.16 & -- \\
Information, media, science & 1.2 & 0.91 & 1.22 & -- \\
Culture, sport, leisure & 0.3 & 0.94 & 1.03 & -- \\
\midrule
\multicolumn{5}{@{}l}{B. Negative share of mentions} \\
\midrule
Politics and governance & 7.6 & 0.16 & 1.21 & -- \\
Justice and public order & 5.0 & 0.28 & 1.12 & -- \\
Economy, public finance, infrastructure & 6.1 & 0.24 & 1.15 & -- \\
Geopolitics and security & 5.0 & 0.18 & 1.16 & -- \\
Society and public services & 5.0 & 0.37 & 1.13 & -- \\
Identity, sovereignty, values & 1.1 & 0.85 & 1.03 & -- \\
Information, media, science & 11.9 & 0.016 & 1.42 & 1.085 \\
Culture, sport, leisure & 9.3 & 0.14 & 1.55 & -- \\
\bottomrule
\end{tabular}}
\begin{tabnote}
\textit{Note.} Difference and $p$-value: typical-outlet difference (percentage points) and primary test, with the exact $p$-values of Supplementary Table~\ref{tab:supplementary-primary} (the article's Table~\ref{tab:shares} gives them Holm-adjusted).
Whole difference: the $\lambda$ that produces it, $\bar{p}_B / \bar{p}_A$, the ratio of the groups' mean outlet shares; not significant: the $\lambda$ on a grid of 0.005 from 1 at which $p \ge 0.05$.
\end{tabnote}
\label{tab:supplementary-tipping}
\end{table}

For the tonal comparisons, the listed outlets' negativity would have to be overstated by 3\% (identity, sovereignty and values) to 55\% (culture, sport and leisure) to produce the whole difference.

\emph{Hand validation.} Supplementary Table~\ref{tab:supplementary-hv} reports the agreement of the annotators with each other and with the model, computed with \texttt{agreemint} \citep{mocanu2026agreemint}, the model's accuracy and recall, and the measures corrected for its errors \citep{egami2023dsl}, and Supplementary Table~\ref{tab:supplementary-hv-outlets} the accuracy and the recall by outlet; the note to Supplementary Table~\ref{tab:supplementary-hv} describes the sample.

\begin{table}[!htbp]
\setlength{\tabcolsep}{3pt}
\tbl{The Measuring Model Against Human Labels}
{\begin{tabular}{@{}>{\raggedright\arraybackslash}p{5.0cm}rrr@{}}
\toprule
& Established & Listed & All or difference \\
\midrule
Annotators, $\alpha$ category / polarity & & & 0.842 / 0.818 \\
Model vs.\ annotators, $\alpha$ category & 0.626 & 0.554 & 0.604 \\
Model vs.\ annotators, $\alpha$ polarity & 0.594 & 0.551 & 0.580 \\
Category accuracy & 0.649 & 0.577 & $-0.072$ [$-0.139$, $-0.005$] \\
Macro-category accuracy & 0.758 & 0.657 & $-0.102$ [$-0.165$, $-0.038$] \\
Polarity accuracy & 0.730 & 0.700 & $-0.030$ [$-0.093$, 0.031] \\
Category / polarity accuracy, weighted & 0.634 / 0.740 & 0.567 / 0.726 & \\
Targets per passage, annotators / model & 4.41 / 4.13 & 3.80 / 3.38 & 4.19 / 3.86 \\
Recall (random passages) & 0.628 & 0.571 & $-0.057$ [$-0.117$, 0.003] \\
Precision (random passages) & 0.683 & 0.658 & $-0.026$ \\
Economy targets found as economy & 0.482 & 0.304 & ratio 0.63 [0.34, 1.05] \\
Negative share, model / corrected & 0.323 / 0.363 & 0.401 / 0.380 & \\
Corrected negative share, 95\% interval & [0.315, 0.412] & [0.309, 0.451] & \\
Overall negativity, typical-outlet difference & & & 6.4 $\rightarrow$ 3.8 points, $p = 0.61$ \\
\bottomrule
\end{tabular}}
\begin{tabnote}
\textit{Note.} 929 labeled mentions (281 by both annotators; 30 per outlet, 29 for \ro{euronews.ro}, 10 of each polarity that the model gave) and 280 random passages (10 per outlet; 9 for \ro{context.ro} and \ro{zf.ro}, 5 each for \ro{euronews.ro} and \ro{pressone.ro}, 2 for \ro{agerpres.ro}, none for \ro{recorder.ro}).
$\alpha$: nominal Krippendorff's $\alpha$.
Macro-category accuracy: the categories of the model and of the annotators fall in the same macro-category (Supplementary Table~\ref{tab:supplementary-cats}).
Weighted: each labeled mention weighted by the mentions it represents, a tenth of its outlet's mentions of that polarity.
Targets per passage: in the random passages.
Recall: share of the annotators' targets that the model proposed; precision: share of the model's distinct targets that the annotators marked; targets matched with \texttt{agreemint} when one contains the other as whole words, after folding case, punctuation and diacritics.
Differences: listed minus established, with 95\% intervals; the interval of the ratio comes from 2\,000 resamples of passages within groups.
Corrected: the prediction-powered negative share of each group and, for the typical-outlet difference, each outlet's share corrected by its labeled mentions.
\end{tabnote}
\label{tab:supplementary-hv}
\end{table}

\begin{table}[!htbp]
\footnotesize\setlength{\tabcolsep}{4pt}
\tbl{The Measuring Model Against Human Labels, by Outlet}
{\begin{tabular}{@{}lrrrrrrr@{}}
\toprule
& \multicolumn{2}{c}{Accuracy} & \multicolumn{5}{c}{Random passages} \\
\cmidrule(lr){2-3}\cmidrule(l){4-8}
&  &  &  & \multicolumn{2}{c}{Targets} &  & \\
\cmidrule(lr){5-6}
Outlet & Category & Polarity & Passages & Annotators & Model & Recall & Precision \\
\midrule
\multicolumn{8}{@{}l}{Established outlets} \\
\midrule
\ro{ziare.com} & 0.80 & 0.77 & 10 & 58 & 47 & 0.52 & 0.64 \\
\ro{news.ro} & 0.61 & 0.73 & 10 & 37 & 43 & 0.81 & 0.70 \\
\ro{mediafax.ro} & 0.65 & 0.63 & 10 & 33 & 36 & 0.73 & 0.67 \\
\ro{g4media.ro} & 0.65 & 0.77 & 10 & 36 & 41 & 0.78 & 0.72 \\
\ro{adevarul.ro} & 0.58 & 0.68 & 10 & 41 & 42 & 0.61 & 0.62 \\
\ro{digi24.ro} & 0.51 & 0.77 & 10 & 52 & 55 & 0.79 & 0.80 \\
\ro{stirileprotv.ro} & 0.57 & 0.78 & 10 & 38 & 28 & 0.55 & 0.75 \\
\ro{hotnews.ro} & 0.55 & 0.75 & 10 & 34 & 34 & 0.59 & 0.61 \\
\ro{spotmedia.ro} & 0.74 & 0.80 & 10 & 55 & 45 & 0.47 & 0.58 \\
\ro{rador.ro} & 0.47 & 0.69 & 10 & 48 & 39 & 0.67 & 0.84 \\
\ro{tvrinfo.ro} & 0.60 & 0.78 & 10 & 39 & 35 & 0.56 & 0.63 \\
\ro{edupedu.ro} & 0.73 & 0.90 & 10 & 37 & 29 & 0.57 & 0.78 \\
\ro{biziday.ro} & 0.73 & 0.76 & 10 & 54 & 58 & 0.61 & 0.57 \\
\ro{zf.ro} & 0.70 & 0.70 & 9 & 39 & 42 & 0.77 & 0.71 \\
\ro{libertatea.ro} & 0.69 & 0.73 & 10 & 34 & 42 & 0.71 & 0.60 \\
\ro{romania.europalibera.org} & 0.64 & 0.79 & 10 & 52 & 44 & 0.56 & 0.67 \\
\ro{agerpres.ro} & 0.57 & 0.78 & 2 & 9 & 9 & 0.78 & 0.78 \\
\ro{euronews.ro} & 0.72 & 0.63 & 5 & 40 & 16 & 0.39 & 0.94 \\
\ro{context.ro} & 0.44 & 0.67 & 9 & 44 & 42 & 0.66 & 0.71 \\
\ro{recorder.ro} & 0.71 & 0.71 & -- & -- & -- & -- & -- \\
\ro{pressone.ro} & 0.81 & 0.66 & 5 & 14 & 17 & 0.71 & 0.59 \\
\midrule
\multicolumn{8}{@{}l}{Listed outlets} \\
\midrule
\ro{comisarul.ro} & 0.59 & 0.72 & 10 & 52 & 46 & 0.63 & 0.75 \\
\ro{activenews.ro} & 0.52 & 0.73 & 10 & 42 & 33 & 0.52 & 0.67 \\
\ro{napocanews.ro} & 0.63 & 0.76 & 10 & 32 & 39 & 0.75 & 0.63 \\
\ro{flux24.ro} & 0.42 & 0.75 & 10 & 46 & 57 & 0.72 & 0.58 \\
\ro{secretele.com} & 0.48 & 0.65 & 10 & 31 & 12 & 0.26 & 0.80 \\
\ro{criterii.ro} & 0.78 & 0.70 & 10 & 43 & 27 & 0.30 & 0.48 \\
\ro{luju.ro} & 0.75 & 0.73 & 10 & 37 & 31 & 0.70 & 0.84 \\
\ro{gandeste.org} & 0.55 & 0.75 & 10 & 37 & 40 & 0.73 & 0.69 \\
\ro{lovendal.ro} & 0.47 & 0.65 & 10 & 33 & 23 & 0.39 & 0.62 \\
\ro{curentul.info} & 0.56 & 0.76 & 10 & 27 & 30 & 0.67 & 0.60 \\
\bottomrule
\end{tabular}}
\begin{tabnote}
\textit{Note.} Accuracy: over the labeled mentions of the outlet (30; 29 for \ro{euronews.ro}), each weighted by the mentions it represents (a tenth of the outlet's mentions of that polarity).
Random passages: passages annotated without the model's output, the targets that the annotators marked and that the model proposed in them, the share of the annotators' targets that the model proposed (recall) and the share of the model's distinct targets that the annotators marked (precision), matched with \texttt{agreemint} as in Supplementary Table~\ref{tab:supplementary-hv}.
\ro{recorder.ro} has no random passages.
With 30 mentions and at most 10 passages per outlet, every value is imprecise (for an accuracy near 0.65, a 95\% interval of at least $\pm 0.17$).
\end{tabnote}
\label{tab:supplementary-hv-outlets}
\end{table}

In the 280 random passages, the model proposed fewer targets than the annotators in 15 outlets, most clearly in \ro{secretele.com} (12 against 31, a recall of 0.26). 
The gap between the groups in macro-category accuracy lies mostly in culture, sport and leisure: The model's macro-category agrees with the annotators' for 77.4\% and 73.9\% of the targets that they placed in the seven substantive macro-categories, in established and listed outlets, and for 64.0\% and 45.6\% of the 75 and 79 targets that they placed in culture, sport and leisure; of the mentions to which the model gave a substantive macro-category, the annotators confirmed 74.1\% and 61.7\%.

Of the 260 polarity disagreements, 120 are targets to which the model gave a polarity and the annotators none, 106 the reverse and 34 opposite polarities.
The relative sensitivity for economy targets rests on 139 such targets in 48 passages of 16 established outlets and on 56 in 18 passages of seven listed outlets; the model found 69.1\% and 53.6\% of them and labeled 69.8\% and 56.7\% of those it found as economy.

\emph{Passage selection.} Panel B of Table~\ref{tab:checks} of the article compares negativity in the random control passages with negativity in the passages that the model selected from the same articles.
An article's macro-category comes from the mentions in the passages the model selected because they evaluate an actor, so topics are measured through evaluative content too.
Supplementary Table~\ref{tab:supplementary-sel-topics} compares, in the articles whose random control passage has mentions, the macro-category of that passage with the macro-category of the selected passages.
The typical-outlet differences, in the 17 established and 10 listed outlets with at least 10 such articles, are nearly the same by both measurements.

\begin{table}[!htbp]
\setlength{\tabcolsep}{3pt}
\tbl{Macro-Categories of Random and of Selected Passages of the Same Articles}
{\begin{tabular}{@{}>{\raggedright\arraybackslash}p{3.16cm}rrrrrrr@{}}
\toprule
& & & Outlet & \multicolumn{2}{c}{Selected passages} & \multicolumn{2}{c}{Random passages} \\
\cmidrule(lr){5-6}\cmidrule(l){7-8}
Macro-category & Articles & Agreement & correlation & Difference & \ph & Difference & \ph \\
\midrule
Politics and governance & 3\,401 & 0.63 & 0.93 & 4.3 & 1.00 & 2.2 & 1.00 \\
Justice and public order & 2\,006 & 0.67 & 0.99 & 6.1 & 1.00 & 5.8 & 1.00 \\
Economy, public finance, infrastructure & 3\,630 & 0.73 & 0.99 & $-11.8$ & 0.037 & $-11.3$ & 0.042 \\
Geopolitics and security & 3\,967 & 0.78 & 0.97 & $-7.6$ & 0.93 & $-8.9$ & 0.27 \\
Society and public services & 2\,207 & 0.67 & 0.97 & 1.4 & 1.00 & 3.3 & 1.00 \\
Identity, sovereignty, values & 395 & 0.64 & 0.96 & 5.8 & 0.041 & 6.0 & 0.057 \\
Information, media, science & 1\,061 & 0.69 & 0.98 & 0.6 & 1.00 & 1.3 & 1.00 \\
Culture, sport, leisure & 3\,135 & 0.89 & 0.97 & 1.1 & 1.00 & 1.6 & 1.00 \\
\bottomrule
\end{tabular}}
\begin{tabnote}
\textit{Note.} Articles: articles in which either measurement gives the macro-category.
Agreement: share of the articles whose selected passages give the macro-category in which the random passage gives it too.
Outlet correlation: correlation over outlets of the two shares.
Difference: typical-outlet difference in percentage points, studentized permutation test, Holm over the eight macro-categories; outlets with at least 10 such articles.
\end{tabnote}
\label{tab:supplementary-sel-topics}
\end{table}

\section{Empirical Calibration}
\label{sec:supplementary-calibration}

\emph{Simulation.} For each comparison, let $n_i$ be the observed number of articles (article shares) or mentions (negative shares) of outlet $i$ and $\hat{p}_i$ its observed share.
Each group's mean $\mu_g$ is the mean of its outlet shares, and its between-outlet variance $\sigma^2_g$ is estimated by Equation~\eqref{eq:sigma_hat} of the article.
A dataset draws each outlet's true share from a beta distribution with mean $\mu_g$ and the concentration $\phi_g$ of Equation~\eqref{eq:supplementary-phi}, which gives that distribution the variance $\sigma^2_g$, and its count from a binomial distribution with the observed $n_i$.
\begin{equation}
\phi_g = \frac{\mu_g (1 - \mu_g)}{\sigma^2_g} - 1
\label{eq:supplementary-phi}
\end{equation}
Under the null hypothesis ($\Delta = 0$), both groups have the mean of all outlet shares and keep their own concentration (their intraclass correlation).
In none of the 16 comparisons is $\hat{\sigma}^2_g$ zero or negative.
For each of 2\,000 null datasets, every test was run with 999 permutations or bootstrap draws, and its rejection rate at $\alpha = 0.05$ estimates its Type I error rate (Monte Carlo standard error about 0.005).
A test is counted as rejecting when $p < \alpha$.
Because a $p$-value from $R$ permutations or bootstrap draws moves in steps of $1/(R + 1)$, the level of such a test is $\alpha - 1/(R + 1)$, i.e., 0.049 at $\alpha = 0.05$ and 0.004 at $\alpha = 0.005$ with 999 draws.
The calibrated $p$-value of the primary test is $(1 + k)/(R + 1)$, with $k$ the number of the $R = 2\,000$ null datasets whose $p$-value is at most the observed one.

\emph{Tests.} Plain permutation: the unstandardized difference with group labels permuted across outlets.
Studentized: the Welch $t$ statistic of the typical-outlet difference, or the cluster-robust $t$ statistic of the pooled difference, permuted.
CR2: weighted least squares of outlet shares on a group indicator (weights $n_i$ for the pooled and 1 for the typical-outlet difference) with the bias-reduced cluster-robust variance, a working variance for each group and Satterthwaite degrees of freedom \citep{bell2002,pustejovsky2018}.
Wild bootstrap: the wild cluster bootstrap-$t$ of the pooled difference with Webb weights \citep{cameron2008,mackinnon2017,webb2023}.
Beta-binomial: the likelihood-ratio test of equal means in a beta-binomial model with a concentration of its own for each group (fitted by maximum likelihood; Supplementary Section~\ref{sec:supplementary-robustness}).
Mann-Whitney: the rank test of the outlet shares.

\emph{Alternative designs.} Supplementary Table~\ref{tab:supplementary-designs} repeats the simulation of the primary test and of the plain permutation test of the pooled difference with the raw between-outlet variance held fixed instead of the concentration (\emph{variance}), with both groups at the established or at the listed group's mean (\emph{at E}, \emph{at L}), and with the listed group's between-outlet variance doubled (\emph{dispersed}), because its estimate from ten outlets is noisy.
The primary test rejects between 2.5\% and 7.5\% of the null datasets in 12 or 13 of the 16 comparisons under the first three alternative designs and in 9 when the listed group's variance is doubled; the plain permutation test of the pooled difference does so in 5 to 6 comparisons under the first three and in 2 under the last.

\begin{table}[!htbp]
\setlength{\tabcolsep}{3.5pt}
\tbl{Rejection Rates Under Alternative Null Designs}
{\begin{tabular}{@{}>{\raggedright\arraybackslash}p{4.4cm}rrrrrr@{}}
\toprule
& \multicolumn{4}{c}{Primary test} & \multicolumn{2}{c}{Plain permutation} \\
& \multicolumn{4}{c}{(typical outlet, studentized)} & \multicolumn{2}{c}{(pooled)} \\
\cmidrule(lr){2-5}\cmidrule(l){6-7}
Macro-category & Variance & At E & At L & Dispersed & Variance & Dispersed \\
\midrule
\multicolumn{7}{@{}l}{A. Share of articles} \\
\midrule
Politics and governance & 0.055 & 0.049 & 0.061 & 0.069 & 0.059 & 0.108 \\
Justice and public order & 0.157 & 0.168 & 0.107 & 0.218 & 0.543 & 0.606 \\
Economy, public finance, infrastructure & 0.049 & 0.038 & 0.037 & 0.044 & 0.027 & 0.046 \\
Geopolitics and security & 0.056 & 0.054 & 0.056 & 0.087 & 0.068 & 0.153 \\
Society and public services & 0.042 & 0.048 & 0.051 & 0.098 & 0.080 & 0.107 \\
Identity, sovereignty, values & 0.249 & 0.184 & 0.085 & 0.219 & 0.409 & 0.232 \\
Information, media, science & 0.234 & 0.218 & 0.212 & 0.370 & 0.468 & 0.612 \\
Culture, sport, leisure & 0.062 & 0.054 & 0.055 & 0.090 & 0.078 & 0.122 \\
\midrule
\multicolumn{7}{@{}l}{B. Negative share of mentions} \\
\midrule
Politics and governance & 0.048 & 0.051 & 0.046 & 0.048 & 0.031 & 0.071 \\
Justice and public order & 0.063 & 0.053 & 0.057 & 0.071 & 0.121 & 0.225 \\
Economy, public finance, infrastructure & 0.052 & 0.052 & 0.049 & 0.063 & 0.100 & 0.183 \\
Geopolitics and security & 0.052 & 0.052 & 0.043 & 0.052 & 0.090 & 0.172 \\
Society and public services & 0.056 & 0.050 & 0.048 & 0.065 & 0.111 & 0.206 \\
Identity, sovereignty, values & 0.044 & 0.047 & 0.037 & 0.052 & 0.061 & 0.130 \\
Information, media, science & 0.053 & 0.061 & 0.049 & 0.063 & 0.184 & 0.263 \\
Culture, sport, leisure & 0.074 & 0.078 & 0.069 & 0.106 & 0.410 & 0.496 \\
\bottomrule
\end{tabular}}
\begin{tabnote}
\textit{Note.} Share of 2\,000 null datasets per design in which the test rejects at $\alpha = 0.05$; the rates under the main design are in Supplementary Table~\ref{tab:supplementary-cal}. 
Variance: the raw between-outlet variance held fixed. 
At E, at L: both groups at the established or the listed group's mean. 
Dispersed: the listed group's between-outlet variance doubled.
\end{tabnote}
\label{tab:supplementary-designs}
\end{table}

\emph{Smaller significance levels.} Holm's correction decides at about $\alpha/8$ within a family of eight comparisons.
Supplementary Table~\ref{tab:supplementary-cal-tails} gives the rejection rates at $\alpha = 0.01$ and 0.005.
At 0.005, the primary test rejects at most 0.65\% of true nulls in 11 of the 16 comparisons (0.25\% for the share of economy articles); the exceptions are the three skewed comparisons (6.9\%, 4.0\% and 13.4\% for the shares of articles about justice, identity and information), the share of articles about geopolitics (0.80\%), and negativity about culture and sport (1.85\%).
The beta-binomial test, whose model generates these data, rejects 0.50\% to 1.35\%.

\begin{table}[!htbp]
\setlength{\tabcolsep}{4pt}
\tbl{Rejection Rates Under the Null at Smaller Significance Levels}
{\begin{tabular}{@{}>{\raggedright\arraybackslash}p{2.00cm}>{\raggedright\arraybackslash}p{4.4cm}rrrrrr@{}}
\toprule
&  & \multicolumn{2}{c}{Primary test} & \multicolumn{2}{c}{Welch (CR2)} & \multicolumn{2}{c}{Beta-binomial} \\
\cmidrule(lr){3-4}\cmidrule(lr){5-6}\cmidrule(l){7-8}
Measure & Macro-category & 0.01 & 0.005 & 0.01 & 0.005 & 0.01 & 0.005 \\
\midrule
\multirow{9}{=}{\raggedright Share of articles} & Politics and governance & 0.012 & 0.005 & 0.014 & 0.008 & 0.019 & 0.013 \\
& Justice and public order & 0.082 & 0.069 & 0.080 & 0.070 & 0.014 & 0.007 \\
& Economy, public finance, infrastructure & 0.005 & 0.003 & 0.009 & 0.005 & 0.009 & 0.006 \\
& Geopolitics and security & 0.013 & 0.008 & 0.020 & 0.011 & 0.019 & 0.014 \\
& Society and public services & 0.010 & 0.007 & 0.014 & 0.009 & 0.013 & 0.007 \\
& Identity, sovereignty, values & 0.059 & 0.040 & 0.066 & 0.051 & 0.012 & 0.008 \\
& Information, media, science & 0.156 & 0.134 & 0.159 & 0.147 & 0.011 & 0.005 \\
& Culture, sport, leisure & 0.014 & 0.007 & 0.018 & 0.010 & 0.018 & 0.010 \\
\midrule
\multirow{9}{=}{\raggedright Negative share of mentions} & Politics and governance & 0.007 & 0.004 & 0.010 & 0.006 & 0.012 & 0.010 \\
& Justice and public order & 0.014 & 0.005 & 0.013 & 0.005 & 0.017 & 0.009 \\
& Economy, public finance, infrastructure & 0.008 & 0.005 & 0.009 & 0.005 & 0.012 & 0.006 \\
& Geopolitics and security & 0.008 & 0.006 & 0.009 & 0.005 & 0.015 & 0.009 \\
& Society and public services & 0.009 & 0.005 & 0.010 & 0.004 & 0.011 & 0.005 \\
& Identity, sovereignty, values & 0.009 & 0.005 & 0.012 & 0.008 & 0.014 & 0.008 \\
& Information, media, science & 0.011 & 0.007 & 0.013 & 0.007 & 0.018 & 0.009 \\
& Culture, sport, leisure & 0.027 & 0.019 & 0.029 & 0.020 & 0.017 & 0.010 \\
\bottomrule
\end{tabular}}
\begin{tabnote}
\textit{Note.} Share of the 2\,000 null datasets of Supplementary Table~\ref{tab:supplementary-cal} in which each test rejects at $\alpha = 0.01$ and 0.005 (the rates at 0.05 are in that table). 
Holm's correction over eight macro-categories asks for $p < 0.00625$ of the smallest $p$-value of a family.
\end{tabnote}
\label{tab:supplementary-cal-tails}
\end{table}

\emph{Minimum detectable effects.} The minimum detectable effects of Supplementary Table~\ref{tab:supplementary-cal} come from data simulated in the same framework under the alternative hypothesis, with the listed group's mean shifted as described in the article (Section~\ref{sec:inference}). 
Because each group keeps its concentration, a shift toward a share of one half increases the listed group's variance, so the two directions can differ by several points.
A difference concentrated in a few outlets can be larger and still go undetected.

\begin{table}[!htbp]
\setlength{\tabcolsep}{2.5pt}
\tbl{Rejection Rates Under the Null Hypothesis, Calibrated $p$-values and Minimum Detectable Effects}
{\begin{tabular}{@{}>{\raggedright\arraybackslash}p{2.51cm}rrrrrrrrrrrr@{}}
\toprule
& \multicolumn{4}{c}{Pooled difference} & \multicolumn{4}{c}{Typical outlet} &  & \multicolumn{3}{c}{Primary test} \\
\cmidrule(lr){2-5}\cmidrule(lr){6-9}\cmidrule(l){11-13}
Macro-category & Perm. & Stud. & CR2 & Wild & Perm. & Stud. & CR2 & BB & M-W & $p$ & $p_{\mathrm{cal}}$ & MDE \\
\midrule
\multicolumn{13}{@{}l}{A. Share of articles} \\
\midrule
Politics and governance & 0.071 & 0.037 & 0.068 & 0.052 & 0.056 & 0.052 & 0.055 & 0.067 & 0.055 & 0.86 & 0.87 & 16 \\
Justice and public order & 0.452 & 0.165 & 0.175 & 0.135 & 0.221 & 0.149 & 0.142 & 0.065 & 0.403 & 0.34 & 0.34 & 25 \\
Economy, public finance, infrastructure & 0.028 & 0.028 & 0.053 & 0.038 & 0.023 & 0.036 & 0.041 & 0.051 & 0.046 & 0.004 & 0.003 & 13 \\
Geopolitics and security & 0.082 & 0.035 & 0.065 & 0.046 & 0.072 & 0.060 & 0.064 & 0.066 & 0.072 & 0.39 & 0.38 & 22 \\
Society and public services & 0.059 & 0.021 & 0.044 & 0.026 & 0.047 & 0.049 & 0.057 & 0.056 & 0.042 & 0.97 & 0.97 & 21 \\
Identity, sovereignty, values & 0.150 & 0.084 & 0.129 & 0.096 & 0.122 & 0.125 & 0.132 & 0.056 & 0.234 & 0.098 & 0.17 & 6 \\
Information, media, science & 0.438 & 0.242 & 0.267 & 0.220 & 0.275 & 0.219 & 0.217 & 0.067 & 0.628 & 0.91 & 0.87 & 20 \\
Culture, sport, leisure & 0.073 & 0.032 & 0.059 & 0.041 & 0.063 & 0.060 & 0.065 & 0.074 & 0.059 & 0.94 & 0.94 & 14 \\
\midrule
\multicolumn{13}{@{}l}{B. Negative share of mentions} \\
\midrule
Politics and governance & 0.041 & 0.037 & 0.065 & 0.034 & 0.027 & 0.050 & 0.053 & 0.075 & 0.039 & 0.16 & 0.16 & 15 \\
Justice and public order & 0.111 & 0.044 & 0.062 & 0.038 & 0.078 & 0.055 & 0.052 & 0.067 & 0.061 & 0.28 & 0.28 & 14 \\
Economy, public finance, infrastructure & 0.104 & 0.047 & 0.072 & 0.033 & 0.057 & 0.047 & 0.048 & 0.063 & 0.049 & 0.25 & 0.26 & 16 \\
Geopolitics and security & 0.089 & 0.046 & 0.071 & 0.029 & 0.052 & 0.046 & 0.047 & 0.065 & 0.044 & 0.18 & 0.17 & 11 \\
Society and public services & 0.097 & 0.047 & 0.063 & 0.048 & 0.064 & 0.045 & 0.046 & 0.057 & 0.060 & 0.37 & 0.39 & 17 \\
Identity, sovereignty, values & 0.057 & 0.082 & 0.084 & 0.069 & 0.056 & 0.049 & 0.051 & 0.065 & 0.048 & 0.85 & 0.85 & 19 \\
Information, media, science & 0.158 & 0.065 & 0.076 & 0.037 & 0.087 & 0.056 & 0.053 & 0.069 & 0.075 & 0.016 & 0.020 & 15 \\
Culture, sport, leisure & 0.340 & 0.107 & 0.096 & 0.068 & 0.152 & 0.079 & 0.075 & 0.068 & 0.140 & 0.15 & 0.19 & 17 \\
\bottomrule
\end{tabular}}
\begin{tabnote}
\textit{Note.} Share of 2\,000 simulated null datasets in which each test rejects at $\alpha = 0.05$.
Perm.: plain permutation test; Stud.: studentized permutation test (the typical-outlet version is the primary test); CR2: cluster-robust test with small-sample correction (for the typical outlet, the Welch test); Wild: wild cluster bootstrap-$t$; BB: likelihood-ratio test of the beta-binomial model with a dispersion for each group; M-W: Mann-Whitney test of outlet shares.
$p$: the primary test on the observed data, with 999 permutations as inside the simulation (the article's tables give the exact $p$-value, so the two can differ in the second or third decimal: for the economy topic, 0.004 here and 0.005 there); $p_{\mathrm{cal}}$: calibrated $p$-value.
MDE: minimum detectable typical-outlet difference in percentage points (80\% power).
\end{tabnote}
\label{tab:supplementary-cal}
\end{table}

\emph{The differences that survive all 70 primary tests.} The check of Supplementary Table~\ref{tab:supplementary-cal} covers the 16 comparisons of topics and tone, so we repeated it for the three topics of the BERTopic-style model that differ after correction (with the outlets' article counts as $n_i$), two of which, air travel and artificial intelligence, also survive correction across all 70 primary tests.
Under the main design, the primary test rejects 7.7\% of true nulls at $\alpha = 0.05$ for air travel (slightly above Bradley's bound), 3.9\% for artificial intelligence and 4.1\% for heat waves (1.55\%, 0.25\% and 0.15\% at $\alpha = 0.005$), and 5.6\% to 7.3\%, 3.4\% to 4.5\% and 3.8\% to 6.8\% at $\alpha = 0.05$ under the four alternative designs (2\,000 datasets each).
Because 999 permutations cannot resolve a $p$-value below 0.001, the calibrated $p$-value evaluates the observed studentized statistic ($t = -5.03$, $-3.16$ and $-4.20$) against its distribution in 200\,000 null datasets, which gives 0.00015 for air travel and 0.0003 for heat waves, below the first Holm threshold across 70 tests (0.0007), and 0.0033 for artificial intelligence, which with it does not survive correction across all 70.
Because the primary test rejects more than 7.5\% of true nulls for air travel, the rule of the article also requires the beta-binomial test evaluated against its parametric bootstrap, which gives $p = 0.043$ (9\,999 bootstrap datasets), above Holm's thresholds within the 30 topics (0.0017) and across all 70 tests, so the difference in air travel is not supported.
With the same test, $p = 0.035$ for heat waves and 0.058 for artificial intelligence, whose checks do not flag the primary test.

Exclamation marks are a rate per outlet, not a share, so outlet means were simulated directly, with both groups at the mean of all outlets: by resampling each group's centered outlet means (rescaled by $\sqrt{m_g/(m_g-1)}$), from log-normal and gamma distributions with each group's variance held fixed, and from a log-normal distribution with each group's coefficient of variation held fixed.
The listed outlets' variance is 19 times that of the established ones, but their coefficient of variation is the same (0.70 vs.\ 0.70), which is what the last design keeps; under the null, with both groups at the same mean, this design makes them almost equally dispersed (a variance ratio of 0.99). 
Under it, the primary test rejects 5.0\% of true nulls at $\alpha = 0.05$ and 0.30\% at $\alpha = 0.005$, and the calibrated $p$-value, computed in the same way, is 0.0021.
With the variances held fixed, it rejects 16.4\% (log-normal) and 14.5\% (gamma), and the calibrated $p$-values are 0.071 and 0.064; resampling the centered outlet means gives 8.5\% and a calibrated $p$-value of 0.022.
The numbers are written to the file \texttt{results/calibration/survivors.csv} of the replication code.

\section{Simulation Study}
\label{sec:supplementary-simstudy}

\emph{Designs.} Each simulated dataset has $m_A$ established and $m_B$ listed outlets: $5$ and $5$, $10$ and $10$, $21$ and $10$ (the analytic sample), or $42$ and $20$.
An outlet's volume $n_i$ is given by Equation~\eqref{eq:supplementary-volume}, in which $z_i$ is standard normal and $\sigma_n$, the standard deviation of the log volumes, is 0 (equal volumes) or 1.5 (volumes over about three orders of magnitude).
\begin{equation}
n_i = \max\bigl(10,\ \mathrm{round}(500 \exp(\sigma_n z_i))\bigr)
\label{eq:supplementary-volume}
\end{equation}
Its true share $p_i$ is given by Equation~\eqref{eq:supplementary-share}, a Gaussian copula that relates the share to the log volume with correlation $\rho \in \{-0.5, 0, 0.5\}$ (only $\rho = 0$ with equal volumes) and keeps the group's marginal distribution $F_g$.
In it, $F_g^{-1}$ is the quantile function of $F_g$, $\Phi$ the standard normal distribution function and $e_i$ a standard normal variable independent of $z_i$.
\begin{equation}
p_i = F_g^{-1}\Bigl(\Phi\bigl(\rho z_i + \sqrt{1-\rho^2}\, e_i\bigr)\Bigr), \qquad i \in g
\label{eq:supplementary-share}
\end{equation}
$F_g$ has mean $\mu_g$ and variance $\sigma^2_g$ and is a beta distribution, a logit-normal distribution or a skewed mixture of two beta distributions in which 10\% of the outlets come from a component far above the group mean (half of $\sigma^2_g$ between the components, half within).
The established group has $\mu_A = 0.30$ and $\sigma_A = 0.05$; the listed group's between-outlet variance $\sigma^2_B$ is $1$, $4$ or $16$ times $\sigma^2_A$ (the variance ratio).
Counts are binomial given the true shares.
The grid has 144 designs.

\emph{Estimands and nulls.} On the population of outlets the groups are drawn from, the typical-outlet difference is $\Delta = \mu_B - \mu_A$, and the pooled difference is $\mu^{\mathrm{pool}}_B - \mu^{\mathrm{pool}}_A$ of Equation~\eqref{eq:supplementary-pooled} (Equation~\eqref{eq:hyp_pool} of the article), computed by Monte Carlo over 200\,000 outlets, in which $E[\,\cdot \mid i \in g]$ is the expectation over the outlets of group $g$.
\begin{equation}
\mu^{\mathrm{pool}}_B - \mu^{\mathrm{pool}}_A = \frac{E[n_i p_i \mid i \in B]}{E[n_i \mid i \in B]} - \frac{E[n_i p_i \mid i \in A]}{E[n_i \mid i \in A]}
\label{eq:supplementary-pooled}
\end{equation}
They coincide unless volume and share are correlated and the groups differ in dispersion; in the 48 designs where they diverge, the typical null sets $\mu_B = \mu_A$ and the pooled null solves for the $\mu_B$ at which the pooled shares are equal.
The alternatives are two-sided ($\Delta \neq 0$ and $\mu^{\mathrm{pool}}_B - \mu^{\mathrm{pool}}_A \neq 0$).
Each test is checked under the null of its own estimand (typical-outlet tests: the permutation, studentized permutation and CR2 tests of the typical-outlet difference, the beta-binomial and mixed models, and the Mann-Whitney test; pooled tests: the permutation, studentized permutation, CR2 and wild bootstrap tests of the pooled difference) and under the other, except the mixed model, which was run under the typical-outlet null only.

\emph{Replications.} Per design, 1\,000 null datasets per null (Monte Carlo standard error about 0.007 at a rate of 0.05; the mixed model, which is slow, 200 datasets in the 72 designs with 10/10 and 21/10 outlets), 400 datasets under the typical-outlet alternative, with a difference of one root-mean between-outlet standard deviation (power), and, of these, 200 with the 95\% intervals of both estimands (coverage).
Permutation and bootstrap tests use 999 draws.
In 12 designs (10/10 and 21/10; variance ratios of 4 and 16; unequal volumes; $\rho = 0$; the three distributions), each of 300 null datasets was evaluated against its own parametric bootstrap of 199 null datasets drawn from the beta-binomial model fitted to it, as Supplementary Section~\ref{sec:supplementary-calibration} does for the observed data, to see whether the calibrated $p$-value holds its level when that model is wrong.

\emph{Results.} Supplementary Table~\ref{tab:supplementary-sim-size} gives, for every combination of group sizes, variance ratio and volumes, the largest rejection rate of each test under the null of its own estimand over the size-share correlations and distributions; Table~\ref{tab:simstudy} of the article gives their maxima over the group sizes.
The studentized permutation test of the typical-outlet difference rejects between 2.7\% and 7.3\% of true nulls in all 96 designs with a variance ratio of 1 or 4 and stays within 2.5\% to 7.5\% in 25 of the 48 designs with a ratio of 16, where it rejects up to 10.2\% (up to 9.5\% with ten or more listed outlets).
The Welch test (CR2 of the typical-outlet difference) rejects between 2.1\% and 7.1\% with a ratio of 1 or 4 and up to 9.3\% with 16.
The plain permutation test of the typical-outlet difference holds its level with equal dispersions (at most 5.9\% with a ratio of 1) and in balanced designs is the same test as the studentized one (with equal group sizes, the Welch statistic is an increasing function of the absolute difference of the means), but it rejects up to 18.8\% when the smaller group is more dispersed.

\begin{table}[!htbp]
\setlength{\tabcolsep}{3.25pt}
\tbl{Largest Rejection Rates Under the Null of Each Test's Own Estimand}
{\begin{tabular}{@{}>{\raggedright\arraybackslash}p{1.05cm}rlrrrrrrrrrr@{}}
\toprule
&  &  & \multicolumn{4}{c}{Pooled difference} & \multicolumn{5}{c}{Typical outlet} & \\
\cmidrule(lr){4-7}\cmidrule(lr){8-12}
Outlets E / L & Ratio & Volumes & Perm. & Stud. & CR2 & Wild & Perm. & Stud. & CR2 & BB & GLMM & M-W \\
\midrule
\multirow{6}{=}{\raggedright 5 / 5} & 1 & equal & 0.052 & 0.052 & 0.046 & 0.060 & 0.052 & 0.052 & 0.046 & 0.084 & -- & 0.041 \\
&  & unequal & 0.055 & 0.051 & 0.077 & 0.096 & 0.053 & 0.053 & 0.053 & 0.122 & -- & 0.039 \\
& 4 & equal & 0.059 & 0.059 & 0.052 & 0.070 & 0.059 & 0.059 & 0.052 & 0.102 & -- & 0.038 \\
&  & unequal & 0.129 & 0.117 & 0.140 & 0.164 & 0.068 & 0.068 & 0.056 & 0.124 & -- & 0.050 \\
& 16 & equal & 0.094 & 0.094 & 0.084 & 0.102 & 0.094 & 0.094 & 0.084 & 0.130 & -- & 0.073 \\
&  & unequal & 0.313 & 0.305 & 0.291 & 0.352 & 0.102 & 0.102 & 0.093 & 0.132 & -- & 0.076 \\
\midrule
\multirow{6}{=}{\raggedright 10 / 10} & 1 & equal & 0.054 & 0.054 & 0.055 & 0.059 & 0.054 & 0.054 & 0.055 & 0.067 & 0.080 & 0.048 \\
&  & unequal & 0.065 & 0.057 & 0.090 & 0.106 & 0.053 & 0.053 & 0.050 & 0.079 & 0.105 & 0.049 \\
& 4 & equal & 0.066 & 0.066 & 0.066 & 0.067 & 0.066 & 0.066 & 0.066 & 0.079 & 0.100 & 0.068 \\
&  & unequal & 0.144 & 0.129 & 0.155 & 0.169 & 0.068 & 0.068 & 0.069 & 0.086 & 0.110 & 0.064 \\
& 16 & equal & 0.088 & 0.088 & 0.077 & 0.079 & 0.088 & 0.088 & 0.077 & 0.105 & 0.140 & 0.125 \\
&  & unequal & 0.283 & 0.282 & 0.259 & 0.302 & 0.089 & 0.089 & 0.081 & 0.102 & 0.155 & 0.113 \\
\midrule
\multirow{6}{=}{\raggedright 21 / 10} & 1 & equal & 0.054 & 0.053 & 0.056 & 0.054 & 0.054 & 0.053 & 0.056 & 0.073 & 0.065 & 0.053 \\
&  & unequal & 0.062 & 0.057 & 0.096 & 0.096 & 0.052 & 0.060 & 0.055 & 0.104 & 0.080 & 0.064 \\
& 4 & equal & 0.107 & 0.061 & 0.060 & 0.058 & 0.107 & 0.061 & 0.060 & 0.081 & 0.140 & 0.083 \\
&  & unequal & 0.236 & 0.176 & 0.187 & 0.210 & 0.117 & 0.073 & 0.071 & 0.085 & 0.150 & 0.108 \\
& 16 & equal & 0.188 & 0.091 & 0.077 & 0.075 & 0.188 & 0.091 & 0.077 & 0.088 & 0.285 & 0.172 \\
&  & unequal & 0.389 & 0.295 & 0.238 & 0.288 & 0.188 & 0.095 & 0.085 & 0.102 & 0.295 & 0.174 \\
\midrule
\multirow{6}{=}{\raggedright 42 / 20} & 1 & equal & 0.059 & 0.059 & 0.059 & 0.056 & 0.059 & 0.059 & 0.059 & 0.065 & -- & 0.056 \\
&  & unequal & 0.059 & 0.063 & 0.098 & 0.093 & 0.056 & 0.056 & 0.059 & 0.074 & -- & 0.057 \\
& 4 & equal & 0.108 & 0.060 & 0.058 & 0.057 & 0.108 & 0.060 & 0.058 & 0.064 & -- & 0.101 \\
&  & unequal & 0.210 & 0.150 & 0.167 & 0.173 & 0.113 & 0.070 & 0.069 & 0.086 & -- & 0.121 \\
& 16 & equal & 0.171 & 0.072 & 0.068 & 0.067 & 0.171 & 0.072 & 0.068 & 0.094 & -- & 0.260 \\
&  & unequal & 0.353 & 0.235 & 0.221 & 0.225 & 0.178 & 0.078 & 0.072 & 0.101 & -- & 0.261 \\
\bottomrule
\end{tabular}}
\begin{tabnote}
\textit{Note.} Rejection rate at $\alpha = 0.05$, the largest over the size-share correlations and the three distributions of the row (1\,000 null datasets each; mixed model: 200, typical-outlet null, 10/10 and 21/10 only).
Ratio: listed over established between-outlet variance.
Perm., Stud., CR2, Wild, BB and M-W: as in Supplementary Table~\ref{tab:supplementary-cal}; GLMM: binomial mixed model with one random-intercept variance.
\end{tabnote}
\label{tab:supplementary-sim-size}
\end{table}

With equal volumes, the tests of the pooled difference are the tests of the typical-outlet difference for the permutation, studentized and CR2 tests (the wild bootstrap, which has no typical-outlet counterpart, rejects up to 10.2\%); with unequal volumes and equal dispersions they reject at most 6.5\% (plain permutation), 6.3\% (studentized), 9.8\% (CR2) and 10.6\% (wild bootstrap), and with unequal dispersions up to 38.9\%, 30.5\%, 29.1\% and 35.2\%; of these 72 designs, they stay within 2.5\% to 7.5\% in 10, 14, 11 and 4.

The mixed model with one random-intercept variance rejects about 10\% of true typical-outlet nulls in the median design, and up to 15.5\% with 10 and 10 outlets and 29.5\% with 21 and 10.
The Mann-Whitney test, which asks whether an outlet of one group tends to exceed an outlet of the other, rejects up to 7.6\%, 12.5\%, 17.4\% and 26.1\% in the four group sizes, because unequal dispersions make the distributions of outlet shares differ even when their means do not.
The beta-binomial model's likelihood-ratio test has median rejection rates of about 10\% with five outlets per group, 7.6\% with ten listed outlets and 6.4\% with twenty (maxima 13.2\%, 10.5\% and 10.1\%).

Supplementary Table~\ref{tab:supplementary-sim-estimands} shows what happens where the estimands diverge.
With a correlation of $\pm0.5$ between log volume and share, the population pooled difference is 3 to 4 points when the variance ratio is 4 and 9 to 12 points when it is 16, although the typical outlets do not differ; over the three distributions, tests of the pooled difference then reject in up to 50.8\% of the datasets (plain permutation), and, under the pooled null, tests of the typical-outlet difference reject in up to 72.6\% (studentized permutation; plain permutation 87.1\%, Mann-Whitney 93.6\%).
The table shows the beta distribution.
These are not errors of the tests but answers to different questions.

\begin{table}[!htbp]
\setlength{\tabcolsep}{4pt}
\tbl{Where the Estimands Diverge: Rejection Rates Under the Other Estimand's Null}
{\begin{tabular}{@{}>{\raggedright\arraybackslash}p{1.05cm}rrrrrrrrr@{}}
\toprule
&  &  & \multicolumn{3}{c}{Typical null: pooled tests} & \multicolumn{4}{c}{Pooled null: typical-outlet tests} \\
\cmidrule(lr){4-6}\cmidrule(l){7-10}
Outlets E / L & Ratio & $\rho$ & True pooled & Stud. & CR2 & True typical & Stud. & CR2 & BB \\
\midrule
\multirow{4}{=}{\raggedright 5 / 5} & 4 & $-0.5$ & $-3.4$ & 0.070 & 0.090 & 3.5 & 0.077 & 0.065 & 0.148 \\
&  & 0.5 & 3.9 & 0.064 & 0.080 & $-4.0$ & 0.113 & 0.112 & 0.156 \\
& 16 & $-0.5$ & $-9.1$ & 0.119 & 0.111 & 10.1 & 0.166 & 0.126 & 0.299 \\
&  & 0.5 & 11.9 & 0.095 & 0.092 & $-12.6$ & 0.349 & 0.348 & 0.258 \\
\midrule
\multirow{4}{=}{\raggedright 10 / 10} & 4 & $-0.5$ & $-3.4$ & 0.084 & 0.110 & 3.5 & 0.127 & 0.113 & 0.181 \\
&  & 0.5 & 3.9 & 0.062 & 0.089 & $-4.0$ & 0.187 & 0.182 & 0.204 \\
& 16 & $-0.5$ & $-9.1$ & 0.201 & 0.169 & 10.1 & 0.291 & 0.260 & 0.417 \\
&  & 0.5 & 11.9 & 0.115 & 0.096 & $-12.6$ & 0.480 & 0.457 & 0.401 \\
\midrule
\multirow{4}{=}{\raggedright 21 / 10} & 4 & $-0.5$ & $-3.4$ & 0.097 & 0.076 & 3.5 & 0.148 & 0.140 & 0.213 \\
&  & 0.5 & 3.9 & 0.099 & 0.078 & $-4.0$ & 0.189 & 0.175 & 0.208 \\
& 16 & $-0.5$ & $-9.1$ & 0.283 & 0.185 & 10.1 & 0.263 & 0.246 & 0.426 \\
&  & 0.5 & 11.9 & 0.182 & 0.084 & $-12.6$ & 0.501 & 0.467 & 0.404 \\
\midrule
\multirow{4}{=}{\raggedright 42 / 20} & 4 & $-0.5$ & $-3.4$ & 0.145 & 0.123 & 3.5 & 0.245 & 0.240 & 0.321 \\
&  & 0.5 & 3.9 & 0.118 & 0.102 & $-4.0$ & 0.366 & 0.358 & 0.380 \\
& 16 & $-0.5$ & $-9.1$ & 0.324 & 0.246 & 10.1 & 0.537 & 0.524 & 0.676 \\
&  & 0.5 & 11.9 & 0.210 & 0.109 & $-12.6$ & 0.696 & 0.683 & 0.658 \\
\bottomrule
\end{tabular}}
\begin{tabnote}
\textit{Note.} Beta distribution, unequal volumes.
Under the typical null ($\mu_B = \mu_A$), the pooled difference is not zero (\emph{true pooled}, percentage points), and the pooled tests reject because their estimand differs; under the pooled null, the typical-outlet difference is not zero, and the typical-outlet tests reject.
Neither is an error of the test: Each answers its own question.
\end{tabnote}
\label{tab:supplementary-sim-estimands}
\end{table}

Supplementary Table~\ref{tab:supplementary-sim-power} reports power and coverage with unequal volumes and no size-share correlation.
At a typical-outlet difference of one root-mean between-outlet standard deviation, the primary test has a power of 22\% to 27\% with five outlets per group, 43\% to 56\% with ten, about 55\% with 21 and 10, and 84\% to 87\% with 42 and 20 in these rows (over all designs: 25\%, 50\%, 55\% and 87\% on average).
Averaged over all designs of each group size, including those with a size-share correlation, the intervals of the typical-outlet difference from the inverted studentized permutation test and from Welch's test cover the true difference in 94\% to 95\% of the datasets (in no design below 88\%), whereas percentile intervals from resampling outlets within groups cover 86\% to 93\% for the typical-outlet and 82\% to 88\% for the pooled difference (84\% to 89\% in the designs of Supplementary Table~\ref{tab:supplementary-sim-power}), and the Wald interval of the beta-binomial model 86\% to 93\%; in single designs, the percentile interval of the pooled difference covers as little as 62\%.

\begin{table}[!htbp]
\setlength{\tabcolsep}{3.25pt}
\tbl{Power and Interval Coverage}
{\begin{tabular}{@{}>{\raggedright\arraybackslash}p{1.05cm}rrrrrrrrrrr@{}}
\toprule
&  & \multicolumn{4}{c}{Power, typical outlet} & \multicolumn{4}{c}{Coverage, typical outlet} & \multicolumn{2}{c}{Coverage, pooled} \\
\cmidrule(lr){3-6}\cmidrule(lr){7-10}\cmidrule(l){11-12}
Outlets E / L & Ratio & Stud. & Welch & BB & M-W & Stud. & Welch & Bootstrap & BB & CR2 & Bootstrap \\
\midrule
\multirow{3}{=}{\raggedright 5 / 5} & 1 & 0.220 & 0.202 & 0.353 & 0.178 & 0.963 & 0.970 & 0.875 & 0.859 & 0.927 & 0.862 \\
& 4 & 0.233 & 0.201 & 0.370 & 0.187 & 0.942 & 0.948 & 0.872 & 0.864 & 0.918 & 0.832 \\
& 16 & 0.273 & 0.202 & 0.418 & 0.208 & 0.928 & 0.952 & 0.825 & 0.823 & 0.928 & 0.833 \\
\midrule
\multirow{3}{=}{\raggedright 10 / 10} & 1 & 0.426 & 0.429 & 0.545 & 0.427 & 0.953 & 0.957 & 0.925 & 0.921 & 0.937 & 0.893 \\
& 4 & 0.488 & 0.470 & 0.582 & 0.454 & 0.950 & 0.953 & 0.922 & 0.924 & 0.930 & 0.900 \\
& 16 & 0.559 & 0.500 & 0.675 & 0.438 & 0.922 & 0.937 & 0.898 & 0.878 & 0.925 & 0.883 \\
\midrule
\multirow{3}{=}{\raggedright 21 / 10} & 1 & 0.544 & 0.540 & 0.658 & 0.579 & 0.945 & 0.947 & 0.927 & 0.929 & 0.950 & 0.910 \\
& 4 & 0.555 & 0.526 & 0.643 & 0.603 & 0.943 & 0.950 & 0.918 & 0.912 & 0.942 & 0.887 \\
& 16 & 0.547 & 0.500 & 0.689 & 0.563 & 0.927 & 0.940 & 0.905 & 0.899 & 0.915 & 0.873 \\
\midrule
\multirow{3}{=}{\raggedright 42 / 20} & 1 & 0.839 & 0.841 & 0.914 & 0.878 & 0.952 & 0.952 & 0.938 & 0.931 & 0.918 & 0.905 \\
& 4 & 0.866 & 0.858 & 0.907 & 0.855 & 0.942 & 0.942 & 0.922 & 0.918 & 0.918 & 0.892 \\
& 16 & 0.870 & 0.871 & 0.933 & 0.823 & 0.940 & 0.943 & 0.930 & 0.917 & 0.898 & 0.873 \\
\bottomrule
\end{tabular}}
\begin{tabnote}
\textit{Note.} Unequal volumes, no size-share correlation, means over the three distributions.
Power at a typical-outlet difference of one root-mean between-outlet standard deviation (400 datasets per design and distribution).
Coverage of the 95\% intervals (200 datasets): Stud., the inverted studentized permutation test (as in the article's tables); Welch, the $t$ interval with Welch-Satterthwaite degrees of freedom; Bootstrap, the percentile interval from resampling outlets within groups; BB, the Wald interval of the beta-binomial model; CR2, the cluster-robust interval of the pooled difference.
\end{tabnote}
\label{tab:supplementary-sim-power}
\end{table}

Over all designs, the difference of mean outlet shares is unbiased for the typical-outlet difference (its deviations average about zero over the designs, and the largest, 1.9 points, is within three Monte Carlo standard errors), the beta-binomial estimate errs by at most 3.0 points with a root mean squared error close to it (median ratio 0.98) and the pooled difference of a sample errs by up to 6.6 points for its population counterpart, a ratio estimator dominated by a few large outlets.

Supplementary Table~\ref{tab:supplementary-sim-cal} reports the calibrated $p$-value in twelve designs.
It lowers the rejection rate of the primary test in most of them: Where that rate is too high under logit-normal shares (9.3\% with 21 and 10 outlets and a ratio of 16), it brings it to 6.0\%, but where the rate was already near 5\%, it can push it to about 2.5\% or below (beta shares with 21 and 10 outlets: from 3.7\% and 5.7\% to 2.3\% and 2.7\%).
Under the skewed mixture, which its beta-binomial model does not describe, it leaves rates of 8.0\% with 21 and 10 outlets (but 3.7\% and 4.3\% with 10 and 10).
With 300 datasets per design, these rates have a Monte Carlo standard error of about 1.3 points.

\begin{table}[!htbp]
\tbl{Rejection Rates of the Calibrated $p$-value When Its Model Is Wrong}
{\begin{tabular}{@{}>{\raggedright\arraybackslash}p{1.05cm}rlrr@{}}
\toprule
Outlets E / L & Ratio & Distribution & Primary test & Calibrated $p$ \\
\midrule
\multirow{6}{=}{\raggedright 10 / 10} & 4 & Beta & 0.057 & 0.047 \\
&  & Logit-normal & 0.047 & 0.043 \\
&  & Skewed mixture & 0.040 & 0.037 \\
& 16 & Beta & 0.053 & 0.037 \\
&  & Logit-normal & 0.067 & 0.053 \\
&  & Skewed mixture & 0.063 & 0.043 \\
\midrule
\multirow{6}{=}{\raggedright 21 / 10} & 4 & Beta & 0.037 & 0.023 \\
&  & Logit-normal & 0.047 & 0.043 \\
&  & Skewed mixture & 0.080 & 0.080 \\
& 16 & Beta & 0.057 & 0.027 \\
&  & Logit-normal & 0.093 & 0.060 \\
&  & Skewed mixture & 0.087 & 0.080 \\
\bottomrule
\end{tabular}}
\begin{tabnote}
\textit{Note.} Unequal volumes, $\rho = 0$.
Rejection rate at $\alpha = 0.05$ under the typical null of the primary test (studentized permutation of the typical-outlet difference) and of its calibrated $p$-value (each dataset evaluated against 199 null datasets from the beta-binomial model fitted to it), 300 datasets per row (Monte Carlo standard error about 0.013).
\end{tabnote}
\label{tab:supplementary-sim-cal}
\end{table}

\emph{Smaller significance levels.} Holm's correction decides at $\alpha/8$ within a family of eight comparisons and at $\alpha/70$ across all primary tests, where a test that holds 0.05 may not.
Supplementary Table~\ref{tab:supplementary-sim-tails} repeats the null simulations of the 36 designs with 21 and 10 outlets, with 2\,000 datasets and 1\,999 permutations, at $\alpha = 0.05$, 0.01 and 0.005.

\begin{table}[!htbp]
\setlength{\tabcolsep}{4pt}
\tbl{Rejection Rates at Smaller Significance Levels, 21 Established and 10 Listed Outlets}
{\begin{tabular}{@{}rlrrrrrr@{}}
\toprule
& & \multicolumn{3}{c}{Studentized permutation} & \multicolumn{3}{c}{Welch (CR2)} \\
\cmidrule(lr){3-5}\cmidrule(l){6-8}
Ratio & Volumes & 0.05 & 0.01 & 0.005 & 0.05 & 0.01 & 0.005 \\
\midrule
1 & equal & 0.0520 & 0.0100 & 0.0065 & 0.0520 & 0.0105 & 0.0070 \\
& unequal & 0.0660 & 0.0140 & 0.0065 & 0.0635 & 0.0145 & 0.0075 \\
4 & equal & 0.0680 & 0.0200 & 0.0145 & 0.0610 & 0.0195 & 0.0130 \\
& unequal & 0.0700 & 0.0225 & 0.0125 & 0.0670 & 0.0190 & 0.0115 \\
16 & equal & 0.0915 & 0.0400 & 0.0300 & 0.0840 & 0.0330 & 0.0250 \\
& unequal & 0.0940 & 0.0395 & 0.0300 & 0.0820 & 0.0340 & 0.0240 \\
\bottomrule
\end{tabular}}
\begin{tabnote}
\textit{Note.} Largest rejection rate over the size-share correlations and distributions of the row, 2\,000 null datasets per design (Monte Carlo standard error about 0.0016 at a rate of 0.005).
\end{tabnote}
\label{tab:supplementary-sim-tails}
\end{table}

At $\alpha = 0.05$, the studentized test's largest rejection rates are 6.6\%, 7.0\% and 9.4\% with variance ratios of $1$, $4$ and $16$; at 0.01, 1.4\%, 2.3\% and 4.0\%; at 0.005, 0.65\%, 1.45\% and 3.0\%.
The excess grows in the tail: at most 1.3, 1.4 and 1.9 times the nominal level at 0.05, but 1.3, 2.9 and 6.0 times at 0.005.
The Welch test behaves alike (at 0.005: 0.75\%, 1.3\% and 2.5\%).
A result that hinges on a Holm threshold should therefore be checked with its calibrated $p$-value, which evaluates the $p$-value against its own simulated null distribution, tail included (Supplementary Table~\ref{tab:supplementary-cal-tails} gives the rates under the observed design).

\emph{The beta-binomial test with a bootstrap reference.} Supplementary Table~\ref{tab:supplementary-sim-boot} compares, in the twelve designs of Supplementary Table~\ref{tab:supplementary-sim-cal}, the beta-binomial likelihood-ratio test with its $\chi^2_1$ reference and with a parametric bootstrap reference (99 datasets from the fitted null model per dataset, 200 datasets per design).
With the $\chi^2_1$ reference, the test rejects 6.0\% to 9.0\% of true nulls (median 8.0\%); with the bootstrap reference, 2.0\% to 7.0\% (median 4.8\%), to be compared with 4\% rather than 5\%, because with 99 bootstrap datasets a test that rejects when $p < 0.05$ has a level of 0.04 (Supplementary Section~\ref{sec:supplementary-calibration}).
The bootstrap reference reduces the liberality that makes the model's $\chi^2$ test a weak comparator with few outlets.

\begin{table}[!htbp]
\tbl{The Beta-Binomial Likelihood-Ratio Test With Two References}
{\begin{tabular}{@{}>{\raggedright\arraybackslash}p{1.05cm}rlrr@{}}
\toprule
Outlets E / L & Ratio & Distribution & $\chi^2_1$ & Bootstrap \\
\midrule
\multirow{6}{=}{\raggedright 10 / 10} & 4 & Beta & 0.085 & 0.045 \\
&  & Logit-normal & 0.085 & 0.040 \\
&  & Skewed mixture & 0.065 & 0.030 \\
& 16 & Beta & 0.080 & 0.060 \\
&  & Logit-normal & 0.070 & 0.040 \\
&  & Skewed mixture & 0.060 & 0.020 \\
\midrule
\multirow{6}{=}{\raggedright 21 / 10} & 4 & Beta & 0.080 & 0.055 \\
&  & Logit-normal & 0.070 & 0.030 \\
&  & Skewed mixture & 0.075 & 0.055 \\
& 16 & Beta & 0.090 & 0.070 \\
&  & Logit-normal & 0.090 & 0.050 \\
&  & Skewed mixture & 0.090 & 0.055 \\
\bottomrule
\end{tabular}}
\begin{tabnote}
\textit{Note.} Rejection rate at $\alpha = 0.05$ under the typical null; unequal volumes, $\rho = 0$; Monte Carlo standard error about 0.015.
Bootstrap: 99 datasets per dataset, so the test, which rejects when $p < 0.05$, has a level of 0.04.
\end{tabnote}
\label{tab:supplementary-sim-boot}
\end{table}

\section{Classification}
\label{sec:supplementary-classification}

Supplementary Table~\ref{tab:supplementary-rank} complements Table~\ref{tab:baseline} of the article with ranking metrics and outlet-level views of the evaluation with outlets held out (B): the area under the ROC curve in both evaluations, the area under the precision-recall curve with listed articles as the positive class, the mean over held-out outlets of the share of their articles assigned to the right group (outlet-weighted recall) and the share of held-out outlets whose articles are assigned to the right group by majority (outlet-level accuracy).
Supplementary Table~\ref{tab:supplementary-folds} lists the five-folds of evaluation B.

\begin{table}[!htbp]
\setlength{\tabcolsep}{3pt}
\tbl{Ranking Metrics and Outlet-Level Accuracy of the Classifiers}
{\begin{tabular}{@{}>{\raggedright\arraybackslash}p{4.73cm}rrrrr@{}}
\toprule
& A. Random folds & \multicolumn{4}{c}{B. Outlets held out} \\
\cmidrule(lr){2-2}\cmidrule(l){3-6}
& & & & Outlet recall & Outlet \\
Classifier & AUROC & AUROC & AUPRC & L / E & accuracy \\
\midrule
As is & 0.937 & 0.731 & 0.748 & 0.550 / 0.790 & 0.839 \\
Outlet names masked & 0.923 & 0.718 & 0.737 & 0.538 / 0.790 & 0.806 \\
Outlet names masked, no diacritics & 0.921 & 0.715 & 0.733 & 0.536 / 0.786 & 0.806 \\
Outlet names and capitalized words masked & 0.910 & 0.715 & 0.736 & 0.545 / 0.786 & 0.806 \\
Content words only (function words removed) & 0.916 & 0.677 & 0.696 & 0.489 / 0.790 & 0.839 \\
Function words only & 0.828 & 0.709 & 0.698 & 0.597 / 0.700 & 0.871 \\
Outlet names masked, title and first 300 words & 0.914 & 0.695 & 0.709 & 0.503 / 0.781 & 0.774 \\
Sentence embeddings (BGE-M3) and logistic regression & 0.881 & 0.712 & 0.741 & 0.553 / 0.744 & 0.806 \\
Romanian BERT, fine-tuned & 0.971 & 0.576 & 0.564 & 0.355 / 0.761 & 0.710 \\
RoBERT-base, fine-tuned & 0.964 & 0.560 & 0.542 & 0.412 / 0.704 & 0.710 \\
XLM-R base, fine-tuned & 0.969 & 0.611 & 0.637 & 0.472 / 0.658 & 0.581 \\
\midrule
Leave-one-outlet-out (lexical, as is) & -- & 0.705 & 0.730 & 0.547 / 0.760 & 0.839 \\
\bottomrule
\end{tabular}}
\begin{tabnote}
\textit{Note.} The lexical classifier in its variants (first seven rows), then the stronger classifiers on texts with outlet names masked.
AUPRC: listed articles as the positive class (prevalence 0.50).
Outlet recall: mean over held-out outlets of the share of their articles assigned to the right group.
Outlet accuracy: share of the 31 outlets assigned to the right group by the majority of their articles.
\end{tabnote}
\label{tab:supplementary-rank}
\end{table}

\begin{table}[!htbp]
\setlength{\tabcolsep}{3.5pt}
\tbl{The Five-Folds of Evaluation B and Their Macro-F1 (Lexical Classifier, As Is)}
{\begin{tabular}{@{}rrr>{\raggedright\arraybackslash}p{5.4cm}>{\raggedright\arraybackslash}p{4.0cm}@{}}
\toprule
Fold & Macro-F1 & Articles & Held-out established outlets & Held-out listed outlets \\
\midrule
1 & 0.804 & 3\,610 & \ro{context.ro, rador.ro, tvrinfo.ro, ziare.com} & \ro{luju.ro, secretele.com} \\
2 & 0.598 & 3\,989 & \ro{digi24.ro, hotnews.ro, mediafax.ro, romania.europalibera.org} & \ro{criterii.ro, napocanews.ro} \\
3 & 0.808 & 3\,463 & \ro{agerpres.ro, biziday.ro, spotmedia.ro, zf.ro} & \ro{activenews.ro, gandeste.org} \\
4 & 0.496 & 3\,087 & \ro{adevarul.ro, edupedu.ro, libertatea.ro, pressone.ro, recorder.ro} & \ro{comisarul.ro, curentul.info} \\
5 & 0.593 & 3\,149 & \ro{euronews.ro, g4media.ro, news.ro, stirileprotv.ro} & \ro{flux24.ro, lovendal.ro} \\
\bottomrule
\end{tabular}}
\label{tab:supplementary-folds}
\end{table}

Pooled over the five-folds, 4\,715 of the 8\,649 listed and 7\,115 of the 8\,649 established articles were classified correctly.
Repeated over 20 random partitions of the outlets into five-folds, the lexical classifier has an outlet-disjoint AUROC of 0.737 (95\% range 0.710 to 0.756) and an outlet-weighted recall of 0.567 for listed and 0.778 for established outlets; its macro-F1 is given in the article (Section~\ref{sec:res_classifiers}), and with outlet names masked it is 0.676.

\emph{Comparisons over held-out outlets.} Paired Wilcoxon tests over the 31 outlets compare each classifier's per-outlet accuracy with that of the lexical classifier with outlet names masked.
Over the 10 listed outlets, the fine-tuned transformers recognize fewer articles: Romanian BERT $-18.2$ points on average (lower for 9 of the 10, $p = 0.004$), RoBERT-base $-12.6$ (6 of 10, $p = 0.19$) and XLM-R base $-6.6$ (6 of 10, $p = 0.49$); over the 21 established outlets, they also recognize fewer on average ($-13.3$ to $-2.9$ points), but no difference is significant ($p \geq 0.19$).
The held-out macro-F1 of Romanian BERT and XLM-R base is below that of the lexical classifier in four of the five-folds, that of RoBERT-base in three.
Keeping only content words lowers the recall of 9 of the 10 listed outlets ($-4.9$ points, $p = 0.004$); keeping only function words lowers that of 20 of the 21 established outlets ($-9.0$ points, $p < 0.001$).

\emph{Outlet probe.} A linear probe on a classifier's representation of an article identifies its outlet among the 31 (five stratified folds over the 17\,298 articles of Table~\ref{tab:baseline} of the article; most frequent outlet: 0.058): a logistic regression on the mean-pooled last-layer representations of the transformers, each test article represented by the model fine-tuned without it, and a linear support vector machine on the lexical features.
On the lexical features with outlet names masked, the probe reaches 0.610.
On the pretrained representations, it reaches 0.556 (Romanian BERT), 0.564 (RoBERT-base) and 0.538 (XLM-R base); after fine-tuning on the group label, 0.640, 0.607 and 0.640.

\emph{Transformers.} Ten percent of each training fold (stratified in evaluation A, whole outlets of each group in evaluation B) served for early stopping, and the record of every fold (validation loss at each check, the best checkpoint) is part of the released result files.
The best checkpoints came after a median of 1.0, 0.5 and 1.0 epochs (Romanian BERT, RoBERT-base, XLM-R base; 0.5 to 3 epochs of at most 5).
Each model was trained on one H100 GPU.

\section{Style}
\label{sec:supplementary-style}

Supplementary Table~\ref{tab:supplementary-style} repeats the typical-outlet tests of four style features (lexical diversity, exclamation marks, question marks and second-person pronouns) with the three non-news domains included and without \ro{secretele.com}, and reports, for the features significant in the main sample, the largest Holm-adjusted $p$-value over the 31 runs that each leave out one outlet and test all 15 features again (exact $p$-values).
Only the exclamation marks differ after correction in every specification and every run; the type-token ratio does so in five of the 31 runs (without \ro{biziday.ro}, \ro{curentul.info}, \ro{rador.ro}, \ro{recorder.ro} or \ro{romania.europalibera.org}).

\begin{table}[!htbp]
\setlength{\tabcolsep}{3pt}
\tbl{Style Features in Three Samples and Leaving Out Each Outlet}
{\begin{tabular}{@{}>{\raggedright\arraybackslash}p{2.6cm}rrrrrrr@{}}
\toprule
& \multicolumn{2}{c}{Main} & \multicolumn{2}{c}{Non-news} & \multicolumn{2}{c}{Without} & Leave \\
& \multicolumn{2}{c}{sample} & \multicolumn{2}{c}{included} & \multicolumn{2}{c}{\ro{secretele.com}} & one \\
& \multicolumn{2}{c}{(21 / 10)} & \multicolumn{2}{c}{(21 / 13)} & \multicolumn{2}{c}{(21 / 9)} & out \\
\cmidrule(lr){2-3}\cmidrule(lr){4-5}\cmidrule(lr){6-7}\cmidrule(l){8-8}
Feature & L / E & \ph & L / E & \ph & L / E & \ph & Largest \ph \\
\midrule
Type-token ratio & 0.68 / 0.66 & 0.070 & 0.68 / 0.66 & 1.00 & 0.68 / 0.66 & 0.14 & -- \\
Exclamation marks & 1.98 / 0.45 & 0.004 & 1.61 / 0.45 & 0.046 & 1.99 / 0.45 & 0.017 & 0.034 \\
Question marks & 2.43 / 1.10 & 1.00 & 2.01 / 1.10 & 1.00 & 1.87 / 1.10 & 1.00 & -- \\
Second-person pronouns & 0.75 / 0.32 & 0.77 & 0.79 / 0.32 & 0.55 & 0.50 / 0.32 & 0.35 & -- \\
\bottomrule
\end{tabular}}
\begin{tabnote}
\textit{Note.} Means over outlets of the per-outlet mean, listed / established (per 1\,000 words, except the type-token ratio).
\ph: studentized permutation test of the typical-outlet difference, Holm-adjusted over the 15 features.
No other feature is significant after correction in any specification.
\end{tabnote}
\label{tab:supplementary-style}
\end{table}

\emph{Where the exclamation marks are.} Every exclamation mark in the running text was assigned to one context, in this order: a short paragraph of at most 12 words (slogans, promotions, captions), quoted speech, a combination with a question mark, a repetition (``!!'') and elsewhere in the running text (Supplementary Table~\ref{tab:supplementary-exclam}).
Listed outlets use significantly more exclamation marks in every context except quoted speech; the largest difference lies in the running text itself.

\begin{table}[!htbp]
\tbl{Exclamation Marks by Context}
{\begin{tabular}{@{}lrrrrr@{}}
\toprule
& \multicolumn{2}{c}{Median of outlets} & Share of & & \\
\cmidrule(lr){2-3}
Context & Listed & Established & all marks & $r$ & \ph \\
\midrule
Short paragraphs ($\le$ 12 words) & 0.45 & 0.03 & 21.5\% & 0.82 & $<0.001$ \\
Quoted speech & 0.21 & 0.17 & 22.2\% & 0.36 & 0.11 \\
With a question mark (?! or !?) & 0.04 & 0.00 & 1.9\% & 0.88 & $<0.001$ \\
Repeated (!! or more) & 0.02 & 0.00 & 1.0\% & 0.61 & 0.013 \\
Elsewhere in the running text & 0.90 & 0.15 & 53.5\% & 0.93 & $<0.001$ \\
\bottomrule
\end{tabular}}
\begin{tabnote}
\textit{Note.} Marks per 1\,000 words, median over outlets of the per-outlet mean.
Share of all marks: over all articles of the style sample.
$r$: rank-biserial correlation of the Mann-Whitney test on outlet means ($r > 0$: more in listed outlets); \ph: Holm over the five contexts.
\end{tabnote}
\label{tab:supplementary-exclam}
\end{table}

\emph{Pronouns.} Two pronoun forms are homographs: \ro{noi} (`we', also `new') and \ro{voi} (`you', plural, also `I will').
Without them, listed outlets still rank above established ones on both features (Mann-Whitney $r = 0.66$ and $0.62$, $p = 0.004$ and $0.006$); the typical-outlet differences of both features, with the homographs, are not significant after correction (Table~\ref{tab:style} of the article).

\emph{Where the variance lies.} For 10 of the 15 features, more than 85\% of the article-level variance lies within outlets, and the group accounts for at most 6.8\% (the share of legacy cedilla letters, which reflects an outlet's content-management system).
Titles are the exception: Their length varies mostly between outlets (65\% of the variance).

\section{Topic Models}
\label{sec:supplementary-themes}

\emph{Systems.} Target themes: every extracted target key (929\,579 distinct keys) was represented by the BGE-M3 embedding \citep{chen2024bgem3} of its most frequent spelling and by the centroid of the latent semantic vectors of the passages it occurs in, with equal weight; the 6\,000 most frequent keys were clustered into 50 themes with Ward's method \citep{ward1963}, and every other key joined the theme of its nearest centroid, so that 99.997\% of the mentions are covered.

Topic models: fitted on 40\,357 articles (at most 1\,765 from each outlet of the corpus) with a vocabulary of 20\,000 words and 30 topics each and assigned to every article: a BERTopic-style model \citep{grootendorst2022bertopic} of BGE-M3 article embeddings (UMAP to five dimensions, 15 neighbors, \citealp{mcinnes2018umap}; HDBSCAN with a minimum cluster size of 150, \citealp{campello2013hdbscan}; clusters merged to 30 topics by average linkage of their centroids and labeled with class-based TF-IDF; every article joins the topic with the nearest centroid), latent Dirichlet allocation \citep{blei2003lda} and non-negative matrix factorization of TF-IDF \citep{lee1999nmf}.

Coherence, the mean NPMI of each topic's top ten words \citep{roder2015coherence}, is 0.35 (BERTopic-style), 0.25 (LDA) and 0.41 (NMF); stability, the adjusted Rand index between the assignments of refits on other samples and seeds, is 0.20, 0.42 and 0.60, and 0.49 for the target themes (between the clusterings of two random 80\% subsets).
For the BERTopic-style model, this figure depends on whether a refit collapses, which we examine below.

\emph{Tests.} The 30 topics of the BERTopic-style model form one family of the primary tests (Supplementary Table~\ref{tab:supplementary-primary}).
For each topic, the share of an outlet's articles assigned to it (outlets with at least 10 articles) was compared between the groups with the tests of both estimands, Holm-adjusted over the 30 topics; every topic had at least 30 articles in at least three outlets of each group.

\begin{figure}[!htbp]
\centering
\includegraphics[width=0.8\textwidth]{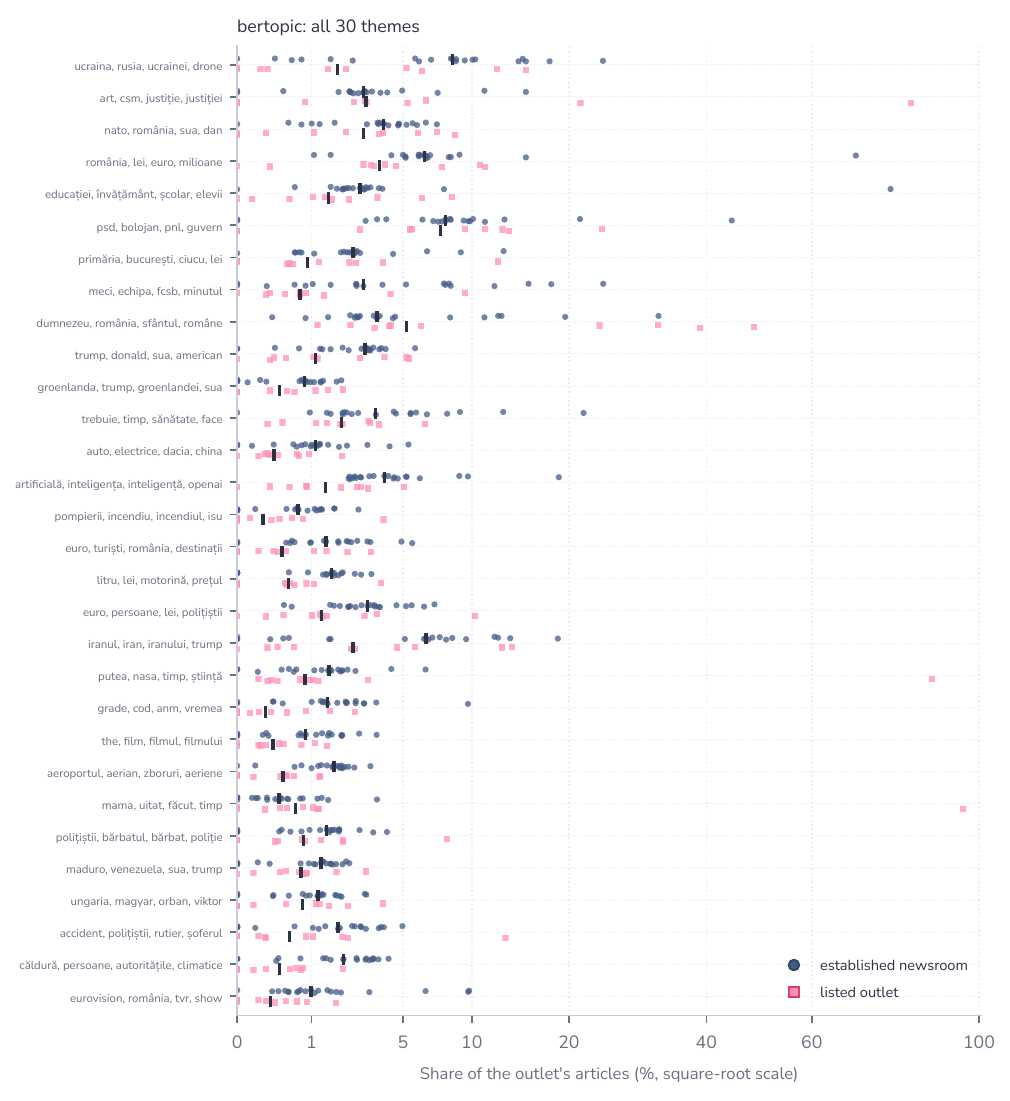}
\caption{The 30 topics of the BERTopic-style model, labeled by their top words: share of each outlet's
articles.}\label{fig:supplementary-th-bt}
\end{figure}

Three typical-outlet differences are significant after correction, all small and all lower for listed outlets (air travel, heat waves and artificial intelligence); Supplementary Section~\ref{sec:supplementary-calibration} checks all three, and by the rule of the article the difference in air travel is not supported. 
Supplementary Figure~\ref{fig:supplementary-th-bt} shows every topic with the outlet shares.
The target themes and the other two topic models describe the outlets in the analyses without labels (Supplementary Section~\ref{sec:supplementary-unsupervised}).

\emph{Sensitivity to the topic model.} Topics depend on the embedding, the data the model is fitted on and the seed, so we refitted the model 45 times, changing one choice at a time: the embedding (BGE-M3; multilingual-e5-large, \citealp{wang2024me5}; Qwen3-Embedding-4B, \citealp{zhang2025qwen3embedding}; and paraphrase-multilingual-mpnet-base-v2, \citealp{reimers2020multilingual}, which reads only the first 128 tokens of the text), the fitting data (the balanced sample above or all 335\,478 articles) and the seed (five seeds, ten for BGE-M3 on the balanced sample), and ran the tests above on every fit.
The same seed, data and code on another machine give an adjusted Rand index of 0.88 with the reported fit.
Six of the 25 fits on balanced samples collapse: HDBSCAN finds two to five clusters, one of which holds most articles, and the merge cannot split them into 30 topics.
None of the 20 fits on all articles collapses.
Without the collapsed fits, the stability on balanced samples is 0.67 to 0.73 for each embedding (0.31 to 0.59 with them), and on all articles 0.50 to 0.60; fits with different embeddings agree less (0.41 to 0.56 on the balanced sample).
Supplementary Table~\ref{tab:supplementary-ablation} counts, for each topic named in the article and for weather alerts, the fits that contain it and those in which it differs after correction. 
Weather alerts, not significant in the reported fit, recurs in 33 fits and differs in 23. 
Across the 45 fits, 61 differences are significant after correction, none to three per fit, and listed outlets cover the topic less in every one of them.
Which topics differ thus depends on the topic model, but the direction of the differences does not.

\begin{table}[!htbp]
\setlength{\tabcolsep}{4pt}
\tbl{Five Topics Across 45 Refits of the BERTopic-Style Model}
{\begin{tabular}{@{}lrrrrrrrrr@{}}
\toprule
& \multicolumn{2}{c}{BGE-M3} & \multicolumn{2}{c}{e5} & \multicolumn{2}{c}{mpnet} & \multicolumn{2}{c}{Qwen3} & \\
\cmidrule(lr){2-3}\cmidrule(lr){4-5}\cmidrule(lr){6-7}\cmidrule(lr){8-9}
Topic & Sample & All & Sample & All & Sample & All & Sample & All & Total \\
\midrule
Fits (collapsed) & 10 (1) & 5 (0) & 5 (1) & 5 (0) & 5 (2) & 5 (0) & 5 (2) & 5 (0) & 45 (6) \\
\midrule
Weather alerts & 9 / 7 & 5 / 4 & 4 / 2 & 5 / 0 & 3 / 3 & 0 / 0 & 3 / 3 & 4 / 4 & 33 / 23 \\
Artificial intelligence & 9 / 8 & 3 / 2 & 4 / 3 & 4 / 0 & 2 / 2 & 0 / 0 & 3 / 0 & 3 / 2 & 28 / 17 \\
Heat waves & 7 / 7 & 0 / 0 & 1 / 1 & 0 / 0 & 0 / 0 & 0 / 0 & 0 / 0 & 0 / 0 & 8 / 8 \\
Air travel & 4 / 3 & 0 / 0 & 0 / 0 & 0 / 0 & 0 / 0 & 0 / 0 & 2 / 0 & 0 / 0 & 6 / 3 \\
Religious & 6 / 0 & 0 / 0 & 2 / 0 & 0 / 0 & 0 / 0 & 0 / 0 & 1 / 0 & 0 / 0 & 9 / 0 \\
\bottomrule
\end{tabular}}
\begin{tabnote}
\textit{Note.} Fits that contain the topic (a topic of the fit with a Jaccard index of at least 0.5 with the articles of the reported topic) / fits in which it differs between the groups after Holm's correction (typical-outlet difference, studentized permutation test).
Sample: the balanced sample of 40\,357 articles, drawn with each seed; All: all 335\,478 articles.
Seeds 13, 1013, \ldots, 4013 (BGE-M3 on the sample: up to 9013).
\end{tabnote}
\label{tab:supplementary-ablation}
\end{table}

\section{Unsupervised Separation}
\label{sec:supplementary-unsupervised}

\begin{figure}[!htbp]
\centering
\includegraphics[width=0.85\textwidth]{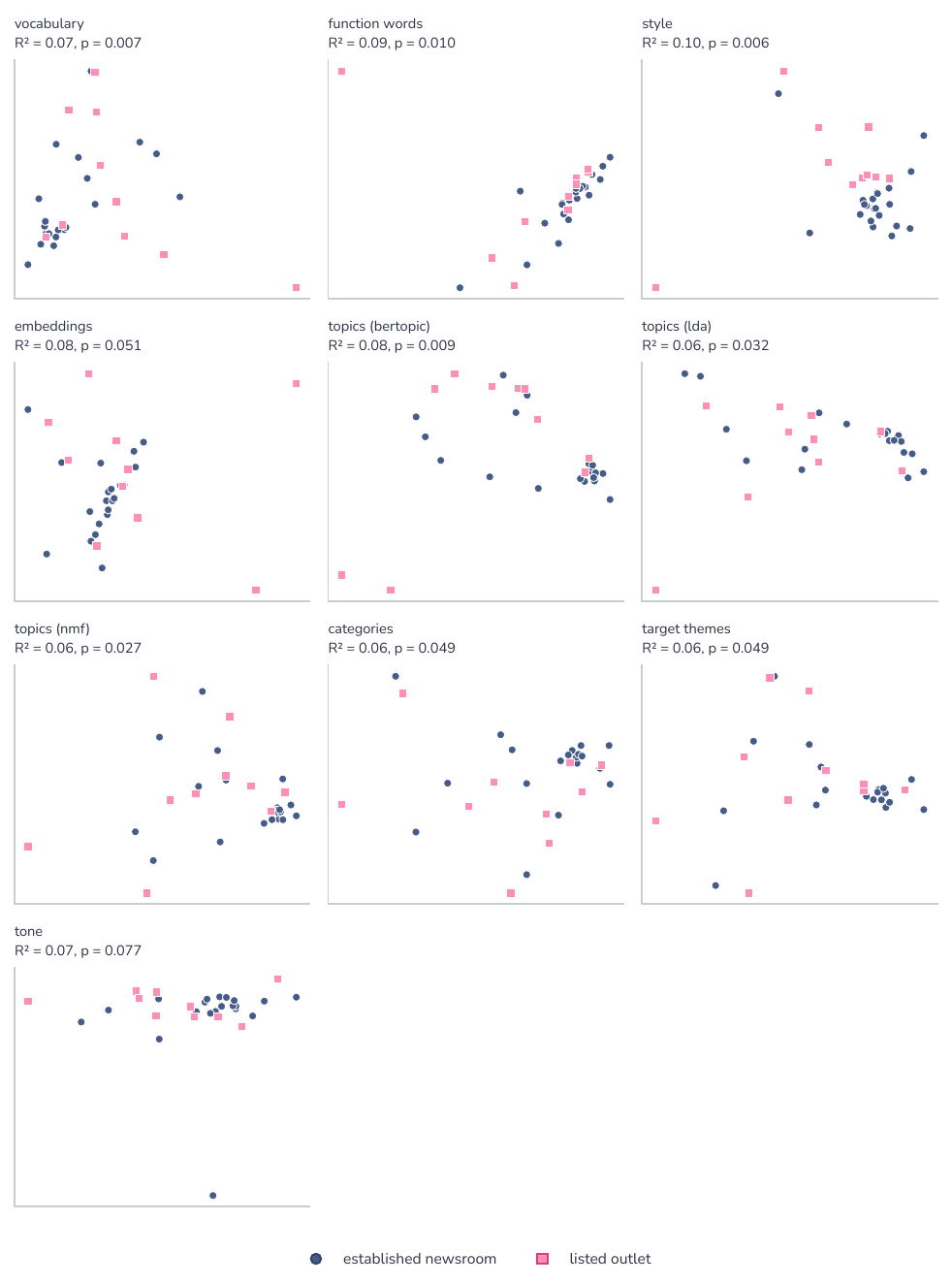}
\caption{Two-dimensional maps (multidimensional scaling of the distances) of the 31 outlets in ten representations,
with the PERMANOVA $R^2$ and $p$-value of the group label.
Established outlets form a compact core; listed outlets lie around it in different directions.}\label{fig:supplementary-maps}
\end{figure}

Each of the 31 outlets (at most 2\,000 articles per outlet) was represented in ten ways, each with its own distance: the frequencies of the 5\,000 most frequent words \citep[Jensen-Shannon distance;][]{lin1991}; the standardized frequencies of the 150 most frequent words (Burrows' Delta; \citealp{burrows2002}); the standardized means of the 15 style features (Euclidean); the centroid of the BGE-M3 article embeddings \citep[cosine;][]{chen2024bgem3}; the distributions of the articles over the topics of the three topic models, of the mentions over the categories and of the mentions over the 50 target themes (Jensen-Shannon); and the negative shares of the macro-categories (Euclidean).
For each representation, a permutational multivariate analysis of variance \citep[PERMANOVA, 9\,999 permutations;][]{anderson2001permanova} tests how much of the variation between outlets the group label accounts for, and the Welch-type $W^*_d$ test \citep{hamidi2019}, which does not pool the groups' dispersions, tests the null hypothesis that the two groups share a center against the alternative that their centers differ (the primary test of this family); a test of homogeneous dispersion (PERMDISP; \citealp{anderson2006permdisp}) compares the spread of the two groups; the share of outlets whose nearest neighbor belongs to the same group is compared with random labels; and clusterings of the distances into two groups, by average linkage and by spectral clustering, are compared with the labels by the adjusted Rand index (ARI; \citealp{hubert1985}) and a permutation test (Supplementary Table~\ref{tab:supplementary-perm}, Supplementary Figure~\ref{fig:supplementary-maps}).

\begin{table}[!htbp]
\setlength{\tabcolsep}{2.5pt}
\tbl{Separation of the Groups Without Labels, by Representation of the Outlets}
{\resizebox{\textwidth}{!}{\begin{tabular}{@{}lrrrrrrrrrrr@{}}
\toprule
& & & & & & & & \multicolumn{2}{c}{Same-group} & & \\
& & \multicolumn{2}{c}{PERMANOVA} & \multicolumn{2}{c}{$W^*_d$} & \multicolumn{2}{c}{Dispersion} & \multicolumn{2}{c}{neighbor} & \multicolumn{2}{c}{Two-group clustering} \\
\cmidrule(lr){3-4}\cmidrule(lr){5-6}\cmidrule(lr){7-8}\cmidrule(lr){9-10}\cmidrule(l){11-12}
Representation & Outlets & $R^2$ & $p$ & $p$ & \ph & L / E & $p$ & Share & $p$ & ARI & $p$ \\
\midrule
vocabulary & 31 & 0.075 & 0.007 & 0.017 & 0.17 & 0.226 / 0.172 & 0.18 & 0.81 & 0.002 & 0.070 / 0.274 & 0.34 / 0.008 \\
function words & 31 & 0.088 & 0.010 & 0.040 & 0.28 & 0.866 / 0.553 & 0.064 & 0.81 & 0.003 & 0.070 / 0.092 & 0.34 / 0.25 \\
style & 31 & 0.103 & 0.006 & 0.020 & 0.18 & 3.991 / 2.645 & 0.15 & 0.65 & 0.19 & 0.070 / 0.092 & 0.34 / 0.25 \\
embeddings & 31 & 0.077 & 0.051 & 0.18 & 0.43 & 0.104 / 0.059 & 0.041 & 0.74 & 0.017 & 0.070 / 0.136 & 0.34 / 0.092 \\
topics (bertopic) & 31 & 0.076 & 0.009 & 0.033 & 0.26 & 0.470 / 0.333 & 0.086 & 0.74 & 0.027 & 0.070 / 0.151 & 0.34 / 0.022 \\
topics (lda) & 31 & 0.063 & 0.032 & 0.072 & 0.43 & 0.449 / 0.337 & 0.14 & 0.65 & 0.19 & 0.070 / 0.151 & 0.34 / 0.032 \\
topics (nmf) & 31 & 0.061 & 0.027 & 0.078 & 0.43 & 0.466 / 0.328 & 0.072 & 0.74 & 0.021 & 0.070 / 0.057 & 0.34 / 0.15 \\
categories & 31 & 0.060 & 0.049 & 0.12 & 0.43 & 0.358 / 0.248 & 0.12 & 0.74 & 0.020 & 0.070 / 0.201 & 0.34 / 0.028 \\
target themes & 31 & 0.062 & 0.049 & 0.10 & 0.43 & 0.369 / 0.269 & 0.15 & 0.68 & 0.12 & 0.070 / 0.144 & 0.34 / 0.062 \\
tone & 31 & 0.072 & 0.077 & 0.11 & 0.43 & 2.646 / 1.969 & 0.34 & 0.61 & 0.31 & $-0.033$ / $-0.009$ & 1.00 / 0.73 \\
\bottomrule
\end{tabular}}}
\begin{tabnote}
\textit{Note.} $W^*_d$: the Welch-type test of \citet{hamidi2019}, which, unlike PERMANOVA's pseudo-$F$, does not pool the groups' dispersions; the primary test of this family.
\ph: Holm over the ten representations (one family of the primary tests, Supplementary Table~\ref{tab:supplementary-primary}).
Dispersion: mean distance to the group centroid, listed / established, and the PERMDISP $p$-value.
Two-group clustering: adjusted Rand index of average linkage / spectral clustering with the labels, and their permutation $p$-value.
\end{tabnote}
\label{tab:supplementary-perm}
\end{table}

The $W^*_d$ test has $p < 0.05$ for vocabulary, function words, style and the BERTopic-style topics, and PERMANOVA for these and four more; PERMANOVA pools the dispersions of the groups, which makes it liberal here, because the listed outlets are more dispersed in every representation \citep{anderson2013walsh}. 
Average linkage splits off a single outlet in every representation (the ARI of such a split is 0.070 for a listed and $-0.033$ for an established outlet), and spectral clustering reaches an ARI of 0.20 to 0.27 for vocabulary and categories and less in the others.

The representations agree with one another (Mantel correlations, \citealp{mantel1967}, of their distance matrices 0.66 to 0.98, and 0.42 to 0.60 with the tone representation), so they describe largely one arrangement of the outlets.
Topic assignments carry about three times as much information about an article's outlet as about its group (adjusted mutual information 0.060 to 0.063 against 0.017 to 0.020 in the three topic models).

\section{Alternative Specifications, Periods and Targets}
\label{sec:supplementary-specifications}

\emph{Specifications.} Supplementary Table~\ref{tab:supplementary-specs} repeats the typical-outlet tests of article shares in three alternative specifications: \emph{strict}, which assigns articles only among the seven substantive macro-categories, without the passage-selection category as a fallback for articles without mentions, and requires at least 20 articles per outlet; \emph{identity split}, which reports the two identity categories separately; and \emph{fractional}, in which an article counts in every macro-category in proportion to its mentions instead of only in its dominant one.
The economy topic difference is significant after correction in all four specifications, including the one in which the identity categories are split and the family has nine members ($\ph = 0.046$); no other difference is significant in any specification.

\begin{table}[!htbp]
\setlength{\tabcolsep}{3.75pt}
\tbl{Typical-Outlet Differences in Article Shares in Four Specifications}
{\begin{tabular}{@{}lrrrrrrrr@{}}
\toprule
& \multicolumn{2}{c}{Main} & \multicolumn{2}{c}{Strict} & \multicolumn{2}{c}{Identity split} & \multicolumn{2}{c}{Fractional} \\
\cmidrule(lr){2-3}\cmidrule(lr){4-5}\cmidrule(lr){6-7}\cmidrule(l){8-9}
Macro-category & Diff. & \ph & Diff. & \ph & Diff. & \ph & Diff. & \ph \\
\midrule
Politics and governance & 1.0 & 1.00 & 0.7 & 1.00 & 1.0 & 1.00 & $-0.4$ & 1.00 \\
Justice and public order & 6.9 & 1.00 & 7.0 & 1.00 & 6.9 & 1.00 & 6.2 & 1.00 \\
Economy, public finance, infrastructure & $-8.7$ & 0.041 & $-9.9$ & 0.020 & $-8.7$ & 0.046 & $-7.3$ & 0.041 \\
Geopolitics and security & $-4.8$ & 1.00 & $-6.0$ & 1.00 & $-4.8$ & 1.00 & $-4.2$ & 1.00 \\
Society and public services & 0.3 & 1.00 & 2.1 & 1.00 & 0.3 & 1.00 & 0.7 & 1.00 \\
Identity, sovereignty, values & 3.8 & 0.79 & 4.5 & 0.59 & -- & -- & 3.9 & 0.28 \\
Information, media, science & 1.2 & 1.00 & 1.5 & 1.00 & 1.2 & 1.00 & 1.0 & 1.00 \\
Culture, sport, leisure & 0.3 & 1.00 & -- & -- & 0.3 & 1.00 & 0.2 & 1.00 \\
Sovereignty and national identity & -- & -- & -- & -- & 0.5 & 1.00 & -- & -- \\
Religion and values & -- & -- & -- & -- & 3.1 & 0.17 & -- & -- \\
\bottomrule
\end{tabular}}
\begin{tabnote}
\textit{Note.} Typical-outlet difference in percentage points; \ph: studentized permutation test, Holm over the macro-categories of the specification.
\end{tabnote}
\label{tab:supplementary-specs}
\end{table}

\emph{Months of collection.} Outlets were collected over different months, and the news cycle moves every share.
Supplementary Table~\ref{tab:supplementary-alternatives} repeats the primary tests on shares adjusted for the months in which each outlet was collected, with the adjusted share of Equation~\eqref{eq:supplementary-month}.
In it, $\hat{p}_i$ is the observed share of outlet $i$, $f_{it}$ the share of its units that fall in month $t$, $\bar{p}^{\,\mathrm{pool}}_t$ the pooled share of all outlets' units in month $t$ that have the property and $\bar{p}^{\,\mathrm{pool}}$ the same over the whole period.
\begin{equation}
\hat{p}^{\,\mathrm{adj}}_i = \hat{p}_i - \sum_t f_{it}\, \bar{p}^{\,\mathrm{pool}}_t + \bar{p}^{\,\mathrm{pool}}
\label{eq:supplementary-month}
\end{equation}
The adjusted share $\hat{p}^{\,\mathrm{adj}}_i$ is the share the outlet would have had with the month mix of the whole corpus if outlet and month combined additively and the volume-weighted mean of the outlet effects were the same in every month.
Otherwise it differs from that share by $\sum_t (F_t - f_{it})\,\bar{a}_t$, with $F_t$ the share of all units that fall in month $t$ and $\bar{a}_t$ the volume-weighted mean of the outlet effects in month $t$.
Because four established outlets were collected over one to four months only, $\bar{a}_t$ varies between months, so the adjustment is approximate, most where an outlet's months differ most from those of the corpus, as for these four; a model with additive outlet and month effects would remove this.
Adjusted shares are clipped to the interval from 0 to 1.
With the adjusted shares, the economy topic difference remains the only typical-outlet difference that survives correction, and the identity topic the only pooled one, higher in the listed outlets' content (6.4 points, $\ph = 0.019$).

\begin{table}[!htbp]
\setlength{\tabcolsep}{3pt}
\tbl{Typical-Outlet Differences Under Alternative Periods, Minimum Volumes and Targets}
{\begin{tabular}{@{}>{\raggedright\arraybackslash}p{3.0cm}rrrrrrrrrr@{}}
\toprule
& \multicolumn{2}{c}{Main} & \multicolumn{2}{c}{Months} & \multicolumn{2}{c}{At least} & \multicolumn{2}{c}{At least} & \multicolumn{2}{c}{Observed} \\
& \multicolumn{2}{c}{} & \multicolumn{2}{c}{adjusted} & \multicolumn{2}{c}{30 units} & \multicolumn{2}{c}{100 units} & \multicolumn{2}{c}{outlets} \\
\cmidrule(lr){2-3}\cmidrule(lr){4-5}\cmidrule(lr){6-7}\cmidrule(lr){8-9}\cmidrule(l){10-11}
Macro-category & Diff. & \ph & Diff. & \ph & Diff. & \ph & Diff. & \ph & SE & \ph \\
\midrule
\multicolumn{11}{@{}l}{A. Share of articles} \\
\midrule
Politics and governance & 1.0 & 1.00 & 1.3 & 1.00 & 1.0 & 1.00 & 3.7 & 1.00 & 0.61 & 0.35 \\
Justice and public order & 6.9 & 1.00 & 6.9 & 1.00 & 6.9 & 1.00 & 6.9 & 1.00 & 0.45 & $<0.001$ \\
Economy, public finance, infrastructure & $-8.7$ & 0.041 & $-8.5$ & 0.042 & $-8.7$ & 0.041 & $-9.2$ & 0.027 & 0.55 & $<0.001$ \\
Geopolitics and security & $-4.8$ & 1.00 & $-5.4$ & 1.00 & $-4.8$ & 1.00 & $-6.5$ & 1.00 & 0.48 & $<0.001$ \\
Society and public services & 0.3 & 1.00 & 0.5 & 1.00 & 0.3 & 1.00 & 0.3 & 1.00 & 0.55 & 0.98 \\
Identity, sovereignty, values & 3.8 & 0.79 & 3.7 & 0.83 & 3.8 & 0.79 & 4.2 & 0.048 & 0.32 & $<0.001$ \\
Information, media, science & 1.2 & 1.00 & 1.3 & 1.00 & 1.2 & 1.00 & 1.7 & 1.00 & 0.43 & 0.023 \\
Culture, sport, leisure & 0.3 & 1.00 & 0.3 & 1.00 & 0.3 & 1.00 & $-1.1$ & 1.00 & 0.44 & 0.98 \\
\midrule
\multicolumn{11}{@{}l}{B. Negative share of mentions} \\
\midrule
Politics and governance & 7.6 & 0.97 & 7.4 & 1.00 & 10.5 & 0.17 & 12.0 & 0.052 & 0.77 & $<0.001$ \\
Justice and public order & 5.0 & 0.98 & 5.0 & 1.00 & 5.3 & 0.98 & 6.7 & 0.73 & 0.97 & $<0.001$ \\
Economy, public finance, infrastructure & 6.1 & 0.98 & 5.5 & 1.00 & 6.1 & 0.98 & 6.4 & 0.73 & 0.68 & $<0.001$ \\
Geopolitics and security & 5.0 & 0.97 & 4.8 & 1.00 & 6.1 & 0.55 & 7.2 & 0.22 & 1.22 & $<0.001$ \\
Society and public services & 5.0 & 0.98 & 5.1 & 1.00 & 5.0 & 0.98 & 6.7 & 0.73 & 0.63 & $<0.001$ \\
Identity, sovereignty, values & 1.1 & 0.98 & 0.9 & 1.00 & 4.0 & 0.98 & 1.4 & 0.81 & 1.69 & 0.51 \\
Information, media, science & 11.9 & 0.11 & 12.2 & 0.098 & 11.7 & 0.13 & 11.7 & 0.20 & 1.12 & $<0.001$ \\
Culture, sport, leisure & 9.3 & -- & 9.3 & -- & 10.0 & -- & 10.2 & -- & 0.94 & -- \\
\bottomrule
\end{tabular}}
\begin{tabnote}
\textit{Note.} Typical-outlet differences in percentage points, listed minus established; \ph: studentized permutation test, except for the observed outlets ($z$ test). 
Main: as in the article's Table~\ref{tab:shares}. 
Months adjusted: shares adjusted by Equation~\eqref{eq:supplementary-month}, with the outlets of the main analysis. 
At least 30 or 100 units: outlets with at least that many articles (Panel A) or mentions in the macro-category (Panel B), 17 to 21 established and 9 or 10 listed outlets with 30, and 15 to 20 established and 9 or 10 listed outlets with 100. 
Observed outlets: these 31 outlets in this period as the target; SE: standard error of the difference from within-outlet sampling alone.
\end{tabnote}
\label{tab:supplementary-alternatives}
\end{table}

\emph{The observed outlets as the target.} The primary test refers to a population of outlets of which the observed ones are taken to be draws.
Supplementary Table~\ref{tab:supplementary-alternatives} also reports the other target, the difference of the mean shares of these 31 outlets in this period, whose only uncertainty is within-outlet sampling: each outlet's observed share $\hat{p}_i$ has the estimated binomial variance $\hat{p}_i(1-\hat{p}_i)/(n_i - 1)$, and the null hypothesis that the mean true shares of these outlets are equal in both groups is tested against the two-sided alternative with a $z$ test.
Because units within an outlet are treated as independent, this variance is a lower bound.

As statements about these outlets, 12 of the 16 differences are significant before correction and 11 of the 15 tested after it, against 1 of 15 for the primary test.
What the label says about these 31 outlets in 2026 and what it says about outlets of their kind are different questions, with uncertainties that differ by an order of magnitude.

\emph{Minimum volumes.} The typical-outlet estimand gives an outlet with ten units the weight of one with thousands.
Supplementary Table~\ref{tab:supplementary-alternatives} repeats the primary tests with outlets of at least 30 and at least 100 articles (article shares) or mentions (negative shares) in the measure.
With at least 30 units, the outlets entering each test barely change (17 to 21 established and 9 or 10 listed outlets), and the economy topic remains the only difference after correction ($\ph = 0.041$).
With at least 100, 15 to 20 established and 9 or 10 listed outlets remain; the economy topic difference is $-9.2$ points ($\ph = 0.027$), the share of articles about identity, sovereignty and values (4.2 points) also survives correction ($\ph = 0.048$), and negativity about politics and governance (12.0 points) narrowly misses it ($\ph = 0.052$).

\section{Alternative Tests and Influential Outlets}
\label{sec:supplementary-robustness}

Supplementary Table~\ref{tab:supplementary-clu} reports, for every macro-category and measure, the intraclass correlation $\rho_{\mathrm{ICC}}$ of the outcome within outlets, Kish's design effect for unequal cluster sizes, the number of independent observations that the clustered data are worth, the wild cluster bootstrap-$t$-test of the pooled difference \citep[9\,999 replications, Webb weights;][]{cameron2008,webb2023} and the binomial mixed model with an outlet random intercept \citep{snijders2012}, whose odds ratio compares the typical listed with the typical established outlet.
The design effect $\mathrm{DE}$ is given by Equation~\eqref{eq:supplementary-deff}, in which $n_i$ is the number of units of outlet $i$.
\begin{equation}
\mathrm{DE} = 1 + \left(\frac{\sum_{i \in A \cup B} n_i^2}{\sum_{i \in A \cup B} n_i} - 1\right)\rho_{\mathrm{ICC}}
\label{eq:supplementary-deff}
\end{equation}
The mixed model assumes one between-outlet variance on the logit scale for both groups; pooling the variances makes a test liberal when the smaller group is more dispersed, as Supplementary Section~\ref{sec:supplementary-calibration} shows for the unstandardized permutation test; the general simulation of Supplementary Section~\ref{sec:supplementary-simstudy} checks the mixed model itself.

\begin{table}[!htbp]
\setlength{\tabcolsep}{3.5pt}
\tbl{Clustering Diagnostics, Wild Cluster Bootstrap and Mixed Model}
{\begin{tabular}{@{}>{\raggedright\arraybackslash}p{3.8cm}rrrrrrr@{}}
\toprule
&  &  &  & \multicolumn{2}{c}{Wild cluster} &  & \\
&  & Design & Effective & \multicolumn{2}{c}{bootstrap} & \multicolumn{2}{c}{Mixed model} \\
\cmidrule(lr){5-6}\cmidrule(l){7-8}
Macro-category & ICC & effect & $n$ & $p$ & \ph & Odds ratio [95\% CI] & \ph \\
\midrule
\multicolumn{8}{@{}l}{A. Share of articles} \\
\midrule
Politics and governance & 0.019 & 522 & 625 & 0.59 & 1.00 & 0.87 [0.45, 1.70] & 1.00 \\
Justice and public order & 0.065 & 1\,809 & 181 & 0.76 & 1.00 & 1.35 [0.62, 2.94] & 1.00 \\
Economy, public finance, infrastructure & 0.027 & 738 & 443 & 0.080 & 0.56 & 0.45 [0.26, 0.80] & 0.069 \\
Geopolitics and security & 0.050 & 1\,395 & 234 & 0.28 & 1.00 & 0.47 [0.18, 1.27] & 0.72 \\
Society and public services & 0.114 & 3\,138 & 104 & 0.51 & 1.00 & 0.97 [0.49, 1.93] & 1.00 \\
Identity, sovereignty, values & 0.033 & 907 & 360 & 0.014 & 0.11 & 4.28 [1.91, 9.61] & 0.013 \\
Information, media, science & 0.039 & 1\,091 & 299 & 0.53 & 1.00 & 0.54 [0.26, 1.12] & 0.61 \\
Culture, sport, leisure & 0.050 & 1\,369 & 239 & 0.61 & 1.00 & 0.91 [0.37, 2.24] & 1.00 \\
\midrule
\multicolumn{8}{@{}l}{B. Negative share of mentions} \\
\midrule
Politics and governance & 0.018 & 1\,515 & 602 & 0.014 & 0.099 & 1.53 [1.09, 2.15] & 0.14 \\
Justice and public order & 0.014 & 406 & 815 & 0.12 & 0.48 & 1.26 [0.92, 1.72] & 0.63 \\
Economy, public finance, infrastructure & 0.017 & 999 & 645 & 0.061 & 0.31 & 1.29 [0.90, 1.87] & 0.63 \\
Geopolitics and security & 0.008 & 787 & 1\,345 & 0.033 & 0.20 & 1.35 [0.99, 1.82] & 0.33 \\
Society and public services & 0.022 & 629 & 592 & 0.13 & 0.48 & 1.24 [0.85, 1.81] & 0.63 \\
Identity, sovereignty, values & 0.030 & 164 & 347 & 0.73 & 0.73 & 1.06 [0.65, 1.74] & 0.81 \\
Information, media, science & 0.034 & 559 & 332 & 0.16 & 0.48 & 1.69 [1.15, 2.47] & 0.075 \\
Culture, sport, leisure & 0.067 & 2\,511 & 148 & 0.33 & -- & 1.49 [0.89, 2.51] & -- \\
\bottomrule
\end{tabular}}
\begin{tabnote}
\textit{Note.} Wild cluster bootstrap: test of the pooled difference.
Mixed model: odds ratio of the outcome (an article in the macro-category; a negative mention) for the typical listed versus the typical established outlet, likelihood-ratio test.
Both Holm-adjusted within each measure.
\end{tabnote}
\label{tab:supplementary-clu}
\end{table}

Supplementary Table~\ref{tab:supplementary-bb} reports the beta-binomial model of Equation~\eqref{eq:supplementary-betabin}, which gives each group a concentration $\phi_g$ of its own.
In it, $n'_i$ is, as in the article, the number of the $n_i$ units of outlet $i$ that have the property, and $\mu_g$ is the mean of the true shares of the group's outlets, i.e., the typical-outlet share on the probability scale.
\begin{equation}
n'_i \sim \mathrm{BetaBinomial}\bigl(n_i,\ \mu_g\phi_g,\ (1-\mu_g)\phi_g\bigr), \qquad i \in g
\label{eq:supplementary-betabin}
\end{equation}
The maximum-likelihood estimate of $\mu_g$ weights an outlet by its precision, about $1/\{\sigma^2_g + [\mu_g(1-\mu_g) - \sigma^2_g]/n_i\}$, the inverse of the variance of its observed share, with $\sigma^2_g$ the between-outlet variance of group $g$, so that outlets with few units count less than in the unweighted mean of the shares.
The intraclass correlation of each group is $1/(1+\phi_g)$.
The test of $H_0\colon \mu_A = \mu_B$ against $H_1\colon \mu_A \neq \mu_B$ is a likelihood-ratio test with both concentrations free; the interval is a Wald interval from the observed information.

\begin{table}[!htbp]
\setlength{\tabcolsep}{2.5pt}
\tbl{Beta-Binomial Model With a Dispersion for Each Group}
{\begin{tabular}{@{}>{\raggedright\arraybackslash}p{3.36cm}rrrrrrrr@{}}
\toprule
& Outlets & \multicolumn{2}{c}{ICC} & Difference & \multicolumn{2}{c}{$\chi^2$} & \multicolumn{2}{c}{Bootstrap} \\
\cmidrule(lr){3-4}\cmidrule(lr){6-7}\cmidrule(l){8-9}
Macro-category & E / L & E & L & [95\% CI] & $p$ & \ph & $p$ & \ph \\
\midrule
\multicolumn{9}{@{}l}{A. Share of articles} \\
\midrule
Politics and governance & 21 / 10 & 0.060 & 0.129 & 0.4 [$-9.7$, 10.5] & 0.93 & 1.00 & 0.95 & 1.00 \\
Justice and public order & 21 / 10 & 0.034 & 0.188 & 8.2 [$-2.2$, 18.6] & 0.056 & 0.33 & 0.077 & 0.46 \\
Economy, public finance, infrastructure & 21 / 10 & 0.085 & 0.036 & $-9.6$ [$-15.7$, $-3.5$] & 0.007 & 0.0495 & 0.010 & 0.070 \\
Geopolitics and security & 21 / 10 & 0.114 & 0.171 & $-5.2$ [$-16.0$, 5.6] & 0.39 & 1.00 & 0.42 & 1.00 \\
Society and public services & 21 / 10 & 0.097 & 0.104 & $-0.1$ [$-8.4$, 8.2] & 0.99 & 1.00 & 0.99 & 1.00 \\
Identity, sovereignty, values & 21 / 10 & 0.004 & 0.060 & 4.2 [0.9, 7.6] & $<0.001$ & $<0.001$ & 0.001 & 0.008 \\
Information, media, science & 21 / 10 & 0.009 & 0.130 & 2.4 [$-3.5$, 8.3] & 0.34 & 1.00 & 0.37 & 1.00 \\
Culture, sport, leisure & 21 / 10 & 0.093 & 0.107 & 0.2 [$-7.6$, 8.1] & 0.96 & 1.00 & 0.96 & 1.00 \\
\midrule
\multicolumn{9}{@{}l}{B. Negative share of mentions} \\
\midrule
Politics and governance & 21 / 10 & 0.035 & 0.051 & 10.0 [1.9, 18.1] & 0.023 & 0.14 & 0.039 & 0.23 \\
Justice and public order & 20 / 10 & 0.025 & 0.056 & 5.7 [$-2.6$, 13.9] & 0.19 & 0.76 & 0.21 & 0.81 \\
Economy, public finance, infrastructure & 21 / 10 & 0.039 & 0.069 & 6.3 [$-3.0$, 15.5] & 0.19 & 0.76 & 0.20 & 0.81 \\
Geopolitics and security & 21 / 10 & 0.028 & 0.029 & 6.5 [0.1, 12.8] & 0.060 & 0.30 & 0.093 & 0.46 \\
Society and public services & 21 / 10 & 0.033 & 0.082 & 5.5 [$-4.1$, 15.1] & 0.27 & 0.76 & 0.27 & 0.81 \\
Identity, sovereignty, values & 21 / 10 & 0.059 & 0.096 & 2.2 [$-8.6$, 12.9] & 0.69 & 0.76 & 0.71 & 0.81 \\
Information, media, science & 21 / 10 & 0.034 & 0.068 & 11.6 [2.7, 20.4] & 0.013 & 0.094 & 0.012 & 0.084 \\
Culture, sport, leisure & 20 / 10 & 0.015 & 0.140 & 9.9 [$-0.5$, 20.4] & 0.036 & -- & 0.056 & -- \\
\bottomrule
\end{tabular}}
\begin{tabnote}
\textit{Note.} Difference: $\hat\mu_B - \hat\mu_A$ in percentage points, with its Wald interval.
$p$: likelihood-ratio test with the $\chi^2_1$ reference and with its parametric bootstrap (999 datasets from the fitted null model, one mean and each group's concentration, refitted); \ph: Holm over the macro-categories of the measure, as in the article's tables.
ICC: intraclass correlation of each group's true shares, $1/(1 + \hat\phi_g)$.
\end{tabnote}
\label{tab:supplementary-bb}
\end{table}

With a dispersion of its own for each group, the model finds the listed group more dispersed in 15 of the 16 comparisons (intraclass correlations up to 0.19 against at most 0.11 among established outlets); the moment estimates of the article's calibration give 14, because they find the listed group less dispersed in the negativity about politics and governance as well.
Its estimates of the typical-outlet differences are close to the differences of the mean outlet shares in the article's tables, except for the negativity about politics and governance, where partial pooling gives the 12 political mentions of \ro{euronews.ro} less weight (Section~\ref{sec:res_topics} of the article).

With the $\chi^2$ reference, which is liberal with ten listed outlets (Supplementary Section~\ref{sec:supplementary-simstudy}), two topical differences survive correction: The listed outlets' typical share of the economy topic is 9.6 points lower ($\ph = 0.0495$) and their share of identity, sovereignty and values 4.2 points higher ($\ph < 0.001$). 
With the parametric bootstrap reference, which holds its level in the simulation, only the identity topic does ($\ph = 0.008$; economy topic: $\ph = 0.070$), and no tonal difference survives with either reference. 
The $p$-value for the identity topic rests on the established outlets' nearly identical, very small shares (intraclass correlation 0.004); we read the model as a check, not as a primary test.

Supplementary Table~\ref{tab:supplementary-jack} repeats each typical-outlet test leaving out each outlet in turn, and Supplementary Table~\ref{tab:supplementary-l2o} leaves out every pair of listed outlets for the three macro-categories whose results depend most on single listed outlets, with both measures.
Both compute the $p$-values exactly, so that the full-sample $p$-values equal those of the main tables.

\begin{table}[!htbp]
\setlength{\tabcolsep}{4pt}
\tbl{Typical-Outlet Tests Leaving Out Each Outlet in Turn}
{\begin{tabular}{@{}>{\raggedright\arraybackslash}p{3.6cm}rrrlr@{}}
\toprule
&  &  & Significant & \multicolumn{1}{c}{Largest \ph} & Sign \\
Macro-category & Difference & \ph & runs & (outlet left out) & changes \\
\midrule
\multicolumn{6}{@{}l}{A. Share of articles} \\
\midrule
Politics and governance & 1.0 & 1.00 & 0 of 31 & 1.00 (\ro{activenews.ro}) & 3 \\
Justice and public order & 6.9 & 1.00 & 0 of 31 & 1.00 (\ro{activenews.ro}) & 0 \\
Economy, public finance, infrastructure & $-8.7$ & 0.041 & 18 of 31 & 0.16 (\ro{zf.ro}) & 0 \\
Geopolitics and security & $-4.8$ & 1.00 & 0 of 31 & 1.00 (\ro{activenews.ro}) & 0 \\
Society and public services & 0.3 & 1.00 & 0 of 31 & 1.00 (\ro{activenews.ro}) & 5 \\
Identity, sovereignty, values & 3.8 & 0.79 & 0 of 31 & 1.00 (\ro{activenews.ro}) & 0 \\
Information, media, science & 1.2 & 1.00 & 1 of 31 & 1.00 (\ro{activenews.ro}) & 1 \\
Culture, sport, leisure & 0.3 & 1.00 & 0 of 31 & 1.00 (\ro{activenews.ro}) & 11 \\
\midrule
\multicolumn{6}{@{}l}{B. Negative share of mentions} \\
\midrule
Politics and governance & 7.6 & 0.97 & 0 of 31 & 1.00 (\ro{activenews.ro}) & 0 \\
Justice and public order & 5.0 & 0.98 & 0 of 31 & 1.00 (\ro{activenews.ro}) & 0 \\
Economy, public finance, infrastructure & 6.1 & 0.98 & 0 of 31 & 1.00 (\ro{activenews.ro}) & 0 \\
Geopolitics and security & 5.0 & 0.97 & 0 of 31 & 1.00 (\ro{activenews.ro}) & 0 \\
Society and public services & 5.0 & 0.98 & 0 of 31 & 1.00 (\ro{activenews.ro}) & 0 \\
Identity, sovereignty, values & 1.1 & 0.98 & 0 of 31 & 1.00 (\ro{activenews.ro}) & 4 \\
Information, media, science & 11.9 & 0.11 & 1 of 31 & 0.27 (\ro{activenews.ro}) & 0 \\
\bottomrule
\end{tabular}}
\begin{tabnote}
\textit{Note.} Difference and \ph: full sample (Holm over the macro-categories of the measure).
Significant runs: runs (of 31) with \ph{} $< 0.05$.
Largest \ph: the largest over the runs, and the outlet whose removal gives it. 
Sign changes: runs in which the difference changes sign.
\end{tabnote}
\label{tab:supplementary-jack}
\end{table}

\begin{table}[!htbp]
\setlength{\tabcolsep}{3pt}
\tbl{Typical-Outlet Tests Leaving Out Every Pair of Listed Outlets}
{\begin{tabular}{@{}>{\raggedright\arraybackslash}p{4.0cm}rrrr>{\raggedright\arraybackslash}p{2.4cm}r@{}}
\toprule
&  &  & Pairs with & Largest &  & Sign \\
Macro-category & Difference & $p$ & $p < 0.05$ & $p$ & Pair left out & changes \\
\midrule
\multicolumn{7}{@{}l}{A. Share of articles} \\
\midrule
Economy, public finance, infrastructure & $-8.7$ & 0.005 & 45 of 45 & 0.031 & \ro{luju.ro} + \ro{secretele.com} & 0 \\
Identity, sovereignty, values & 3.8 & 0.11 & 0 of 45 & 0.39 & \ro{lovendal.ro} + \ro{napocanews.ro} & 0 \\
Information, media, science & 1.2 & 0.91 & 9 of 45 & 0.86 & \ro{activenews.ro} + \ro{gandeste.org} & 9 \\
\midrule
\multicolumn{7}{@{}l}{B. Negative share of mentions} \\
\midrule
Economy, public finance, infrastructure & 6.1 & 0.24 & 4 of 45 & 0.70 & \ro{activenews.ro} + \ro{gandeste.org} & 0 \\
Identity, sovereignty, values & 1.1 & 0.85 & 0 of 45 & 1.00 & \ro{curentul.info} + \ro{secretele.com} & 16 \\
Information, media, science & 11.9 & 0.016 & 30 of 45 & 0.092 & \ro{activenews.ro} + \ro{gandeste.org} & 0 \\
\bottomrule
\end{tabular}}
\begin{tabnote}
\textit{Note.} The 45 pairs of the 10 listed outlets; unadjusted $p$-value of the studentized permutation test.
\end{tabnote}
\label{tab:supplementary-l2o}
\end{table}

\section{Additional Outlets}
\label{sec:supplementary-strata}

Ten listed outlets were collected after the main corpus, cleaned with the same rules and annotated by the same model with the same prompts, as a project of their own so that the main corpus and its results did not change: five of the six mass-audience outlets of the 2017 list (\ro{bzi.ro}, the sixth, could not be collected) and the five small listed news sites missed in the initial collection (Supplementary Section~\ref{sec:supplementary-outlets}).
For the four largest, the model read 5\,000 articles each, spread over the months; for the others, every article.

Supplementary Table~\ref{tab:supplementary-strata} compares the typical outlets of three pairs of groups with the primary test of the article, on the articles and with the Holm families of its tables.
Supplementary Table~\ref{tab:supplementary-transfer} applies the lexical classifier of the article (outlet names masked), trained on the main classification sample, to up to 1\,000 articles of each of these outlets, none of which any classifier has seen.

\begin{table}[!htbp]
\setlength{\tabcolsep}{4pt}
\tbl{Typical-Outlet Differences With the Mass-Audience Listed Outlets and the Five Collected Later}
{\begin{tabular}{@{}>{\raggedright\arraybackslash}p{2.00cm}>{\raggedright\arraybackslash}p{4.5cm}rrrr@{}}
\toprule
&  & \multicolumn{2}{c}{Article share} & \multicolumn{2}{c}{Negative share} \\
\cmidrule(lr){3-4}\cmidrule(l){5-6}
Comparison & Macro-category & Diff. & \ph & Diff. & \ph \\
\midrule
\multirow{9}{=}{\raggedright Established (21) vs. mass audience (5)} & Politics and governance & 0.0 & 1.00 & $-7.4$ & 0.75 \\
& Justice and public order & 0.6 & 1.00 & $-4.9$ & 0.34 \\
& Economy, public finance, infrastructure & 1.7 & 1.00 & $-4.3$ & 1.00 \\
& Geopolitics and security & $-4.3$ & 1.00 & $-2.5$ & 1.00 \\
& Society and public services & $-2.7$ & 1.00 & $-4.9$ & 0.70 \\
& Identity, sovereignty, values & 0.8 & 1.00 & $-10.7$ & 0.28 \\
& Information, media, science & 0.3 & 1.00 & 0.8 & 1.00 \\
& Culture, sport, leisure & 3.7 & 1.00 & $-1.6$ & -- \\
\midrule
\multirow{9}{=}{\raggedright Small and mid-sized listed (10) vs. mass audience (5)} & Politics and governance & $-1.0$ & 1.00 & $-15.0$ & 0.049 \\
& Justice and public order & $-6.4$ & 1.00 & $-9.9$ & 0.22 \\
& Economy, public finance, infrastructure & 10.4 & 0.077 & $-10.4$ & 0.22 \\
& Geopolitics and security & 0.5 & 1.00 & $-7.5$ & 0.22 \\
& Society and public services & $-3.0$ & 1.00 & $-9.9$ & 0.22 \\
& Identity, sovereignty, values & $-3.0$ & 1.00 & $-11.8$ & 0.22 \\
& Information, media, science & $-0.9$ & 1.00 & $-11.1$ & 0.22 \\
& Culture, sport, leisure & 3.4 & 1.00 & $-10.9$ & -- \\
\midrule
\multirow{9}{=}{\raggedright Established (21) vs. small and mid-sized listed, with the five collected later (15)} & Politics and governance & $-0.5$ & 1.00 & 2.8 & 1.00 \\
& Justice and public order & 9.6 & 0.56 & 2.5 & 1.00 \\
& Economy, public finance, infrastructure & $-8.3$ & 0.0504 & 2.2 & 1.00 \\
& Geopolitics and security & $-8.9$ & 0.41 & 0.1 & 1.00 \\
& Society and public services & 4.0 & 1.00 & $-2.5$ & 1.00 \\
& Identity, sovereignty, values & 2.6 & 0.56 & $-3.3$ & 1.00 \\
& Information, media, science & $-0.4$ & 1.00 & 7.9 & 0.81 \\
& Culture, sport, leisure & 2.0 & 1.00 & 2.4 & -- \\
\bottomrule
\end{tabular}}
\begin{tabnote}
\textit{Note.} Diff.: typical-outlet difference in percentage points (second group minus first), studentized permutation test, Holm-adjusted within each comparison and measure.
Numbers in parentheses: outlets of each group with at least 10 articles in the comparison of article shares.
Mass-audience outlets: 5\,000 annotated articles each (\ro{rol.ro}: all 1\,121).
\end{tabnote}
\label{tab:supplementary-strata}
\end{table}

\begin{table}[!htbp]
\tbl{Share of Each Outlet's Articles the Lexical Classifier Assigns to the Listed Group}
{\begin{tabular}{@{}>{\raggedright\arraybackslash}p{2.00cm}lrr@{}}
\toprule
Stratum & Outlet & Articles & Called listed (\%) \\
\midrule
\multirow{5}{=}{\raggedright Mass audience} & \ro{dcnews.ro} & 1\,000 & 28.2 \\
& \ro{romaniatv.net} & 1\,000 & 26.1 \\
& \ro{rol.ro} & 1\,000 & 24.0 \\
& \ro{stiripesurse.ro} & 1\,000 & 20.4 \\
& \ro{antena3.ro} & 1\,000 & 14.3 \\
\midrule
\multirow{5}{=}{\raggedright Collected later} & \ro{impactpress.ro} & 1\,000 & 98.4 \\
& \ro{ziaruldegarda.ro} & 16 & 93.8 \\
& \ro{grupul.ro} & 10 & 90.0 \\
& \ro{explozivnews24.ro} & 83 & 62.7 \\
& \ro{recentnews.ro} & 512 & 24.6 \\
\bottomrule
\end{tabular}}
\begin{tabnote}
\textit{Note.} The classifier of Table~\ref{tab:baseline} of the article (word unigrams and bigrams, outlet names masked), trained on the whole main classification sample (8\,649 articles per group), applied to at most 1\,000 articles per outlet.
\end{tabnote}
\label{tab:supplementary-transfer}
\end{table}

Besides the results reported in the article (Section~\ref{sec:res_partition}), the mass-audience outlets are less negative than the established newsrooms most about identity, sovereignty and values ($-10.7$ points, $p = 0.040$, $\ph = 0.28$), and they devote more of their articles to the economy than the small and mid-sized listed outlets (10.4 points, $p = 0.010$, $\ph = 0.077$). 
With the five sites collected later, the economy topic difference is $-8.3$ points ($\ph = 0.0504$), and the pooled share of identity articles remains higher in the listed outlets (5.9 points, $\ph = 0.002$).

\section{Primary Tests}
\label{sec:supplementary-primary}

Each analysis names one primary test per hypothesis: the typical-outlet difference with the studentized permutation test for the 15 style features, the article shares of the eight macro-categories, the negative shares of the seven substantive macro-categories and the 30 topics of the BERTopic-style model, and the Welch-type $W^*_d$ test for the ten representations of the outlets.
Each hypothesis is two-sided: for the features, shares and topics, the null hypothesis that the typical outlets do not differ against the alternative that they do (Equation~\eqref{eq:hyp_typical} of the article); for the representations, the null hypothesis that the two groups share a center against the alternative that their centers differ.
Supplementary Table~\ref{tab:supplementary-primary} reports the 70 tests with Holm's correction within each family and across all of them, and the Benjamini-Hochberg false discovery rate ($q_{\mathrm{BH}}$; \citealp{benjamini1995}) across all.
Five tests are significant after correction within their family: exclamation marks among the style features, the economy topic share among the macro-categories ($\ph = 0.041$) and three BERTopic-style topics (air travel, heat waves and artificial intelligence).
Across all 70, three remain: exclamation marks ($\ph = 0.016$), air travel (0.010) and artificial intelligence (0.0497).
For air travel, the check under the observed design flags the primary test, and the beta-binomial test does not confirm the difference (Supplementary Section~\ref{sec:supplementary-calibration}), so by the rule of the article it is not supported.

\footnotesize\setlength{\tabcolsep}{3.5pt}
\begin{longtable}{@{}>{\raggedright\arraybackslash}p{6.4cm}rrrrr@{}}
\caption{The 70 Primary Tests, Corrected Within and Across Families}\label{tab:supplementary-primary}\\
\toprule
&  &  & \multicolumn{2}{c}{\ph} & $q_{\mathrm{BH}}$ \\
\cmidrule(lr){4-5}\cmidrule(l){6-6}
Hypothesis & Effect & $p$ & Family & All & All \\
\midrule
\endfirsthead
\toprule
Hypothesis & Effect & $p$ & \ph{} family & \ph{} all & $q_{\mathrm{BH}}$ all \\
\midrule
\endhead
\bottomrule
\multicolumn{6}{@{}p{\textwidth}@{}}{\emph{Note.} Effect: typical-outlet difference, listed minus established, in the feature's unit (style) or in percentage points (topics, tone, BERTopic-style topics, labeled by their top words); representations: PERMANOVA $R^2$ of the group label, tested with $W^*_d$.}
\endfoot
\multicolumn{6}{@{}l}{Style features} \\
\midrule
Words per article & 77.6 & 0.65 & 1.00 & 1.00 & 0.81 \\
Words per sentence & $-1.84$ & 0.30 & 1.00 & 1.00 & 0.52 \\
Type-token ratio (first 200 tokens) & 0.022 & 0.005 & 0.070 & 0.33 & 0.053 \\
All-caps words per 1\,000 words & $-1.32$ & 0.42 & 1.00 & 1.00 & 0.61 \\
Exclamation marks per 1\,000 words & 1.53 & $<0.001$ & 0.004 & 0.016 & 0.008 \\
Question marks per 1\,000 words & 1.32 & 0.12 & 1.00 & 1.00 & 0.28 \\
Quotation marks per 1\,000 words & 0.530 & 0.82 & 1.00 & 1.00 & 0.90 \\
Numbers per 1\,000 words & $-4.48$ & 0.28 & 1.00 & 1.00 & 0.50 \\
First-person pronouns per 1\,000 words & 1.66 & 0.094 & 1.00 & 1.00 & 0.28 \\
Second-person pronouns per 1\,000 words & 0.438 & 0.064 & 0.77 & 1.00 & 0.24 \\
Diacritics per 100 letters & 0.316 & 0.18 & 1.00 & 1.00 & 0.36 \\
Share of legacy cedilla letters & $-0.140$ & 0.048 & 0.63 & 1.00 & 0.19 \\
Words per title & 4.86 & 0.60 & 1.00 & 1.00 & 0.78 \\
All-caps share of title words & 0.020 & 0.23 & 1.00 & 1.00 & 0.44 \\
Title ends with ! or ? & 0.031 & 0.51 & 1.00 & 1.00 & 0.69 \\
\midrule
\multicolumn{6}{@{}l}{Macro-categories: share of articles} \\
\midrule
Politics and governance & 1.0 & 0.86 & 1.00 & 1.00 & 0.91 \\
Justice and public order & 6.9 & 0.35 & 1.00 & 1.00 & 0.58 \\
Economy, public finance, infrastructure & $-8.7$ & 0.005 & 0.041 & 0.33 & 0.053 \\
Geopolitics and security & $-4.8$ & 0.38 & 1.00 & 1.00 & 0.58 \\
Society and public services & 0.3 & 0.97 & 1.00 & 1.00 & 0.97 \\
Identity, sovereignty, values & 3.8 & 0.11 & 0.79 & 1.00 & 0.28 \\
Information, media, science & 1.2 & 0.91 & 1.00 & 1.00 & 0.95 \\
Culture, sport, leisure & 0.3 & 0.94 & 1.00 & 1.00 & 0.95 \\
\midrule
\multicolumn{6}{@{}l}{Macro-categories: negative share of mentions} \\
\midrule
Politics and governance & 7.6 & 0.16 & 0.97 & 1.00 & 0.35 \\
Justice and public order & 5.0 & 0.28 & 0.98 & 1.00 & 0.50 \\
Economy, public finance, infrastructure & 6.1 & 0.24 & 0.98 & 1.00 & 0.45 \\
Geopolitics and security & 5.0 & 0.18 & 0.97 & 1.00 & 0.36 \\
Society and public services & 5.0 & 0.37 & 0.98 & 1.00 & 0.58 \\
Identity, sovereignty, values & 1.1 & 0.85 & 0.98 & 1.00 & 0.91 \\
Information, media, science & 11.9 & 0.016 & 0.11 & 0.97 & 0.12 \\
\midrule
\multicolumn{6}{@{}l}{Topics of the BERTopic-style model} \\
\midrule
ucraina, rusia, ucrainei, drone & $-4.0$ & 0.087 & 1.00 & 1.00 & 0.28 \\
art, csm, justiție, justiției & 8.8 & 0.36 & 1.00 & 1.00 & 0.58 \\
nato, românia, sua, dan & $-0.3$ & 0.76 & 1.00 & 1.00 & 0.90 \\
românia, lei, euro, milioane & $-4.6$ & 0.097 & 1.00 & 1.00 & 0.28 \\
educației, învățământ, școlar, elevii & $-3.7$ & 0.46 & 1.00 & 1.00 & 0.66 \\
psd, bolojan, pnl, guvern & $-1.1$ & 0.78 & 1.00 & 1.00 & 0.90 \\
primăria, bucurești, ciucu, lei & $-0.6$ & 0.66 & 1.00 & 1.00 & 0.81 \\
meci, echipa, fcsb, minutul & $-4.2$ & 0.030 & 0.68 & 1.00 & 0.15 \\
dumnezeu, românia, sfântul, române & 10.0 & 0.13 & 1.00 & 1.00 & 0.28 \\
trump, donald, sua, american & $-0.4$ & 0.58 & 1.00 & 1.00 & 0.77 \\
groenlanda, trump, groenlandei, sua & $-0.1$ & 0.66 & 1.00 & 1.00 & 0.81 \\
trebuie, timp, sănătate, face & $-2.6$ & 0.036 & 0.78 & 1.00 & 0.16 \\
auto, electrice, dacia, china & $-0.9$ & 0.021 & 0.53 & 1.00 & 0.12 \\
artificială, inteligența, inteligență, openai & $-3.1$ & $<0.001$ & 0.021 & 0.0497 & 0.017 \\
pompierii, incendiu, incendiul, isu & $-0.2$ & 0.67 & 1.00 & 1.00 & 0.81 \\
euro, turiști, românia, destinații & $-0.8$ & 0.10 & 1.00 & 1.00 & 0.28 \\
litru, lei, motorină, prețul & $-0.6$ & 0.17 & 1.00 & 1.00 & 0.36 \\
euro, persoane, lei, polițiștii & $-1.0$ & 0.37 & 1.00 & 1.00 & 0.58 \\
iranul, iran, iranului, trump & $-1.7$ & 0.40 & 1.00 & 1.00 & 0.60 \\
putea, nasa, timp, știință & 7.9 & 0.79 & 1.00 & 1.00 & 0.90 \\
grade, cod, anm, vremea & $-1.4$ & 0.005 & 0.14 & 0.34 & 0.053 \\
the, film, filmul, filmului & $-0.7$ & 0.028 & 0.66 & 1.00 & 0.15 \\
aeroportul, aerian, zboruri, aeriene & $-1.1$ & $<0.001$ & 0.004 & 0.010 & 0.008 \\
mama, uitat, făcut, timp & 9.5 & 0.50 & 1.00 & 1.00 & 0.69 \\
polițiștii, bărbatul, bărbat, poliție & 0.2 & 0.82 & 1.00 & 1.00 & 0.90 \\
maduro, venezuela, sua, trump & $-0.2$ & 0.57 & 1.00 & 1.00 & 0.76 \\
ungaria, magyar, orban, viktor & $-0.1$ & 0.80 & 1.00 & 1.00 & 0.90 \\
accident, polițiștii, rutier, șoferul & 0.2 & 0.94 & 1.00 & 1.00 & 0.95 \\
căldură, persoane, autoritățile, climatice & $-1.5$ & 0.001 & 0.035 & 0.083 & 0.022 \\
eurovision, românia, tvr, show & $-1.7$ & 0.006 & 0.16 & 0.38 & 0.053 \\
\midrule
\multicolumn{6}{@{}l}{Representations of the outlets (separation without labels)} \\
\midrule
vocabulary & 0.075 & 0.017 & 0.17 & 1.00 & 0.12 \\
function words & 0.088 & 0.040 & 0.28 & 1.00 & 0.16 \\
style & 0.103 & 0.020 & 0.18 & 1.00 & 0.12 \\
embeddings & 0.077 & 0.18 & 0.43 & 1.00 & 0.36 \\
topics (bertopic) & 0.076 & 0.033 & 0.26 & 1.00 & 0.15 \\
topics (lda) & 0.063 & 0.072 & 0.43 & 1.00 & 0.25 \\
topics (nmf) & 0.061 & 0.078 & 0.43 & 1.00 & 0.26 \\
categories & 0.060 & 0.12 & 0.43 & 1.00 & 0.28 \\
target themes & 0.062 & 0.10 & 0.43 & 1.00 & 0.28 \\
tone & 0.072 & 0.11 & 0.43 & 1.00 & 0.28 \\
\end{longtable}
\normalsize\setlength{\tabcolsep}{6pt}

\FloatBarrier
\bibliographystyle{compling}
\bibliography{references}

\end{document}